\documentclass[10pt,twocolumn,letterpaper]{article}

\usepackage[pagenumbers]{cvpr}

\usepackage{microtype}

\renewcommand{\paragraph}[1]{\vspace{.5em}\noindent\textbf{#1.}}

\usepackage{float}
\usepackage{colortbl}
\usepackage{multirow}
\usepackage{rotating}
\usepackage{tikz}
\usepackage{placeins}
\usepackage{subcaption}
\usepackage{enumitem}
\usetikzlibrary{spy}

\definecolor{first}{RGB}{253, 132, 136}
\definecolor{second}{RGB}{253, 192, 136}
\definecolor{third}{RGB}{252, 234, 176}

\newcommand{\spyimg}[4]{%
    \begin{tikzpicture}[spy using outlines={yellow,magnification=3,size=1.1cm, connect spies}]
        \node[anchor=south west,inner sep=0] at (0,0) {\includegraphics[width=#1]{#2}};
        \spy[every spy on node/.append style={thick}] on (#3) in node [left] at (#4);
    \end{tikzpicture}%
}
\newcommand{\spyimgtwo}[6]{%
    \begin{tikzpicture}[spy using outlines={yellow,magnification=3,size=1.0cm, connect spies}]
        \node[anchor=south west,inner sep=0] at (0,0) {\includegraphics[width=#1]{#2}};
        \begin{scope}
            \spy[every spy on node/.append style={thick}] on (#3) in node [left] at (#4);
        \end{scope}
        \begin{scope}
            \spy[every spy on node/.append style={thick}] on (#5) in node [left] at (#6);
        \end{scope}
    \end{tikzpicture}%
}

\definecolor{cvprblue}{rgb}{0.21,0.49,0.74}
\usepackage[pagebackref,breaklinks,colorlinks,allcolors=cvprblue]{hyperref}

\def\paperID{36}
\def\confName{3DV\xspace}
\def\confYear{2027\xspace}

\title{Adaptive Multi-Primitive Splatting for 3D Scene Reconstruction}

\author{Stanley Edward$^{*}$ \quad Alejandro Amat$^{*}$ \quad Albert Mosella-Montoro\\
Francisco Vicente Carrasco \quad Fernando De la Torre\\
Carnegie Mellon University\\
{\tt\small stanleyedwardy@gmail.com, aamat@andrew.cmu.edu, amosellamontoro@gmail.com,}\\
{\tt\small fvicente@andrew.cmu.edu, ftorre@cs.cmu.edu}
}

\begin{document}
\twocolumn[{
\renewcommand\twocolumn[1][]{#1}
\maketitle
\vspace{-2em}

\begin{center}
    \captionsetup{type=figure}
    \centering
    \vspace{-0.5em}
    \includegraphics[width=\textwidth]{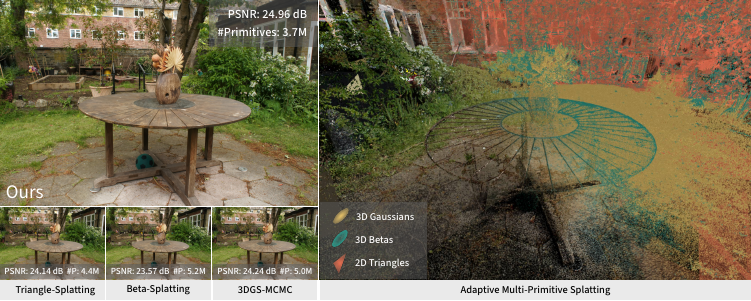}
    \vspace{-1.75em}
    \caption{\textbf{Each primitive where it belongs.} AMPS
adaptively routes Gaussian, Beta, and Triangle primitives to
regions matching their strengths (right), outperforming
each type's standalone method (left).}
    \vspace{0.5em}
     \label{fig:teaser}
\end{center}}]
\iftoggle{cvprfinal}{%
  \begingroup
  \renewcommand\thefootnote{\fnsymbol{footnote}}%
  \footnotetext[1]{Equal contribution.}%
  \endgroup
}{}
\begin{abstract}

3D Gaussian Splatting (3DGS) enables real-time novel view synthesis with
high fidelity, but existing methods commit to a single primitive type uniformly across the scene, paying its representational cost everywhere regardless of whether local content warrants it. We introduce Adaptive Multi-Primitive Splatting (AMPS), a framework to adaptively reassign splatting primitives across heterogeneous types during training within a unified system. AMPS assigns primitives based on local geometry and appearance, guided by scene-specific signals including specular, depth, visibility, and edge information. Our unified rasterizer renders all primitive types in a single pass, along with heterogeneous densification and an adaptive budget for capacity allocation. We evaluate AMPS using Gaussian, Beta, and
Triangle primitives across diverse indoor and outdoor scenes, matching or exceeding state-of-the-art baselines in
reconstruction quality with fewer primitives. These results
suggest that adaptive heterogeneous composition is primarily a
capacity-efficiency mechanism: routing primitives to where they
are cost-effective outperforms committing to any single type
globally. The project page is https://humansensinglab.github.io/amps/.
\end{abstract}

\section{Introduction}
\label{sec:introduction}

3D Gaussian Splatting (3DGS)~\cite{kerbl3Dgaussians} has
established itself as a leading representation for real-time
novel view synthesis, combining explicit anisotropic Gaussian
primitives with a fast differentiable rasterizer to achieve
high visual quality at interactive frame rates. Its explicit,
editable nature underpins applications in dynamic
scene reconstruction~\cite{Wu_2024_CVPR}, human
avatars~\cite{shao2024splattingavatar}, content
generation~\cite{tang2023dreamgaussian}, autonomous
driving~\cite{zhou2024drivinggaussian}, and
SLAM~\cite{Matsuki:Murai:etal:CVPR2024}.

A core design choice in 3DGS and its extensions is the use of a single primitive type applied uniformly across the scene, so every primitive pays the same kernel, appearance model, and parameter cost regardless of whether it models a glossy countertop or a distant wall. Real-world scenes are heterogeneous: specular materials, large planar structures, fine geometry, and smooth diffuse regions each place different demands on the representation, and no single primitive type dominates across all of them (\autoref{sec:primitive_info}).

One response is to enrich the appearance or geometry model within a single primitive family ~\cite{yang2024spec, jiang2023gaussianshader, Huang2DGS2024}. However, this compounds the cost: the enriched model applies to every primitive in the scene, including the majority that sit in regions where the simpler model would have sufficed. The approach that we pursue is to maintain multiple primitive families with complementary inductive biases and deploy each only where its bias is locally useful, paying the cost of a richer representation only in regions that benefit from it.

We present AMPS, an Adaptive Multi-Primitive Splatting framework
that jointly optimizes heterogeneous primitives within a unified
differentiable rasterizer. Rather than committing to one
primitive type globally, AMPS periodically reassigns primitives
during training toward the representation best suited to their
local scene context, guided by per-primitive signals accumulated
from rendered specular response, depth, visibility, and edge
structure. We instantiate the framework with three primitives that
carry complementary inductive biases, Gaussians, Betas, and
Triangles, though the routing itself makes no assumption about the
particular types.
Converted primitives inherit
parameters from their source to avoid cold-start optimization,
while a shared adaptive budget regulates capacity allocation as
the primitive distribution evolves.
The mix shifts from scene to scene instead of settling on a fixed allocation.

The framework is not tied to any particular primitive type: each type can be enabled and disabled, and as newer primitives continue to emerge, they could be integrated into the AMPS framework.
Our contributions are:

\begin{enumerate}[leftmargin=*,topsep=2pt,itemsep=2pt]
    \item \textbf{Adaptive multi-primitive framework.}
    A representation that jointly optimizes heterogeneous
    primitive types with an online routing mechanism that
    reassigns primitives during training based on interpretable
    scene-derived signals.

    \item \textbf{Unified heterogeneous rasterization.}
    A modular rasterizer that renders all primitive types in a
    single forward and backward pass via asynchronous CUDA streams.

    \item \textbf{Cross-type densification with adaptive
    budgeting.} An extension of gradient-based densification
    to heterogeneous types with a shared global budget.
\end{enumerate}

\section{Related Work}
\label{sec:related_work}
\paragraph{3D Gaussian Splatting and Alternative Primitives}
3D Gaussian Splatting~\cite{kerbl3Dgaussians} achieves real-time
radiance field rendering by representing scenes as collections
of anisotropic Gaussian primitives optimized through a
differentiable tile-based rasterizer. To address the geometric
limitations of the Gaussian kernel, a growing line of work has
explored alternative primitives such as 2D planar
disks~\cite{Huang2DGS2024} and other kernels~\cite{li20243d,
held20243d, Hamdi_2024_CVPR, huang2024deformable, zhu20253d,
govindarajan2025radfoam}. Most relevant to us,
Triangle Splatting~\cite{Held2025Triangle, Held2025Triangle2,
tojo2026diffsoup} optimizes unstructured triangle soups via
differentiable rasterization, and Deformable Beta
Splatting~\cite{liu2025deformablebetasplatting} introduces
bounded Beta kernels with adaptive shape control and a
Spherical Beta appearance model that decouples diffuse and
specular components. A complementary line of work targets specular and
view-dependent effects within a Gaussian representation, either
by enriching the per-primitive appearance
model~\cite{yang2024spec, jiang2023gaussianshader, ye2024gsdr}
or by integrating ray
tracing~\cite{3dgrt2024, gu2024IRGS, SpecTRe-GS, wu20253dgut, xie2024envgs}. All of
these methods commit to a single primitive type globally.

\paragraph{Densification and Efficiency}
In 3D Gaussian Splatting and its related approaches, the densification mechanism controls how primitive populations grow during
training. 3DGS-MCMC~\cite{kheradmand20243d} replaces heuristic
cloning and splitting with principled MCMC-based relocalization,
while Taming 3DGS~\cite{mallick2024taming} introduces
score-guided budget control.
ImprovedGS~\cite{deng2025improvingdensification3dgaussian}
proposes an Edge-Aware Score for selecting densification
candidates near high-frequency boundaries and a Long-Axis Split
strategy that reduces geometric distortion during splitting.
Primitive pruning
methods~\cite{HansonTuPUP3DGS, HansonSpeedy, fan2023lightgaussian}
reduce primitive counts by identifying and removing
low-contribution primitives across training views, discarding
underperforming primitives and not reassigning them to a
representation where they might contribute more effectively.
These methods all operate within a single primitive family;
AMPS extends densification across heterogeneous types with a
shared adaptive budget that reallocates capacity as the
primitive distribution evolves. Speed-optimization methods that
target rendering throughput within a fixed representation are
orthogonal to AMPS and could be combined with it.

\paragraph{Combining Primitive Types and Representations}
A growing line of work explores combining multiple primitive
types within a single
framework. MP-GS~\cite{qu2025mixedprimitivebasedgaussiansplattingmethod}
introduces a compositional splatting strategy for surface
reconstruction, augmenting Gaussian ellipsoids with
Gaussian-shaped line and triangle primitives through a
mixed-primitive initialization.
PLANING~\cite{jiang2026planinglooselycoupledtrianglegaussian}
loosely couples Gaussians and explicit triangle primitives for
streaming reconstruction, decoupling appearance from geometry.
Related hybrid frameworks pair Gaussians with reflection-baked
counterparts for specular
content~\cite{liu2026hybridsplatfastreflectionbakedgaussian},
with explicit meshes for texture-rich indoor
regions~\cite{huang2025hybridmeshgaussianrepresentationefficient}, with per-image 2D Gaussians to decouple transient objects from the static scene~\cite{lin2024hybridgs},
or with multiple deformation experts to handle spatially
varying motion in dynamic
scenes~\cite{jinmoe}. AMPS differs in that the
primitive families it combines span different kernels and
appearance models instead of variants of a single
representation, and primitives are adaptively reassigned
throughout training based on accumulated rendering signals
rather than committed at initialization or fixed to a
particular role.

\section{Method}
\label{sec:method}

\begin{figure*}
    \centering
    \includegraphics[width=\linewidth]{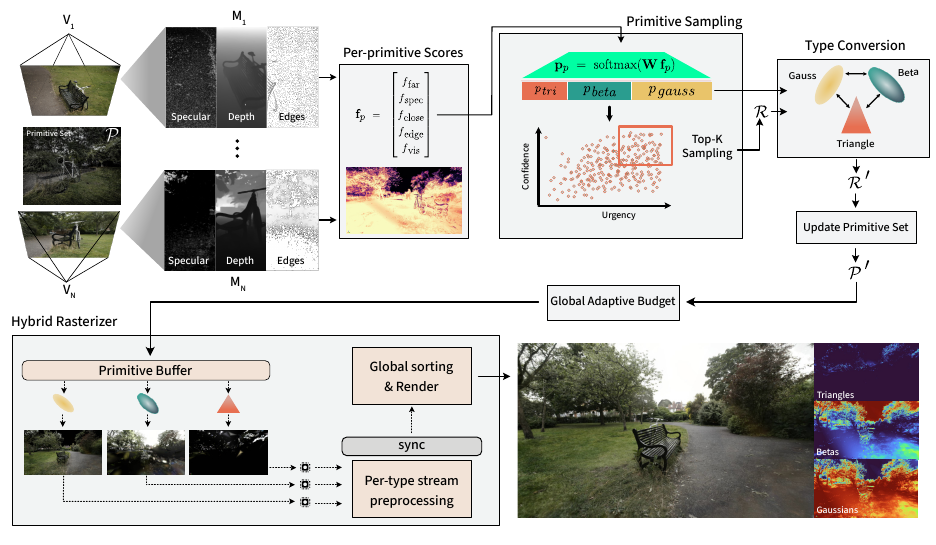}
    \caption{\textbf{AMPS pipeline.} From a set of training views,
per-primitive scene signals are accumulated into a feature vector $\mathbf{f}_p$. A fixed $\mathbf{W}$
matrix produces per-type scores, from which top-$k$ candidates are sampled and converted with parameter inheritance. The unified rasterizer (bottom left) dispatches per-type
projection asynchronously on parallel CUDA streams, then merges all primitives into a single buffer for global sorting and
alpha blending.}
    \label{fig:pipeline}
\end{figure*}

We present \textit{AMPS}, an Adaptive 3D splatting framework that jointly optimizes multiple primitive types within a unified differentiable rasterizer. Starting from a sparse SfM point cloud, primitives are initialized and trained. During training, an adaptive conversion mechanism reassigns primitives to their most suitable type based on scene-specific signals, while a unified densification strategy controls primitive growth across all types, as shown in \autoref{fig:pipeline}.

\subsection{Primitive Representations}
\label{sub:primitives}

We instantiate the framework with three primitive families chosen for their
complementary strengths, though the routing applies to any set of types.
Gaussians provide the standard ellipsoidal baseline; Betas outperform
Spec-Gaussians~\cite{yang2024spec} on specular content at a lower memory
footprint; and Triangles lead among surface-aligned primitives on perceptual
quality with less performance degradation (\autoref{tab:quality_metrics}).
Our heterogeneous representation composes primitives from the set $\mathcal{P} = \{\mathcal{G}, \mathcal{B}, \mathcal{T}\}$.

\paragraph{3D Gaussians ($\mathcal{G}$)}
Following 3D Gaussian Splatting~\cite{kerbl3Dgaussians}, each
Gaussian is parameterized by a center
$\boldsymbol{\mu} \in \mathbb{R}^3$, opacity $o \in [0, 1]$,
rotation quaternion $\mathbf{q}$, scale $\mathbf{s} \in
\mathbb{R}^3_+$, and spherical harmonic coefficients
$\mathbf{f}_{\text{SH}}$. Its per-pixel contribution is given by
a projected 2D Gaussian falloff,
\begin{equation}
    \alpha_i(\mathbf{x}) = o_i \cdot \exp\!\left(-\tfrac{1}{2}
    (\mathbf{x} - \boldsymbol{\mu}'_i)^\top {\boldsymbol{\Sigma}'}^{-1}_i
    (\mathbf{x} - \boldsymbol{\mu}'_i)\right),
\end{equation}
where $\boldsymbol{\mu}'_i$ and $\boldsymbol{\Sigma}'_i$ are the
2D-projected mean and covariance of primitive $i$.

\paragraph{3D Betas ($\mathcal{B}$)}
Deformable Beta Splatting~\cite{liu2025deformablebetasplatting}
shares the geometric parameters of the Gaussian but replaces the
Gaussian kernel with a Beta kernel of compact bounded support,
controlled by an additional shape parameter
$b \in \mathbb{R}$. The appearance model is replaced by a
Spherical Beta (SB) feature vector
$\mathbf{f}_{\text{SB}} \in \mathbb{R}^{3 + 6M}$, a base color
$\mathbf{c}_0 \in \mathbb{R}^3$ plus $M$ specular lobes which
captures sharp specularities at lower parameter cost than SH.
Reusing the Gaussian's projected mean and covariance, the
per-pixel contribution is
\begin{equation}
\begin{split}
    \alpha_i(\mathbf{x}) &= o_i \cdot
    \mathcal{B}\bigl(r_i(\mathbf{x})^2;\, b_i\bigr), \\
    \mathcal{B}(x;\, b) &= (1 - x)^{4e^b}, \quad x \in [0, 1],
\end{split}
\end{equation}
where $r_i(\mathbf{x}) = \sqrt{(\mathbf{x} - \boldsymbol{\mu}'_i)^\top
{\boldsymbol{\Sigma}'}^{-1}_i (\mathbf{x} - \boldsymbol{\mu}'_i)}$
is the Mahalanobis distance to the projected center, giving compact
support with zero contribution outside a finite radius.

\paragraph{2D Triangles ($\mathcal{T}$)}
Triangle Splatting~\cite{Held2025Triangle} parameterizes each
primitive by three 3D vertices $\mathbf{v}_1, \mathbf{v}_2,
\mathbf{v}_3 \in \mathbb{R}^3$, opacity $o \in [0, 1]$,
smoothness $\sigma \in (0, \infty)$, and SH
coefficients $\mathbf{f}_{\text{SH}} \in \mathbb{R}^{48}$. The
vertices are projected to the image plane to form a 2D triangle
$T_{2D}$, whose per-pixel alpha is given by a windowed signed
distance field,
\begin{equation}
    \varphi(p) = \max_{i \in \{1,2,3\}} L_i(p), \qquad
    L_i(p) = \mathbf{n}_i \cdot p + d_i,
\end{equation}
\begin{equation}
    \alpha(p) = \operatorname{ReLU}\!\left(\frac{\varphi(p)}{\varphi(s)}\right)^{\!\sigma},
\end{equation}
where $\mathbf{n}_i$ are the outward edge normals of $T_{2D}$,
$d_i$ are edge offsets, and $s$ is the incenter of $T_{2D}$.
The smoothness $\sigma$ controls how sharply alpha falls off
near the triangle's edges. Further detail on primitives is provided in \autoref{sec:primitive_info}.

\paragraph{Alpha Blending and Loss}
All primitives are globally depth-sorted and alpha-composited as in
3DGS~\cite{kerbl3Dgaussians}, with per-primitive view-dependent color from
$\mathbf{f}_{\text{SH}}$ or $\mathbf{f}_{\text{SB}}$ by type. We train
end-to-end with the standard L1 + D-SSIM reconstruction loss
($\lambda_{\text{D-SSIM}} = 0.2$).

\subsection{Unified Multi-Primitive Rasterizer}

A unified differentiable rasterizer renders all three primitive types
in a single forward and backward pass, a prerequisite for reassigning
primitives across types during training (\autoref{sub:conversion}).
Per-type projection and appearance kernels run asynchronously on
parallel CUDA streams and merge into one buffer for tile intersection,
depth sorting, and a shared blending kernel. Full details are in
\autoref{sec:rasterizer_backend}.

\subsection{Adaptive Primitive Conversion}
\label{sub:conversion}

To rebalance the primitive composition toward locally suitable types,
we periodically reassign primitives based on their local context. Conversions are triggered at fixed iterations
$\mathcal{I} = \{t_1, t_2, \dots\}$, scheduled to avoid overlap
with opacity resets and pruning.

\paragraph{Per-primitive Signals}
For each primitive $p \in \mathcal{P}$, we accumulate four scene-derived signals
across the $N$ training views. Specular and edge information come
from precomputed per-view maps $S_i, E_i \in \mathbb{R}^{H \times W}$,
where $S_i$ is a residual from a pretrained intrinsic decomposition network~\cite{careagaIntrinsic, careagaColorful} and
$E_i$ is an edge map of the input image. Each conversion step, both maps are passed as pixel-level weights into our rasterizer, which returns each primitive's
blending-weighted sum of the map over its footprint, denoted
$\mathcal{R}(M)_p$ for map $M$:
\begin{equation}
    r_p \;=\; \frac{1}{N}\sum_{i=1}^{N} \mathcal{R}(S_i)_p,
    \qquad
    e_p \;=\; \frac{1}{N}\sum_{i=1}^{N} \mathcal{R}(E_i)_p.
\end{equation}
We additionally track the mean projected depth $d_p$, the minimum
projected depth $d_p^{\min}$, and the visibility count $v_p$,
defined as the number of training views in which $p$ is visible.

\paragraph{Feature Vector}
We summarize each primitive's signals into a feature vector
$\mathbf{f}_p \in \mathbb{R}^6$.
The first five components are soft indicators in $[0,1]$, comparable
across differently scaled signals, via a sharpened sigmoid
$\sigma_\kappa(x) = \sigma(\kappa x)$; the last is a constant bias term:
\begin{equation}
\mathbf{f}_p \;=\;
\begin{bmatrix}
f_{\text{far}} \\[2pt]
f_{\text{spec}} \\[2pt]
f_{\text{close}} \\[2pt]
f_{\text{edge}} \\[2pt]
f_{\text{vis}} \\[2pt]
1
\end{bmatrix}
\;=\;
\begin{bmatrix}
\sigma_\kappa(\,d_p - \delta\,) \\[2pt]
\sigma_\kappa(\,\tilde{r}_p\,) \\[2pt]
\sigma_\kappa(\,\beta_c\,\delta - d_p^{\min}\,) \\[2pt]
\sigma_\kappa(\,e_p - \theta_e\,) \\[2pt]
\sigma_\kappa(\,v_p - \theta_v N\,) \\[2pt]
1
\end{bmatrix}.
\end{equation}
Here $\delta$ is a per-scene depth threshold, computed as the
$q$-th quantile of per-point mean rendered depths over the SfM
point cloud; $\beta_c$ is a close-depth fraction; and
$\theta_e, \theta_v$ are edge and visibility thresholds. The
reflectivity feature uses $\tilde{r}_p$, a log-compressed and
z-score-normalized version of $r_p$ that removes scene-level
brightness bias.

\paragraph{Type Probabilities}
A fixed weight matrix $\mathbf{W} \in \mathbb{R}^{3 \times 6}$
maps the feature vector to the three
primitive types:
\begin{equation}
    \mathbf{p}_p \;=\; \mathrm{softmax}(\tau\,\mathbf{W}\,\mathbf{f}_p)
    \;=\; \bigl(\,p_{gauss},\; p_{beta},\; p_{tri}\,\bigr),
\end{equation}
where $\tau{=}4$ is a temperature scalar.
$\mathbf{W}$ encodes a fixed geometric prior reflecting the
inductive biases of each primitive: Betas in regions with strong specular response
or high visibility, Triangles in distant non-specular regions, and Gaussians as the
default in diffuse content (analyzed in~\autoref{sec:w_sensitivity}).

\paragraph{Primitive Sampling}
\label{sub:conversion_sampling}
At each conversion step, we form the candidate set
$\mathcal{C} \subseteq \mathcal{P}$ consisting of primitives
whose most likely type under $\mathbf{p}_p$ differs from their
current type. Let $p_{\text{current}}$
denote the entry of $\mathbf{p}_p$ corresponding to primitive
$p$'s current type. From $\mathcal{C}$ we retain the top
$k(t)$ candidates ranked by a confidence-urgency score that prioritizes
primitives both strongly drawn toward a new type (high
$\max(\mathbf{p}_p)$) and poorly suited to their current one
(low $p_{\text{current}}$):
\begin{equation}
\begin{split}
    k(t) &\;=\; \lfloor\, \rho(t) \cdot |\mathcal{C}|\,
    \rfloor, \\
    \mathrm{score}(p) &\;=\; \max(\mathbf{p}_p) \,\cdot\,
    \bigl(1 - p_{\text{current}}\bigr).
\end{split}
\end{equation}

The set $\mathcal{R} \subseteq \mathcal{C}$ contains the
primitives selected for conversion at step $t$, with
$|\mathcal{R}| = k(t)$. The conversion fraction $\rho(t)$ ramps linearly during
training to prevent premature commitment when the
representation is still unstable, then saturates:
\begin{equation}
    \rho(t) \;=\; \lambda \left(\, 0.05 \;+\; 0.25 \cdot
    \min\!\left(\frac{t - t_0}{T_{\text{stop}}},\; 1\right)
    \right),
\end{equation}
where $t_0$ is the first conversion iteration,
$T_{\text{stop}}$ controls the ramp length, and $\lambda$ is a
global scalar multiplier.

\begin{figure}
    \centering
    \includegraphics[width=0.75\linewidth]{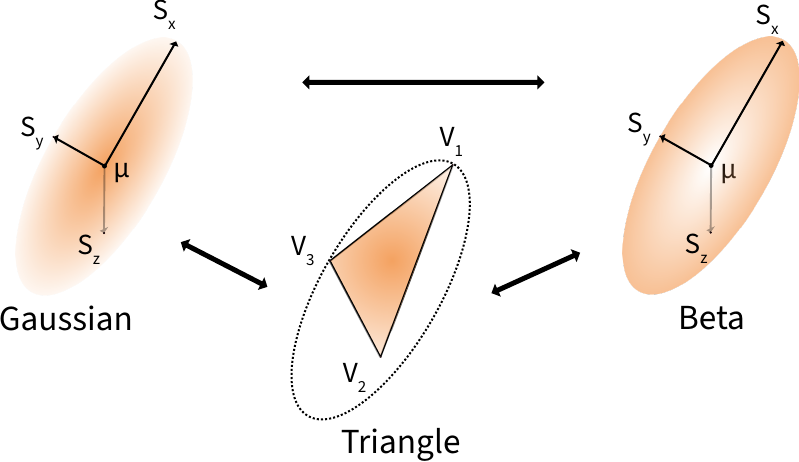}
    \caption{Parameter inheritance across primitive type
    conversions. Compatible parameters are transferred directly;
    type-specific parameters are initialized to their defaults.}
    \label{fig:parameter_inheritance}
\end{figure}

\paragraph{Type Conversion}
For each primitive in $\mathcal{R}$, the target primitive
type is sampled from the categorical distribution
$\mathbf{p}_p$, preserving uncertainty in ambiguous regions
where two types receive similar probabilities and allowing
the representation to self-correct in subsequent
conversion steps.

To avoid cold restarts during type conversion, we introduce
a primitive inheritance scheme that transfers compatible
parameters between primitive types. Position $\boldsymbol{\mu}$, scale $\mathbf{s}$ (in
log-space), opacity $o$, and DC color $\mathbf{c}_0$ are
always inherited. Rotation $\mathbf{q}$ is inherited for
$\mathcal{G} \leftrightarrow \mathcal{B}$ conversions; for
any conversion involving $\mathcal{T}$, it is reset to
identity. Higher-order SH coefficients are inherited when
source and target match in capacity, otherwise truncated or
zero-padded.

For conversions into Triangles, vertices are placed
around the source centroid using the maximum scale radius
$s^{\max}_p = \max_k s_{p,k}$:
\begin{equation}
    \mathbf{v}_j \;=\; \boldsymbol{\mu}_p \,+\,
    s^{\max}_p\, \hat{\mathbf{e}}_j,
    \qquad j \in \{1, 2, 3\},
\end{equation}
where $\hat{\mathbf{e}}_j$ are unit directions chosen to
form an equilateral triangle in a local frame. For
conversions out of Triangles, the centroid of the
three vertices becomes the position and the maximum
vertex-to-centroid distance becomes the isotropic scale. Type-specific parameters like
Beta concentration $b$, spherical-Beta coefficients
$\mathbf{f}_{\text{SB}}$, and Triangle smoothness
$\sigma$, are initialized to their respective defaults.

After type conversion, the updated primitive set consists
of the converted primitives $\mathcal{R}'$ and the
remaining primitives $(\mathcal{P} \setminus \mathcal{R})$:
\begin{equation}
    \mathcal{P}' \;=\; (\mathcal{P} \setminus \mathcal{R})
    \cup \mathcal{R}'.
\end{equation}

\subsection{Densification Strategy}

We extend the densification of
ImprovedGS~\cite{deng2025improvingdensification3dgaussian} to
all three primitive types, replacing the MCMC-based
densification used by Beta-Splatting and Triangle-Splatting.
Per-primitive scores are computed by accumulating pixel-level
loss weighted by edge-map importance across training views;
candidates are then sampled proportionally to their scores
via weighted multinomial sampling.

Gaussians use the Long-Axis Split (LAS) from ImprovedGS. We
adapt LAS to the bounded Beta kernel by halving the parent's
scale for each child rather than applying volume-preserving
rescaling. Triangles use a 4-way planar midpoint split
following Triangle Splatting~\cite{Held2025Triangle}, with
cloning additionally enabled. Densification runs from
iterations $t_{\text{start}} = 500$ to
$t_{\text{end}} = 15\,000$.

\paragraph{Progressive Budget}
Following ImprovedGS, primitive growth is governed by a
progressive schedule. Given a global cap $C_{\max}$, the
total allowed count at iteration $t$ grows with the square
root of training progress:
\begin{equation}
    C(t) \;=\; \left\lfloor\,
    \sqrt{\frac{t - t_{\text{start}}}{t_{\text{end}}
    - t_{\text{start}}}} \;\cdot\; C_{\max}
    \,\right\rfloor.
\end{equation}

\paragraph{Adaptive Budgeting}
Rather than fixing a separate cap per type, $C(t)$ is split
among active primitive types in proportion to their current
populations. Let $K$ denote the number of active types. To
prevent any type from being starved early in training, before
conversion has had a chance to populate it, each type's count
is first floored at a minimum share:
\begin{equation}
    \tilde{n}_i \;=\; \max\!\left(\, n_i,\;\;
    \phi \cdot \frac{C(t)}{K} \,\right),
\end{equation}
where $n_i$ is the current count of type $i$ and
$\phi = 0.15$ in our experiments. The per-type budget is
then a share of $C(t)$:
\begin{equation}
    C_i(t) \;=\; C(t) \cdot \frac{\tilde{n}_i}{\sum_j
    \tilde{n}_j},
\end{equation}
with $j$ ranging over active types. Per-type budgets shift
naturally as the primitive distribution evolves under
conversion.

\section{Experiments}
\label{sec:Experiments}

\renewcommand{\arraystretch}{0.78}
\begin{table*}[t]
  \caption{Quality comparison on Mip-NeRF 360, Deep Blending, and Tanks \& Temples Methods marked with $\dagger$ use results taken from prior publications. A dash ("-") indicates results not reported.}
  \label{tab:quality_metrics}
  \centering
  \resizebox{\textwidth}{!}{%
  \begin{tabular}{lccccccccc}
    \toprule
    \multirow{2}{*}{Method} & \multicolumn{3}{c}{Mip-NeRF 360} & \multicolumn{3}{c}{Deep Blending} & \multicolumn{3}{c}{Tanks \& Temples}\\
    \cmidrule(lr){2-4}\cmidrule(lr){5-7}\cmidrule(lr){8-10}
    & PSNR$\uparrow$ & SSIM$\uparrow$ & LPIPS$\downarrow$ & PSNR$\uparrow$ & SSIM$\uparrow$ & LPIPS$\downarrow$ & PSNR$\uparrow$ & SSIM$\uparrow$ & LPIPS$\downarrow$ \\
    \midrule
    3DGS ~\cite{kerbl3Dgaussians} & 27.845& 0.827& 0.203& 29.945& \cellcolor{third}0.908& 0.242& 23.806& 0.854& 0.169\\
    Zip-NeRF ~\cite{barron2023zipnerf} $^\dagger$& \cellcolor{third}28.550 & 0.829 &  0.189 &  - & - & - & 23.640 &  0.839 & - \\
    2DGS ~\cite{Huang2DGS2024}& 27.085& 0.809& 0.239& 29.598& 0.905& 0.261& 23.261& 0.834& 0.211\\
    Triangle-splatting ~\cite{Held2025Triangle}& 27.410& 0.822& 0.180& 29.020& 0.893& 0.249& 23.101& 0.857& \cellcolor{third}0.144\\
    3DCS ~\cite{held20243d}& 27.739& 0.820& 0.191& 29.726& 0.902& 0.239& 23.848& 0.850& 0.157\\
    Pixel-GS ~\cite{zhang2024pixelgs}$^\dagger$& 27.850&  0.834&  0.176& 28.920 &  0.893 & 0.250 &  23.710 &  0.853 & 0.152\\
    Mip-Splatting ~\cite{Yu2024MipSplatting} $^\dagger$& 27.790 &  0.827 &  0.203 & - & - & -& -& -& -\\
     Scaffold-GS ~\cite{lu2024scaffold} $^\dagger$& 27.980 & 0.824 & 0.207 & \cellcolor{third}30.210& 0.906& 0.254& 23.960& 0.853&  0.177\\
     Spec-Gaussians ~\cite{yang2024spec} $^\dagger$& 28.180& 0.835& 0.176& -& -& -& -& -& -\\
     3DGS-MCMC ~\cite{kheradmand20243d}& 28.332& \cellcolor{second}0.847& \cellcolor{second}0.171& 29.910& 0.906& 0.237& \cellcolor{first}24.665& 0.872& 0.147\\
    Beta-splatting ~\cite{liu2025deformablebetasplatting}& 28.443& 0.841& 0.177& 29.183& 0.906& 0.246& 24.557& 0.869& \cellcolor{third}0.144\\
    ImprovedGS ~\cite{deng2025improvingdensification3dgaussian}& 28.513& \cellcolor{second}0.847& \cellcolor{third}0.174& 30.199& \cellcolor{second}0.912& \cellcolor{second}0.230& 24.540& \cellcolor{third}0.874& 0.146\\\midrule
    Ours (1M)& \cellcolor{second}28.770& \cellcolor{third}0.842& 0.185& \cellcolor{second}30.310&\cellcolor{first}0.913& \cellcolor{third}0.236& \cellcolor{third}24.583& \cellcolor{second}0.875&  \cellcolor{second}0.143\\
    Ours& \cellcolor{first}28.913& \cellcolor{first}0.850&  \cellcolor{first}0.167& \cellcolor{first}30.338& \cellcolor{first}0.913& \cellcolor{first}0.229& \cellcolor{second}24.595& \cellcolor{first}0.877&  \cellcolor{first}0.136\\
    \bottomrule
  \end{tabular}%
  }
\end{table*}

We evaluate AMPS against state-of-the-art methods competing on
reconstruction fidelity in both quality and efficiency, and
further analyze heterogeneous primitive composition and
adaptive routing through ablations. More results and implementation details are provided in the supplementary.
\subsection{Experiment Setup}

\paragraph{Implementation}
Full implementation details and configurations
are provided in \autoref{sec:implementation_details}. We
follow the resolution scaling and train-test splits established
by 3DGS, and train all models for 30k iterations on a single
NVIDIA RTX A4500 GPU. Reported training times do
not include the one-time precomputation of specular and edge maps.

\paragraph{Metrics}
We evaluate reconstruction quality using PSNR, SSIM, and
LPIPS (vgg), and additionally report training time, rendering
time, storage, and primitive count. Throughout all tables,
the \colorbox{first}{first}, \colorbox{second}{second}, and \colorbox{third}{third} best results per metric are
highlighted.

\paragraph{Datasets}
Following standard practice in radiance field reconstruction,
we evaluate on Mip-NeRF 360~\cite{barron2022mipnerf360}, Tanks
and Temples~\cite{Knapitsch2017}, and Deep
Blending~\cite{DeepBlending2018}, covering indoor and outdoor
real-world scenes.

\paragraph{Baselines}
We compare against a broad set of recent state-of-the-art methods
spanning complementary directions: the foundational
3DGS~\cite{kerbl3Dgaussians} and the implicit reference
Zip-NeRF~\cite{barron2023zipnerf}; surface-aligned primitives
2DGS~\cite{Huang2DGS2024}, 3DCS~\cite{held20243d}, and
Triangle-Splatting~\cite{Held2025Triangle}; specularity-aware
Spec-Gaussians~\cite{yang2024spec} and
Beta-Splatting~\cite{liu2025deformablebetasplatting}; and
quality-oriented Gaussian refinements
Scaffold-GS~\cite{lu2024scaffold},
Mip-Splatting~\cite{Yu2024MipSplatting},
Pixel-GS~\cite{zhang2024pixelgs}, 3DGS-MCMC~\cite{kheradmand20243d},
and the concurrent
ImprovedGS~\cite{deng2025improvingdensification3dgaussian}.

We report AMPS at two operating points: a per-scene budget chosen for quality, and a fixed 1M-primitive cap that
demonstrates the strength of heterogeneous primitives under
constrained budgets.

\subsection{Results}
\label{sec:experiments_and_results}

\paragraph{Quantitative results}
\autoref{tab:quality_metrics} reports reconstruction quality across all
datasets. The clearest gains appear under budget pressure: at a fixed
1M-primitive cap, AMPS takes the best PSNR on Mip-NeRF 360 and Deep
Blending using 3--4$\times$ fewer primitives than MCMC-based methods.
When budget is unconstrained, AMPS still leads all metrics on Mip-NeRF
360 and Deep Blending and the perceptual metrics on Tanks \& Temples,
exceeding Beta-Splatting and 3DGS-MCMC by 0.47 and 0.58~dB on
Mip-NeRF 360. Per-scene breakdowns are in
\autoref{sec:per_scene_results}.

\begin{figure*}[!tbp]
    \centering
    \setlength{\tabcolsep}{0.5pt}
    \renewcommand{\arraystretch}{0}
    \begin{tabular}{cccccc}

    & Ground Truth & Beta-Splatting & 3DGS-MCMC & ImprovedGS & \textbf{Ours} \\[2.5pt]

    \raisebox{22pt}{\rotatebox{90}{\small Bonsai}} & \spyimg{0.196\linewidth}{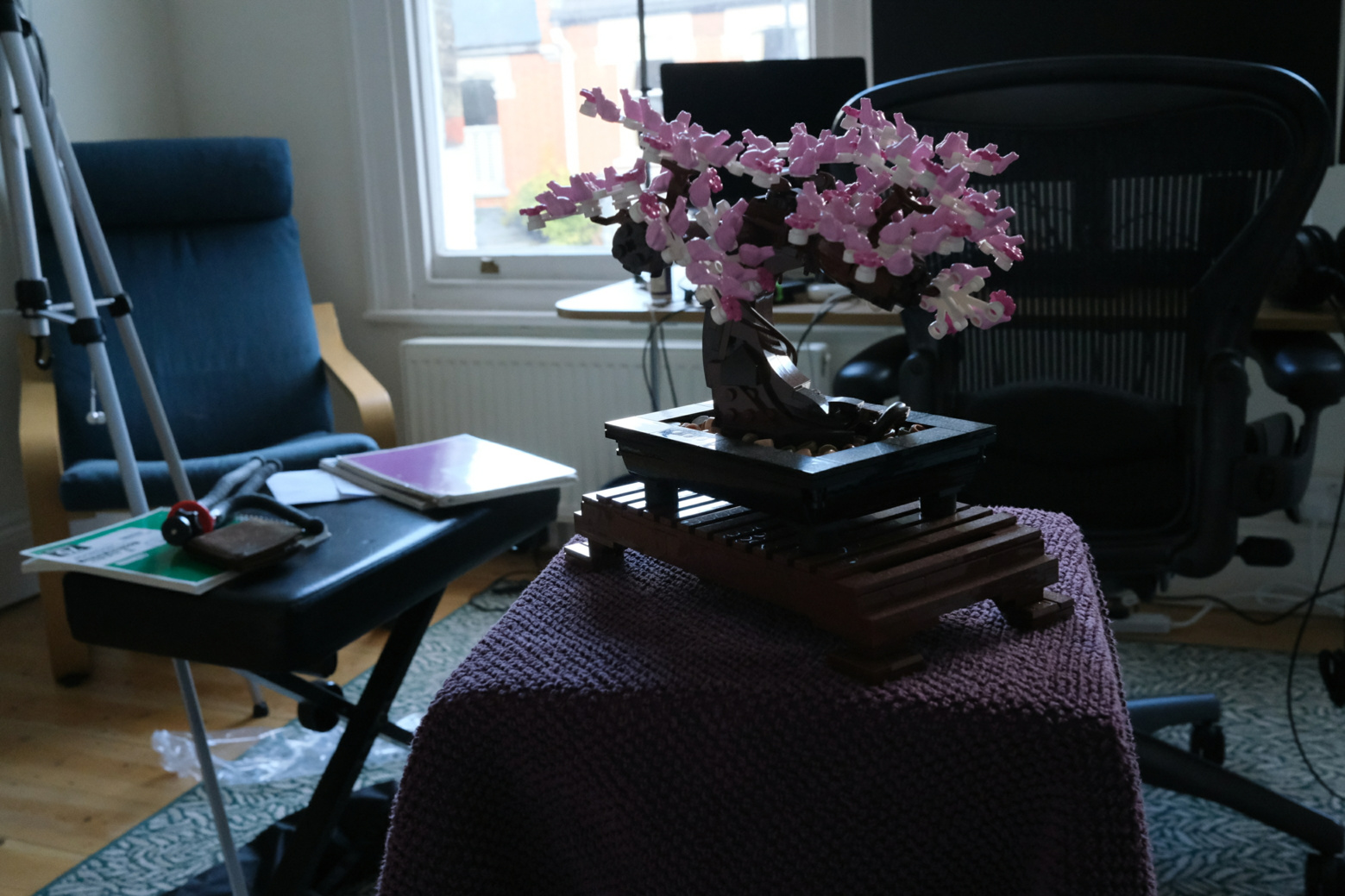}{1.62,1.13}{1.25,0.7}& \spyimg{0.196\linewidth}{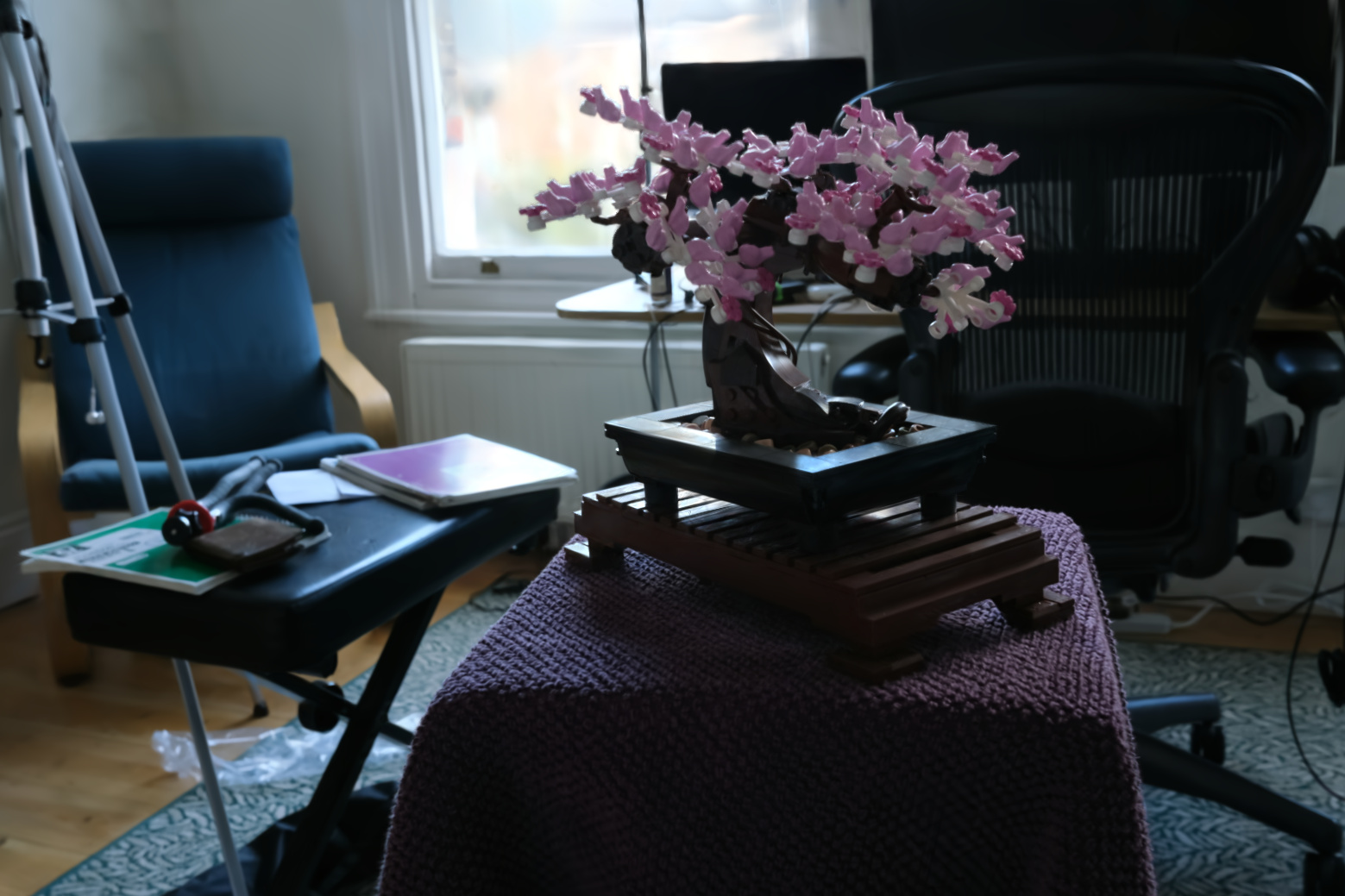}{1.62,1.13}{1.25,0.7}& \spyimg{0.196\linewidth}{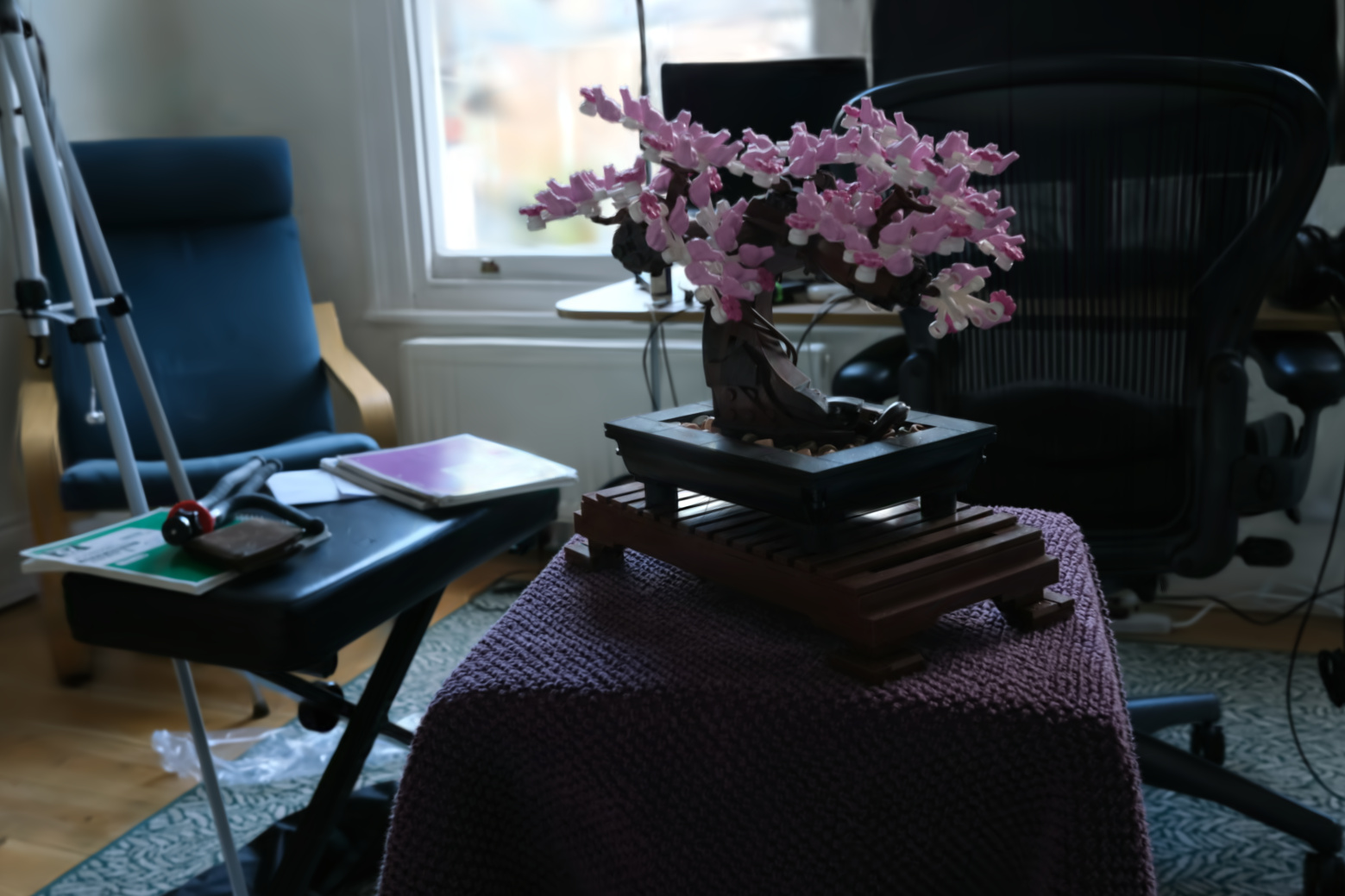}{1.62,1.13}{1.25,0.7}& \spyimg{0.196\linewidth}{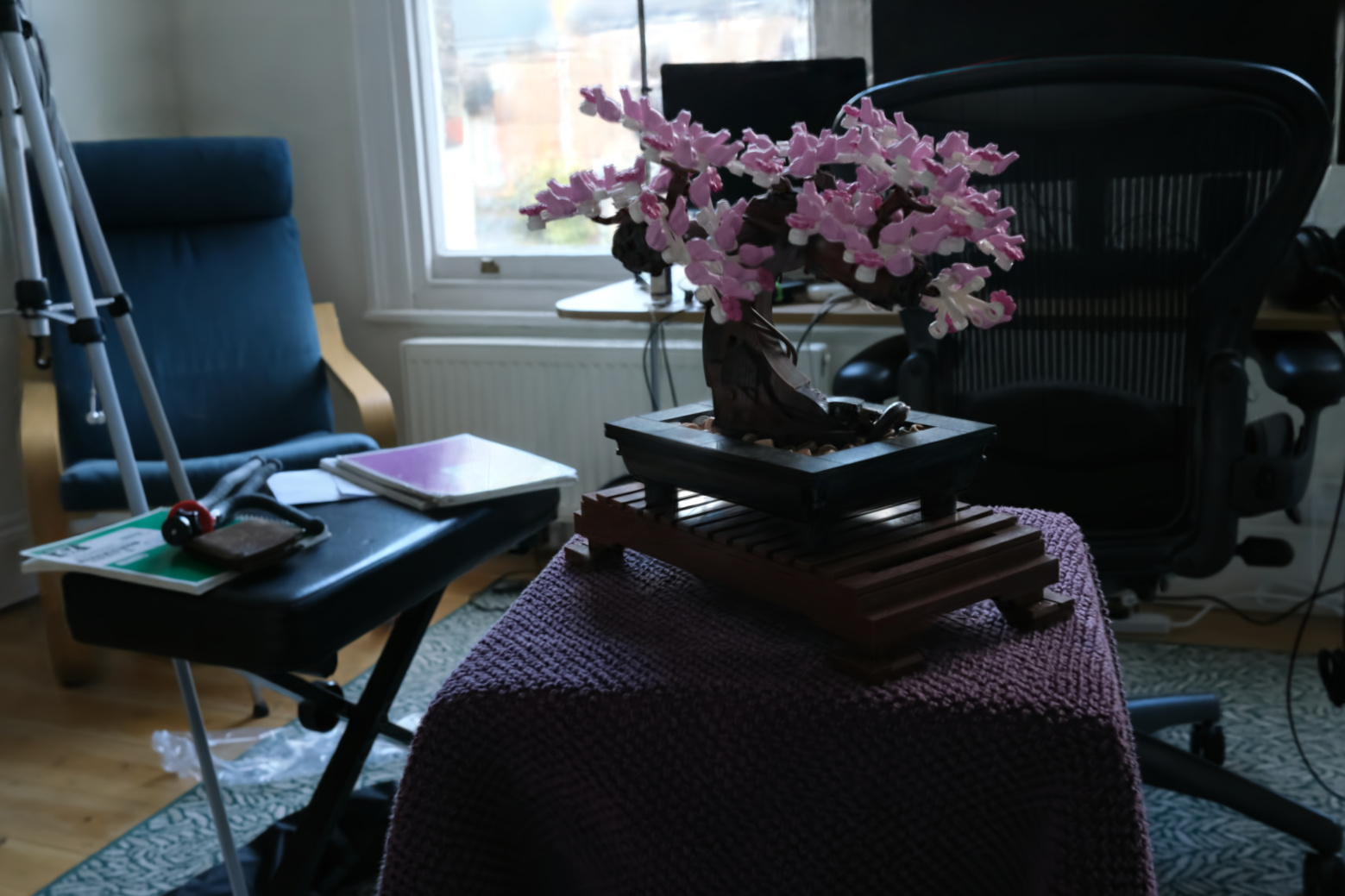}{1.62,1.13}{1.25,0.7}&\spyimg{0.196\linewidth}{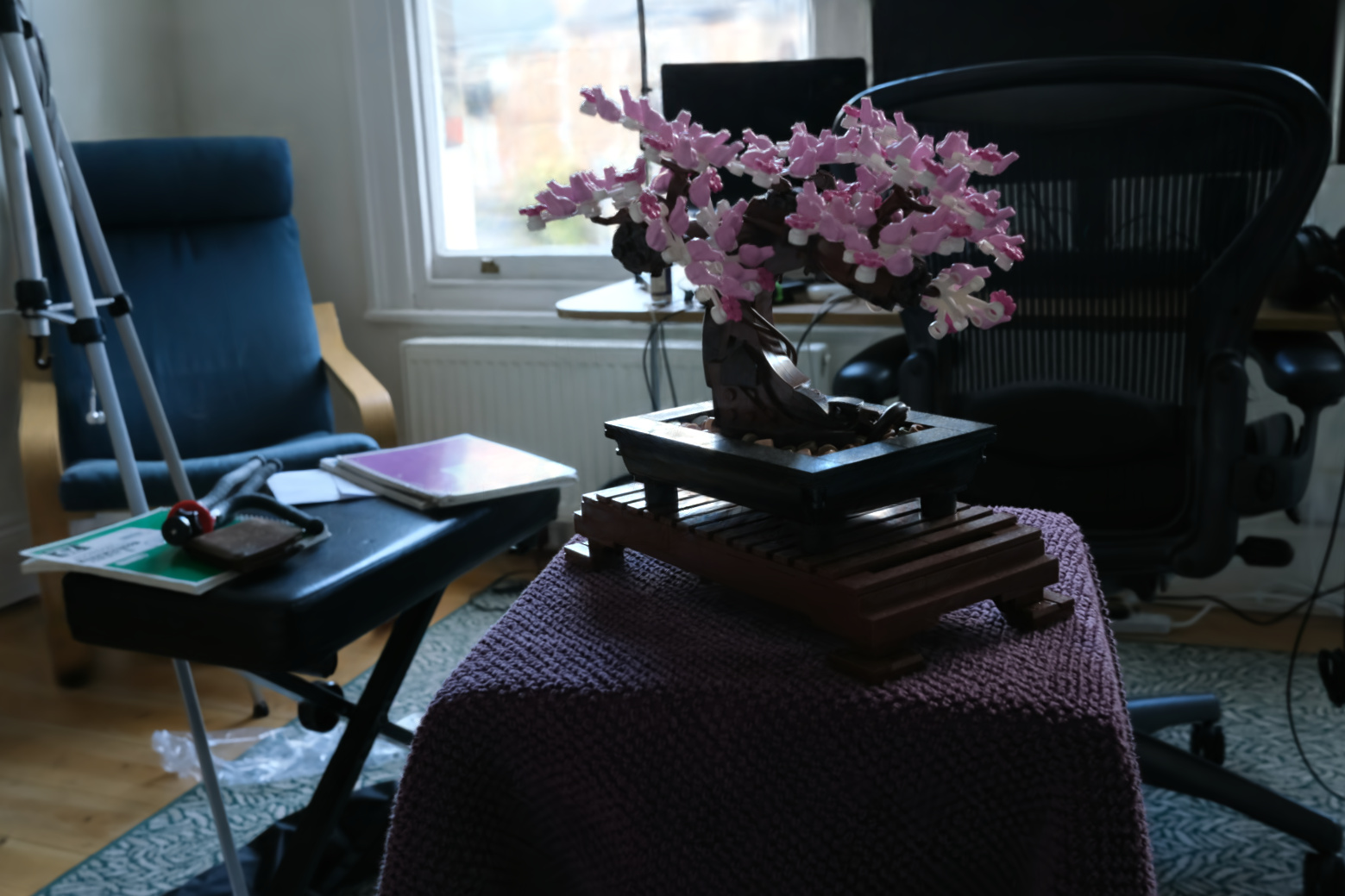}{1.62,1.13}{1.25,0.7}\\[2pt]

    \raisebox{22pt}{\rotatebox{90}{\small Garden}} &
    \spyimg{0.196\linewidth}{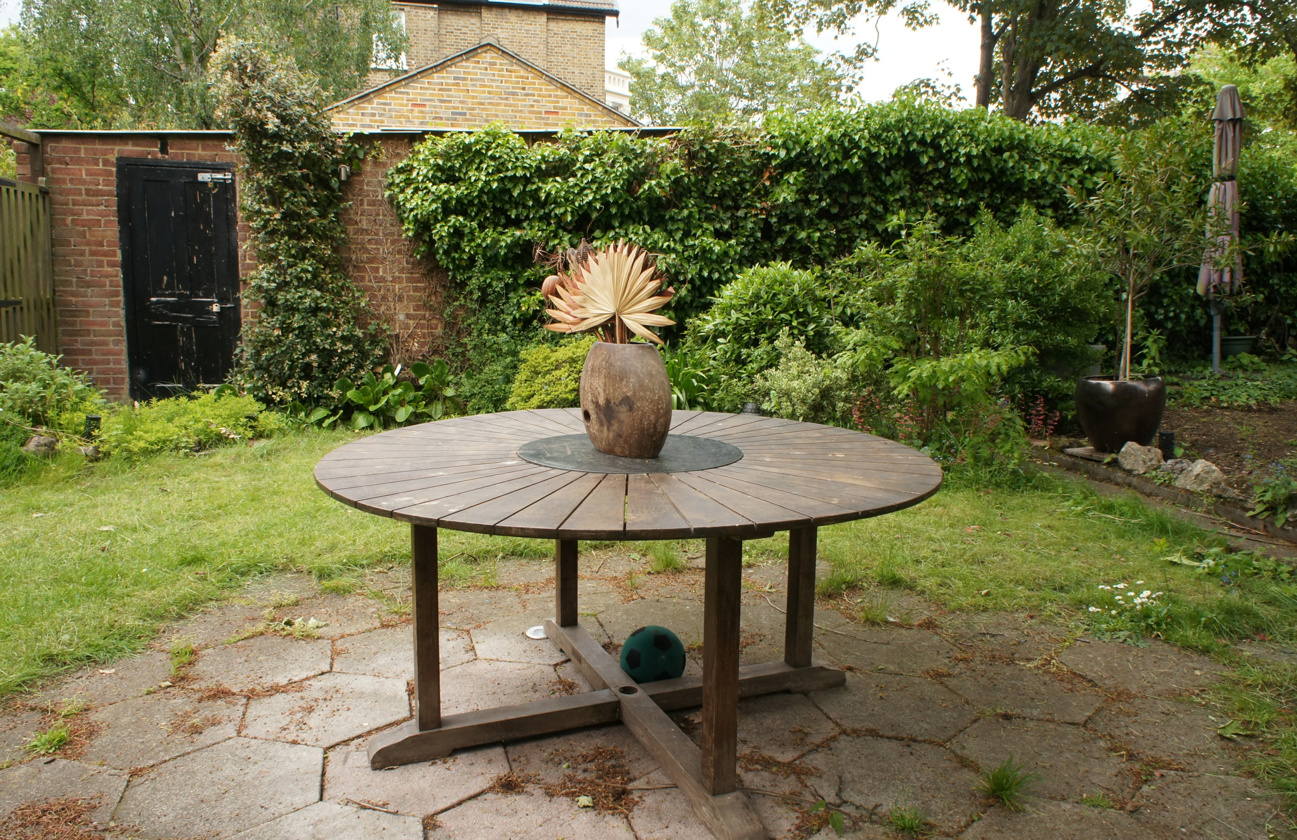}{1.45,2.05}{3.4,1.65}&
    \spyimg{0.196\linewidth}{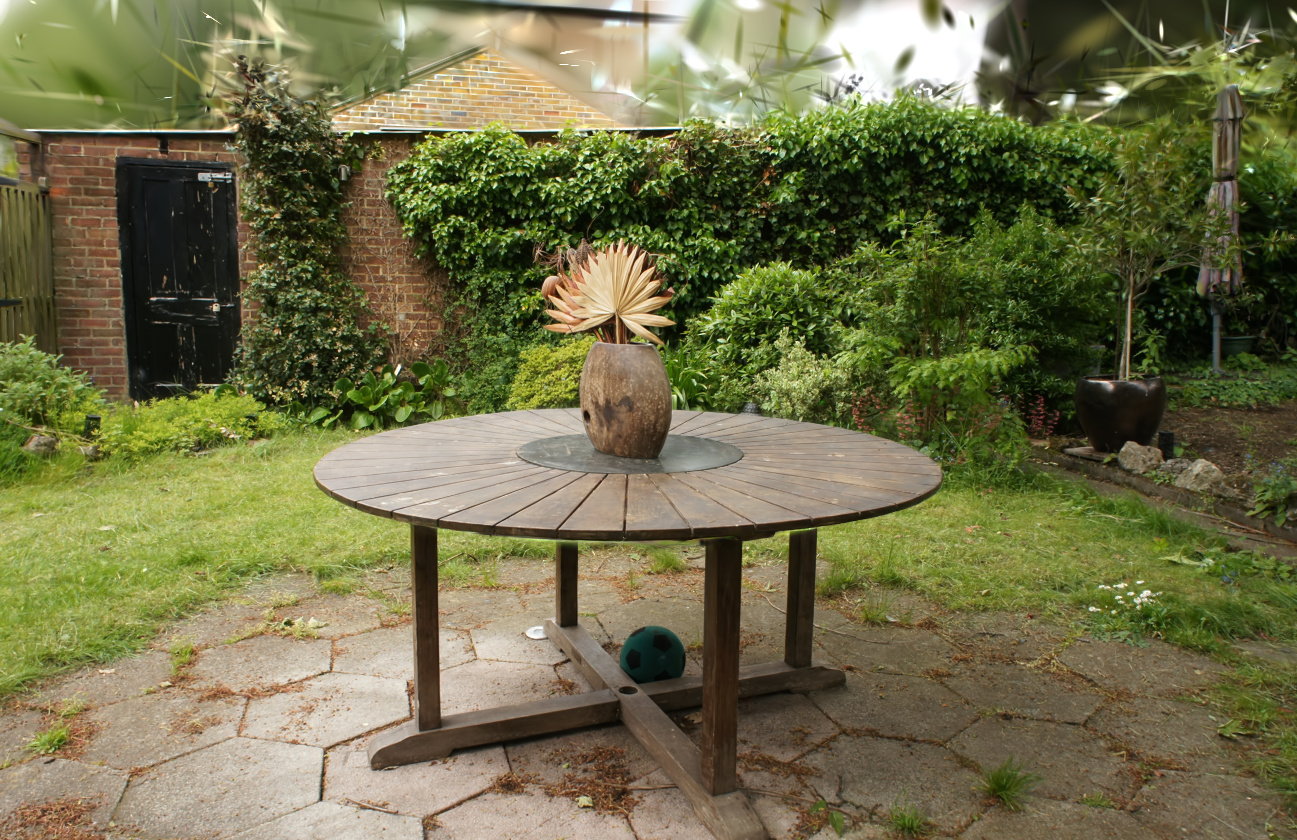}{1.45,2.05}{3.4,1.65}&
    \spyimg{0.196\linewidth}{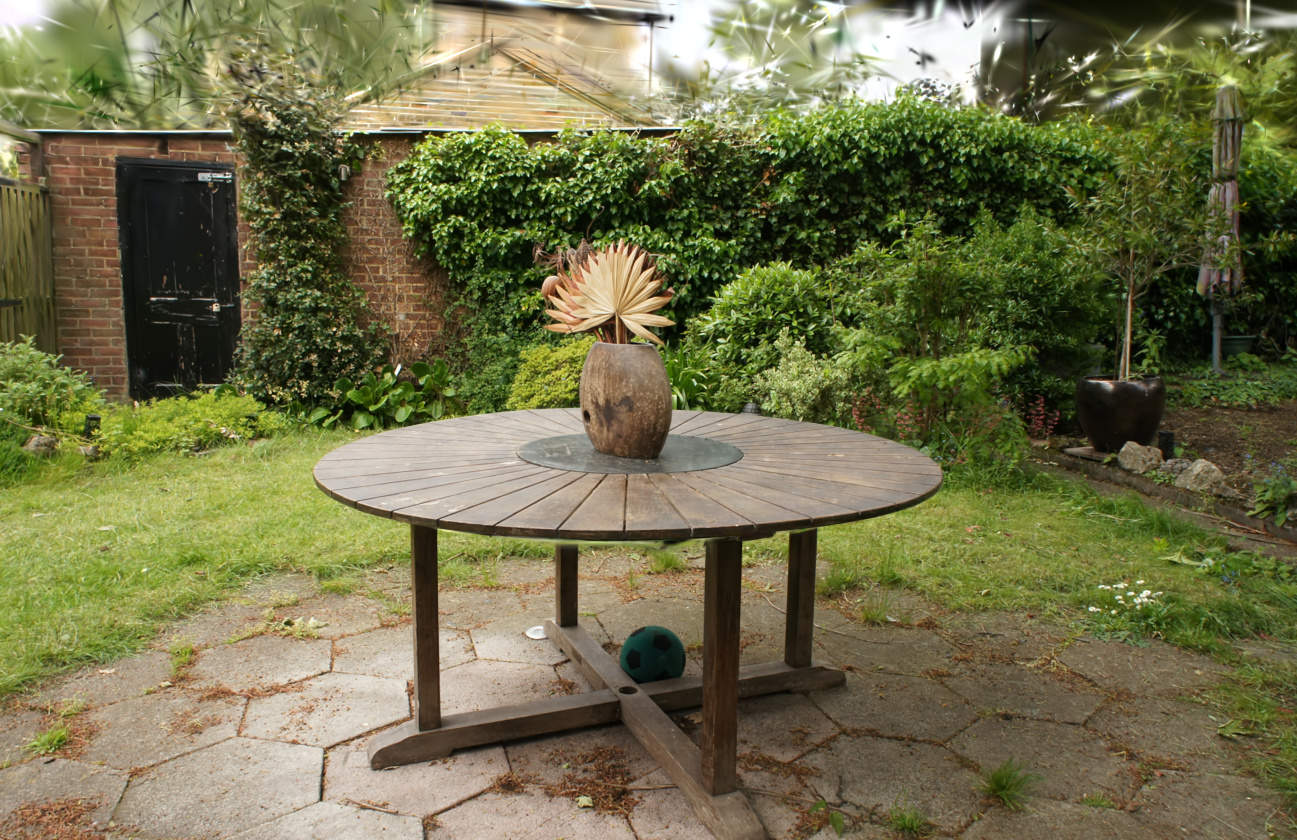}{1.45,2.05}{3.4,1.65}&
    \spyimg{0.196\linewidth}{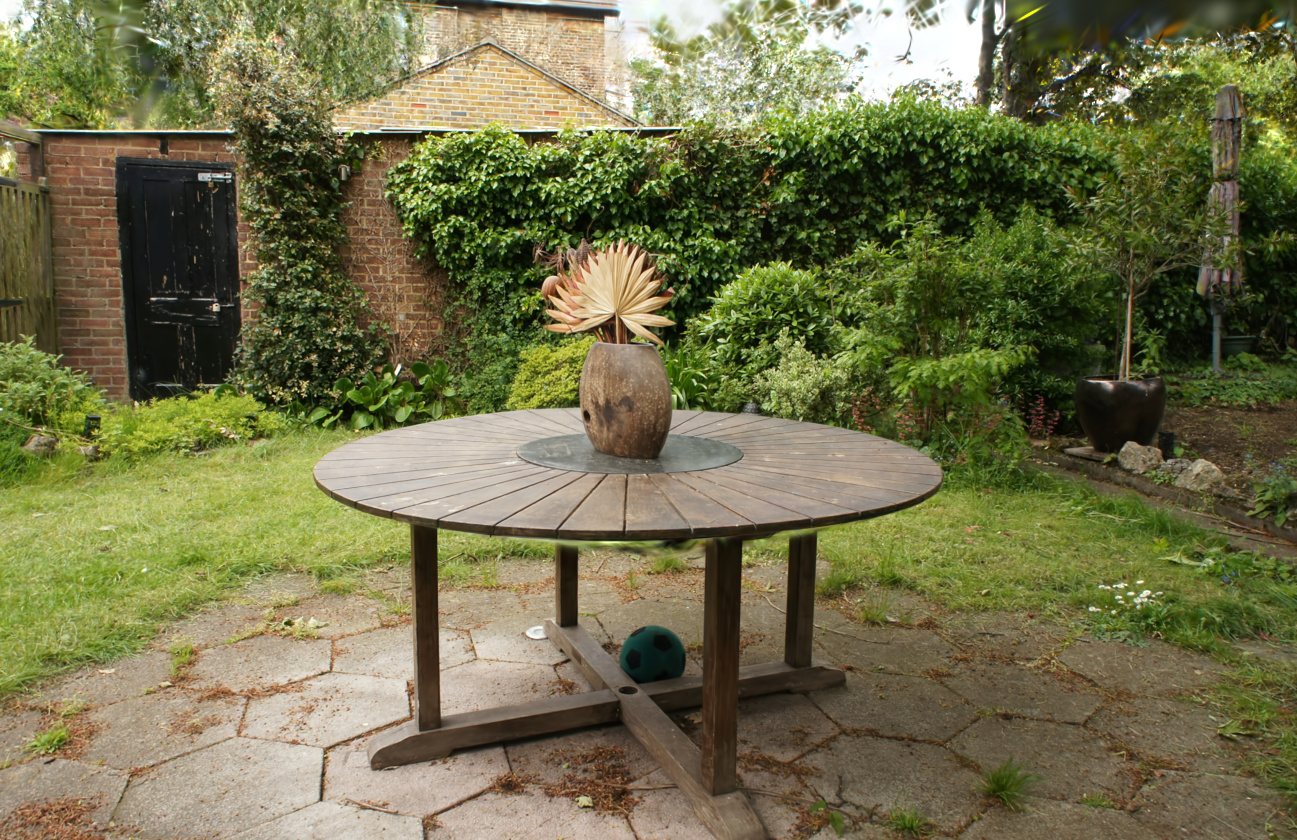}{1.45,2.05}{3.4,1.65}&
    \spyimg{0.196\linewidth}{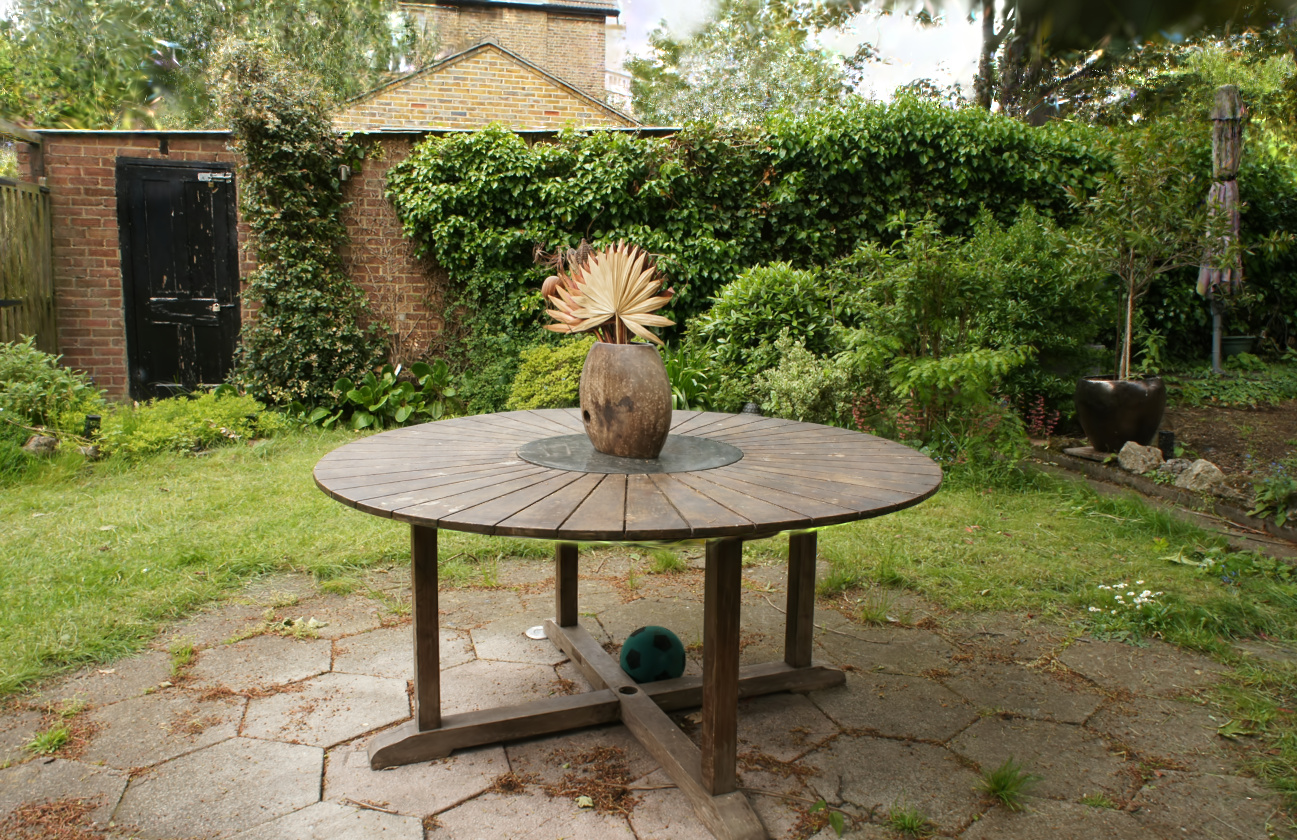}{1.45,2.05}{3.4,1.65} \\[2pt]

    \raisebox{20pt}{\rotatebox{90}{\small Bicycle}} & \spyimgtwo{0.196\linewidth}{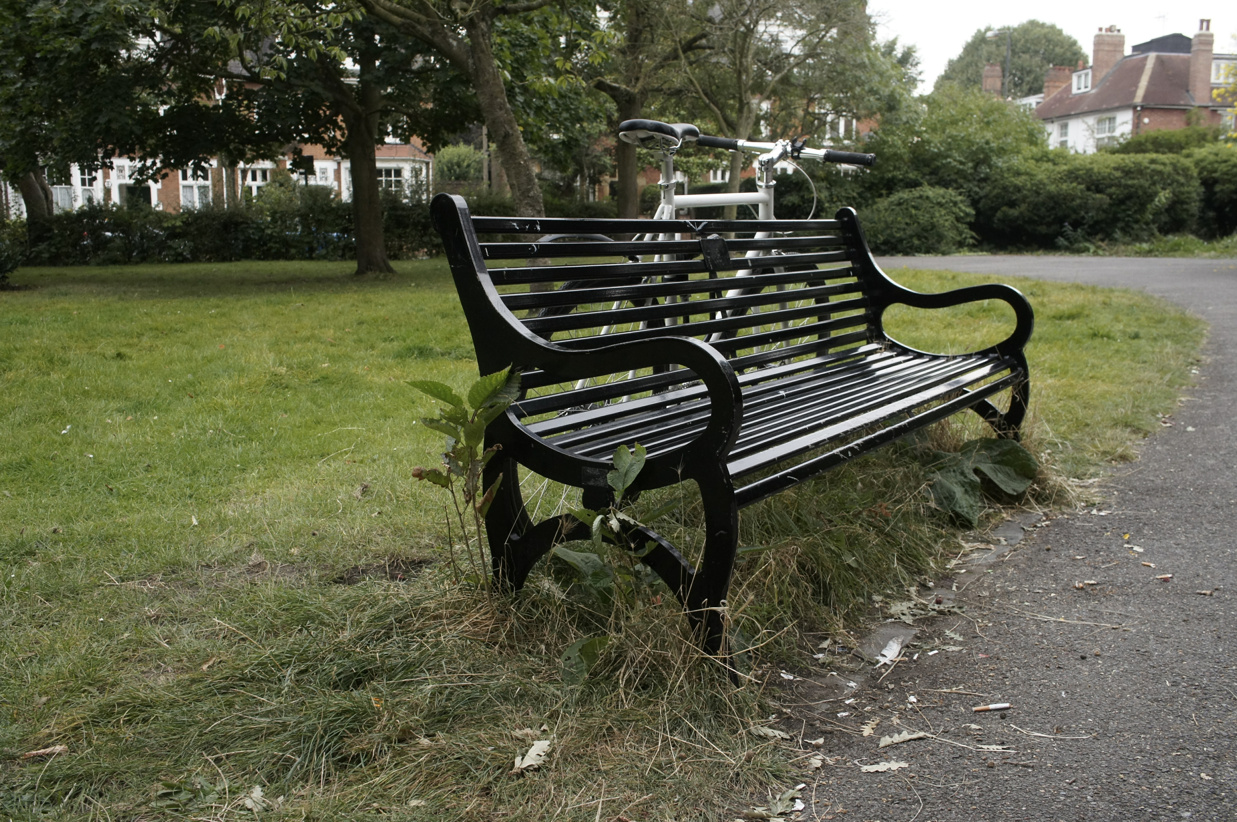}{2.45,1.32}{1.25,0.7}{2.8,2.1}{3.4,0.6}& \spyimgtwo{0.196\linewidth}{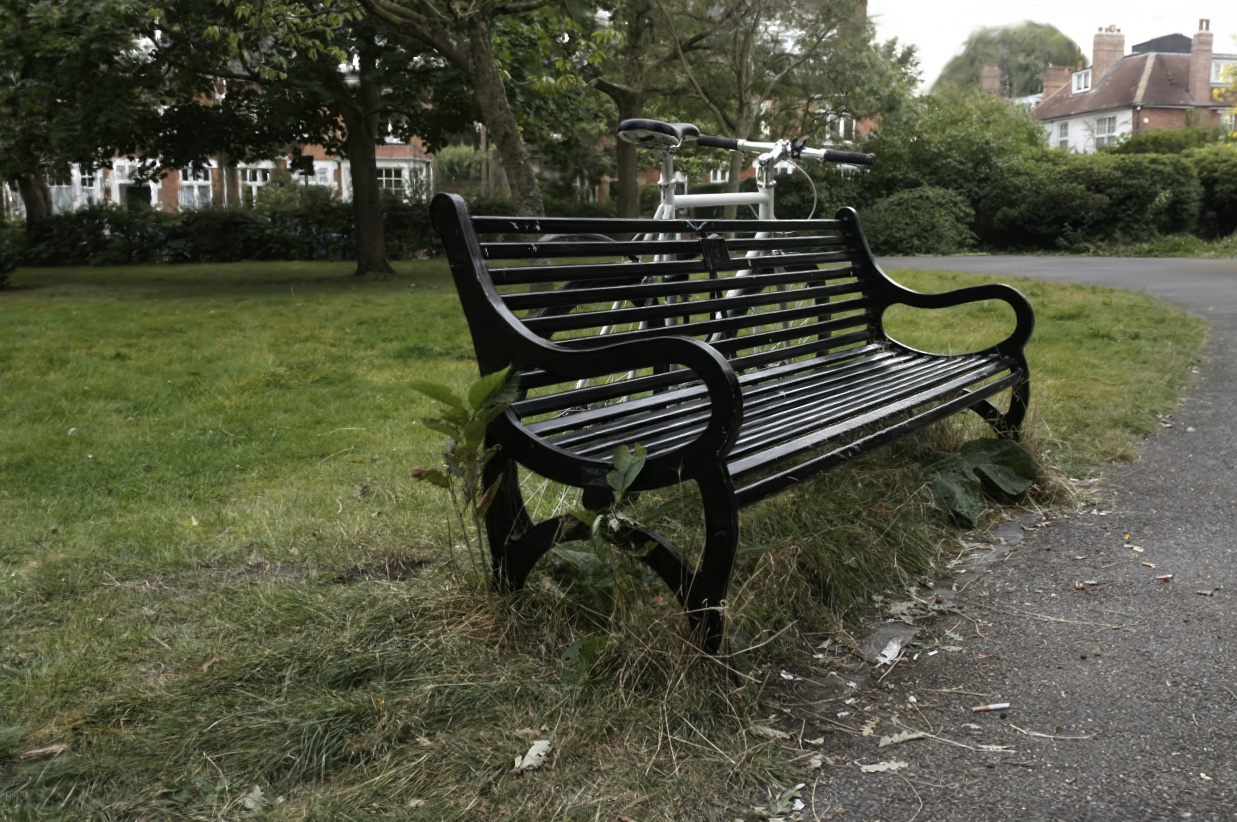}{2.45,1.32}{1.25,0.7}{2.8,2.1}{3.4,0.6}& \spyimgtwo{0.196\linewidth}{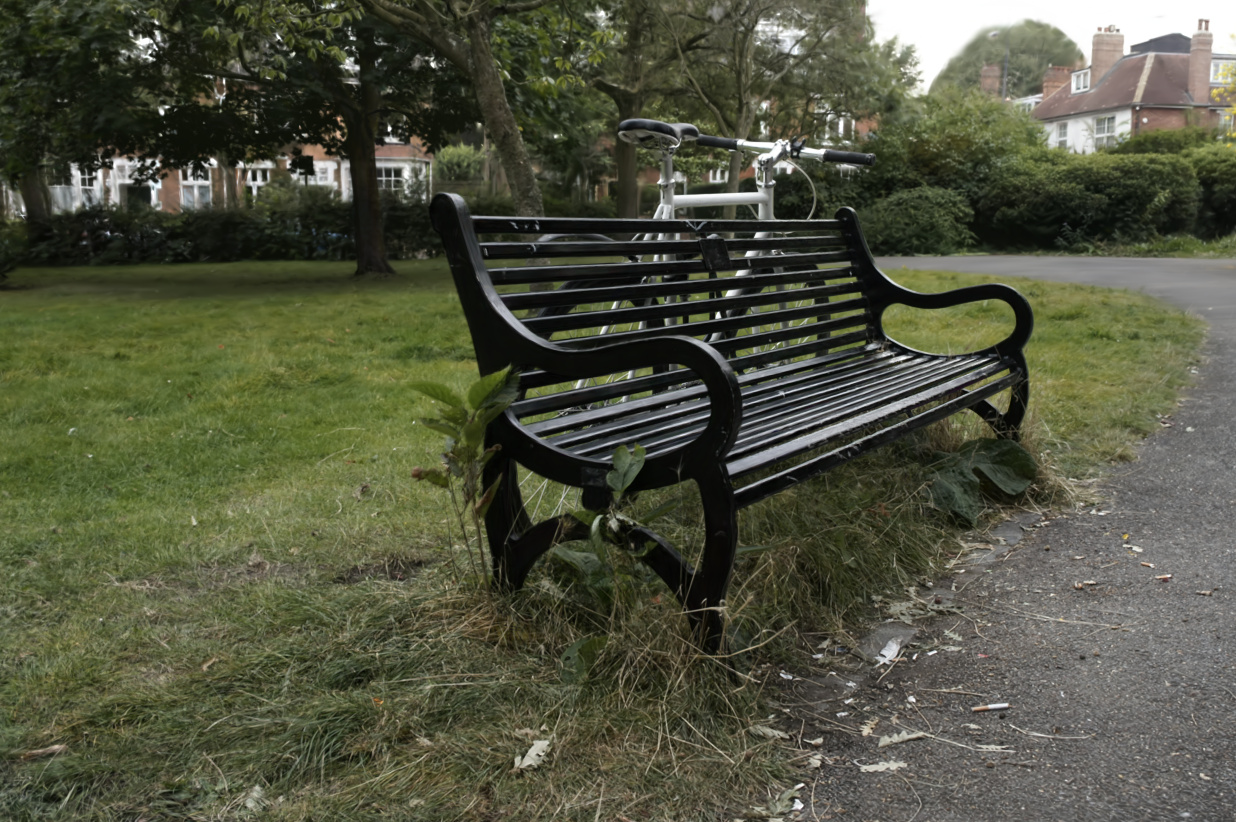}{2.45,1.32}{1.25,0.7}{2.8,2.1}{3.4,0.6}& \spyimgtwo{0.196\linewidth}{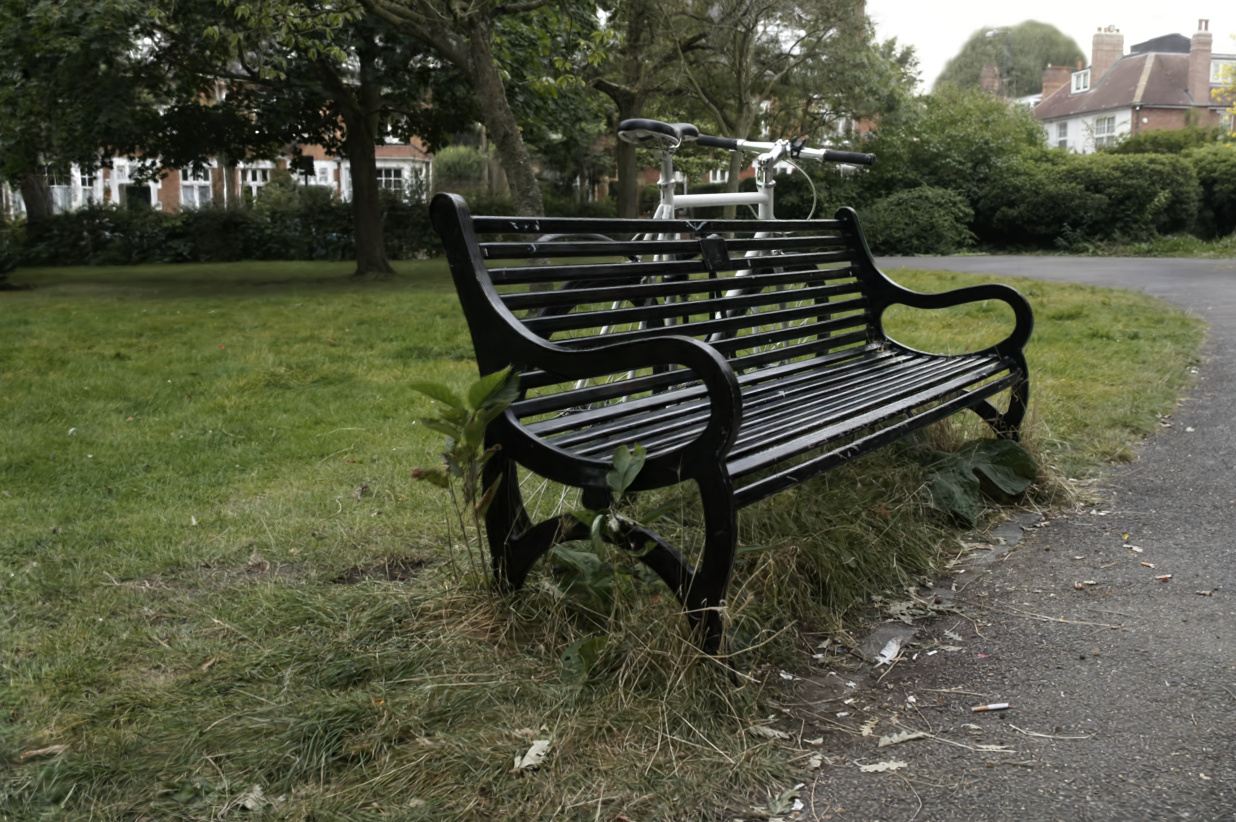}{2.45,1.32}{1.25,0.7}{2.8,2.1}{3.4,0.6}&\spyimgtwo{0.196\linewidth}{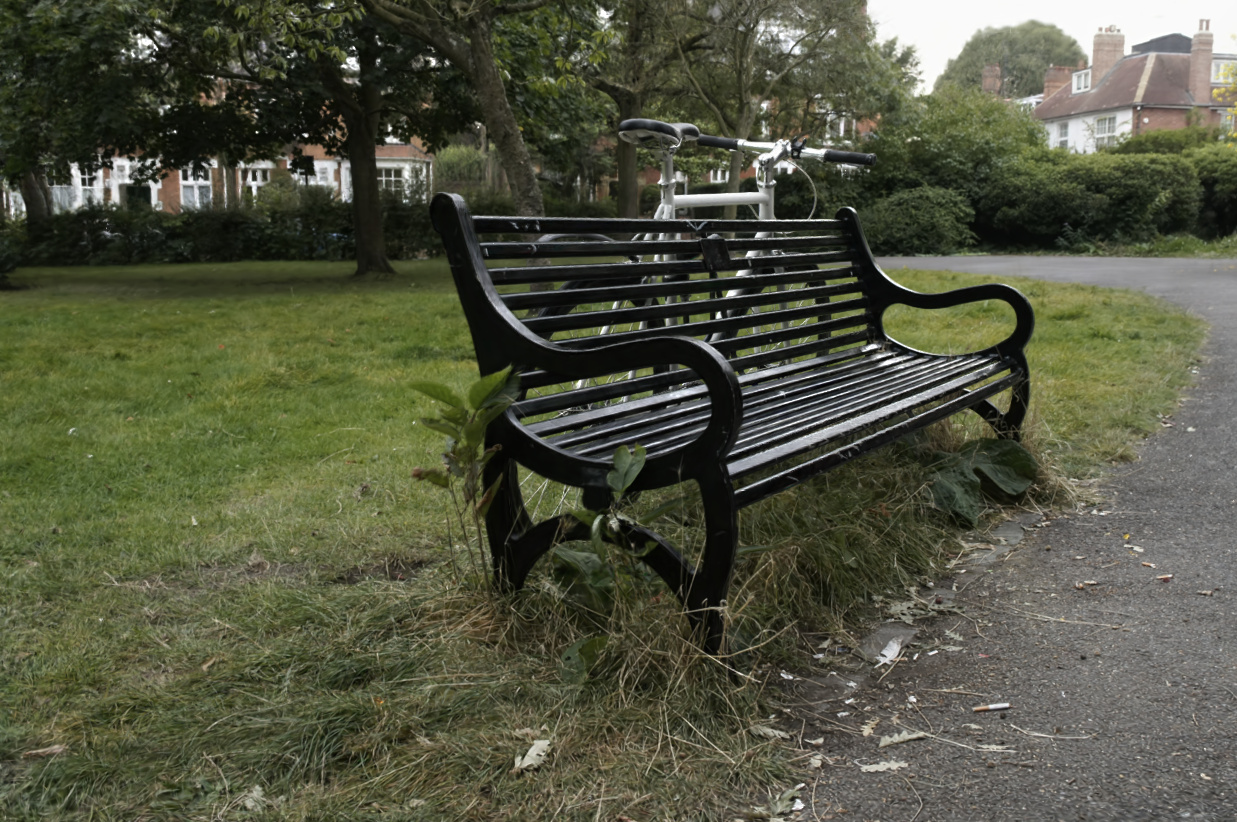}{2.45,1.32}{1.25,0.7}{2.8,2.1}{3.4,0.6}\\[2pt]
    \end{tabular}
    \caption{Qualitative comparison across baseline methods (columns)
    and representative scenes (rows). Yellow boxes mark zoomed regions
    chosen for specular content, fine detail, and far backgrounds.
    Additional scenes are shown in Suppl.~\autoref{fig:results_visual_suppl}.}
    \label{fig:results_visual}
\end{figure*}

\begin{figure*}[!tbp]
    \centering
    \setlength{\tabcolsep}{1pt}
    \renewcommand{\arraystretch}{0}
    \begin{tabular}{lcccc}

    & Render & Gaussians & Beta & Triangles \\[2pt]

    \raisebox{15pt}{\rotatebox{90}{\small\hspace{8pt}Bonsai}} &
    \includegraphics[width=0.235\textwidth]{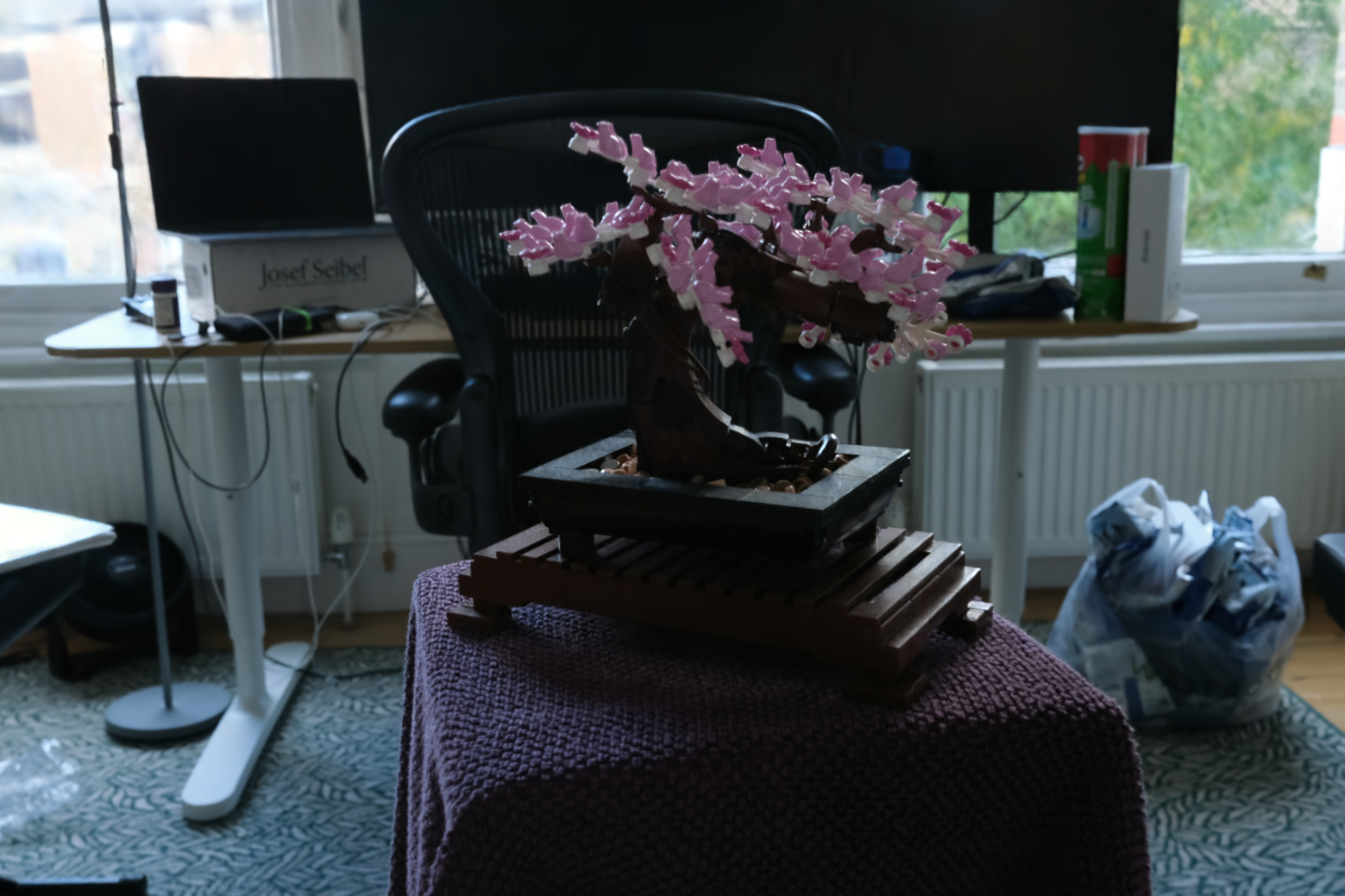} &
    \includegraphics[width=0.235\textwidth]{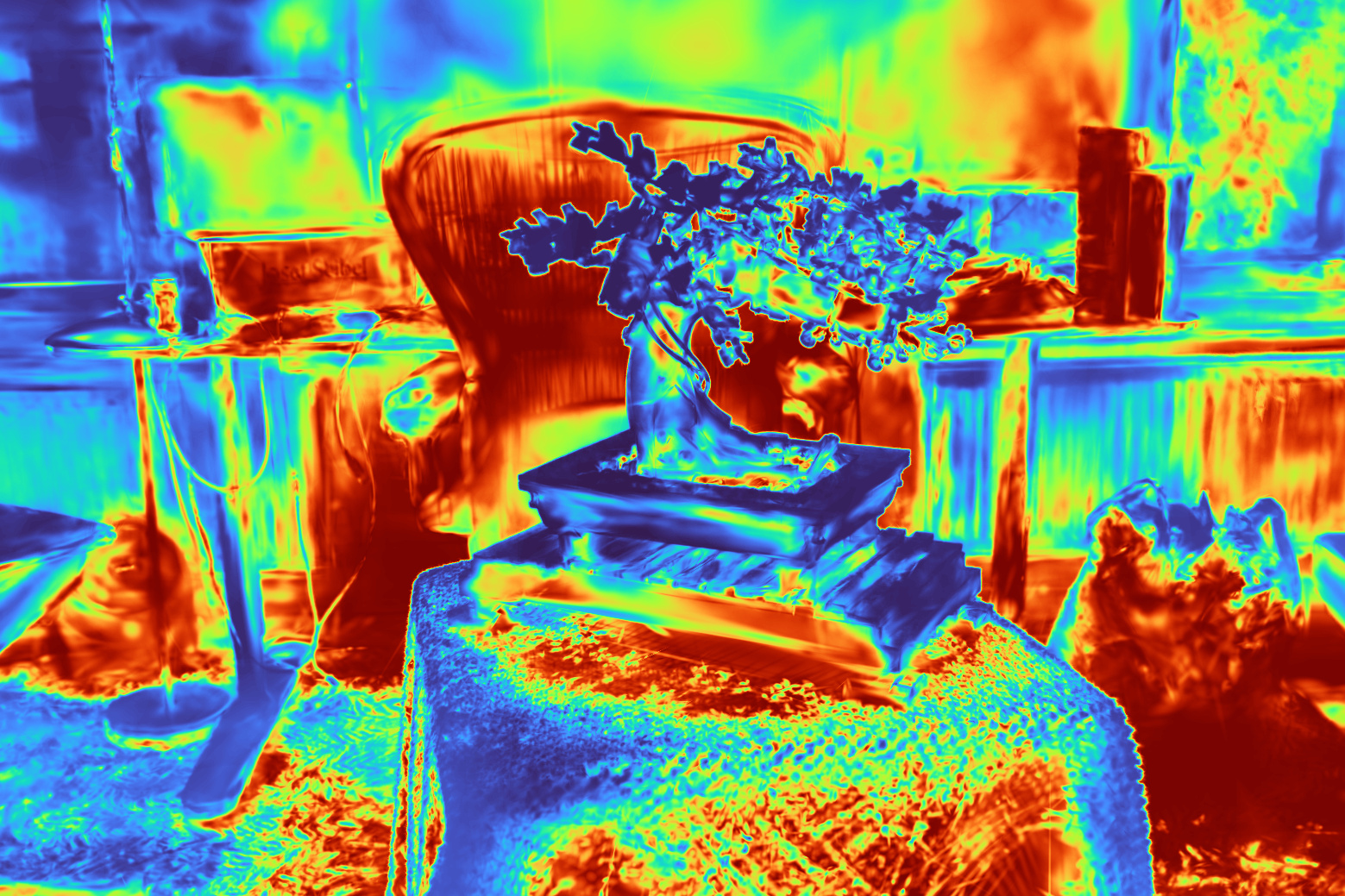} &
    \includegraphics[width=0.235\textwidth]{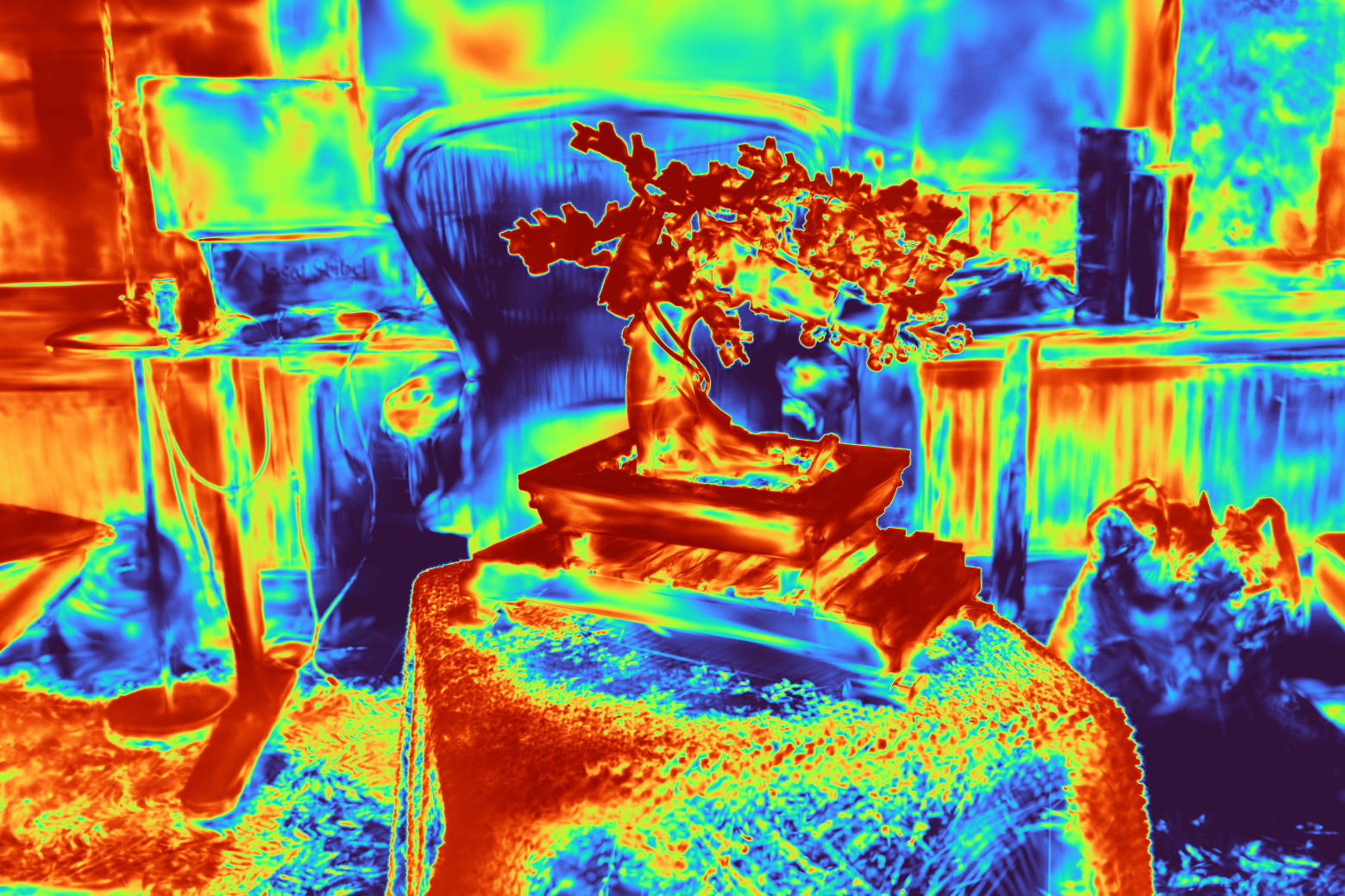} &
    \includegraphics[width=0.235\textwidth]{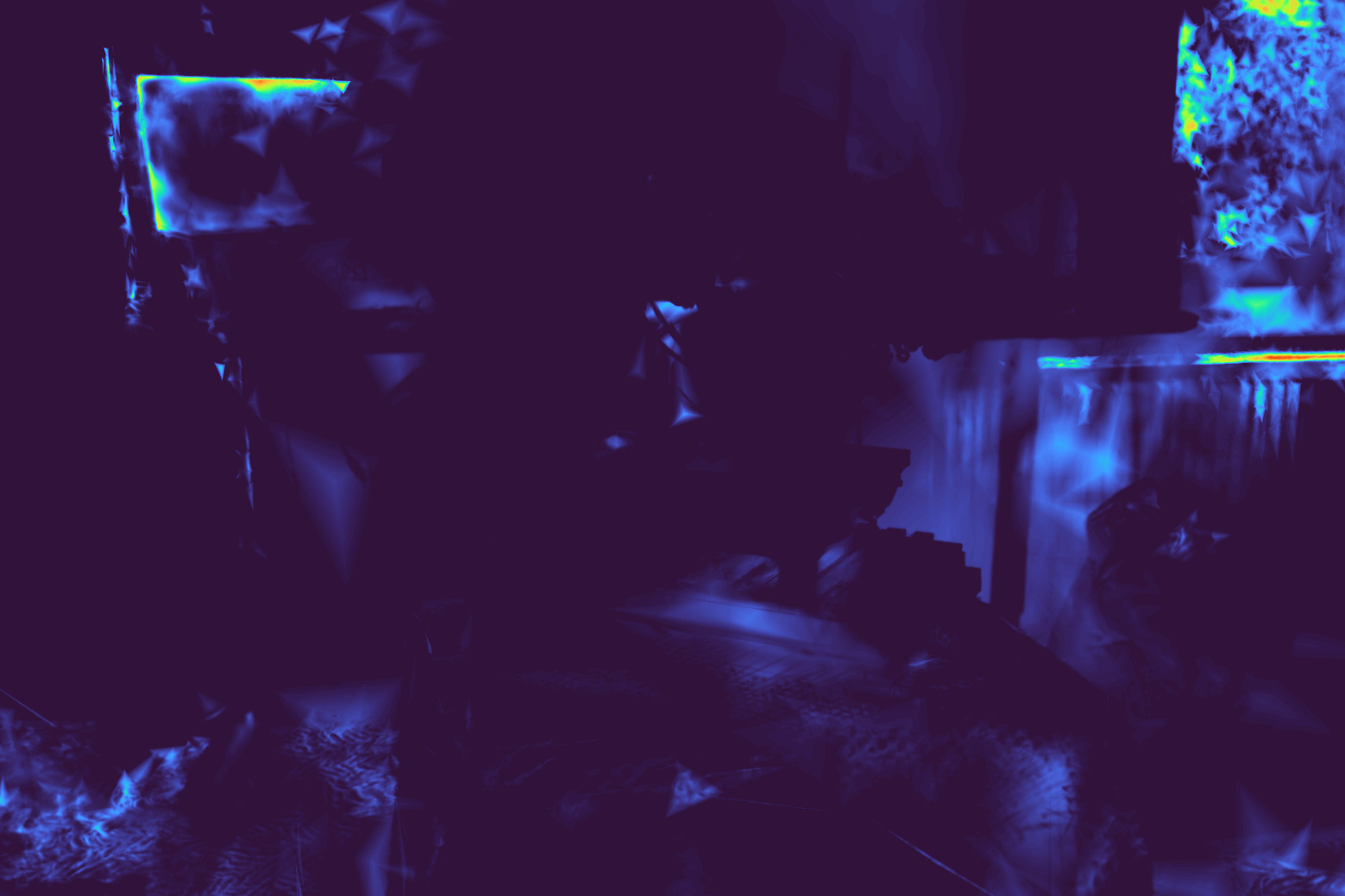} \\[2pt]

    \raisebox{15pt}{\rotatebox{90}{\small\hspace{8pt}Garden}} &
    \includegraphics[width=0.235\textwidth]{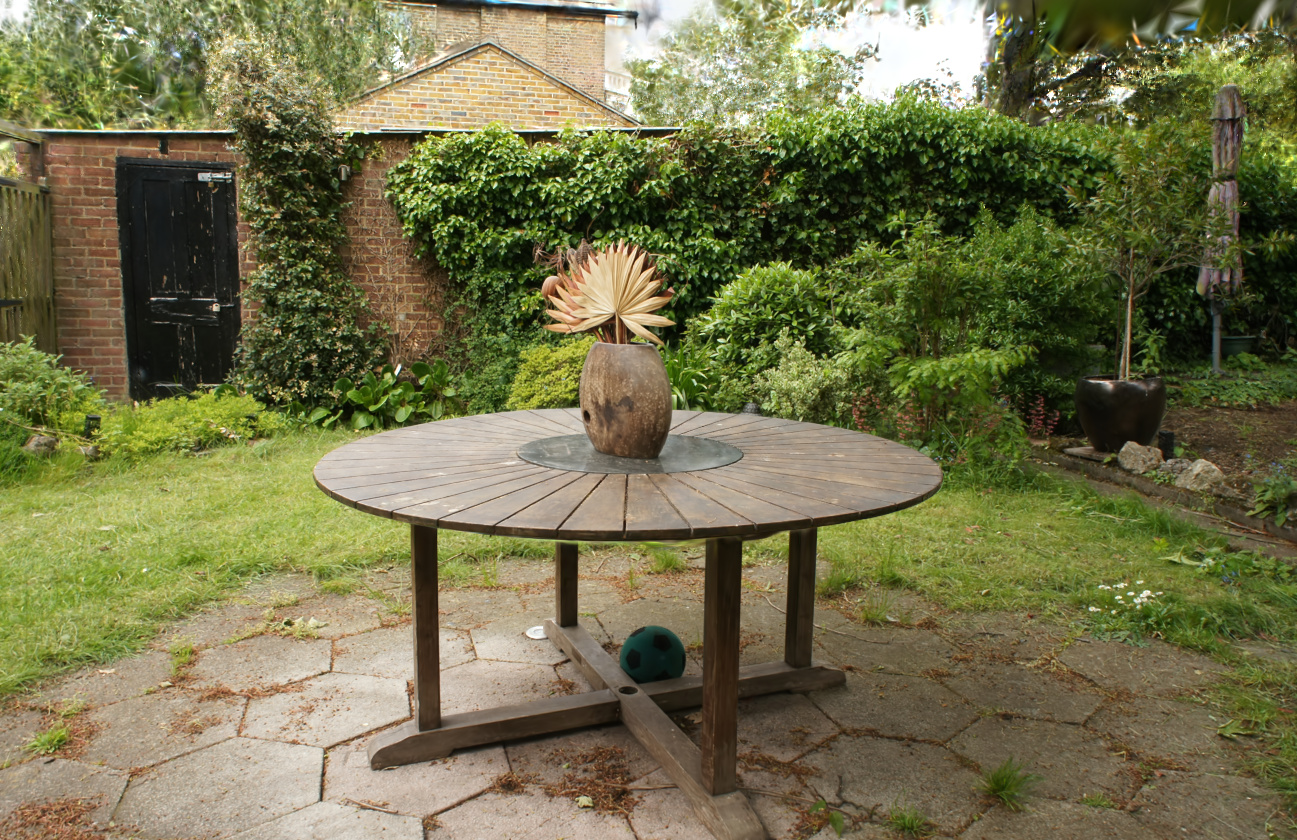} &
    \includegraphics[width=0.235\textwidth]{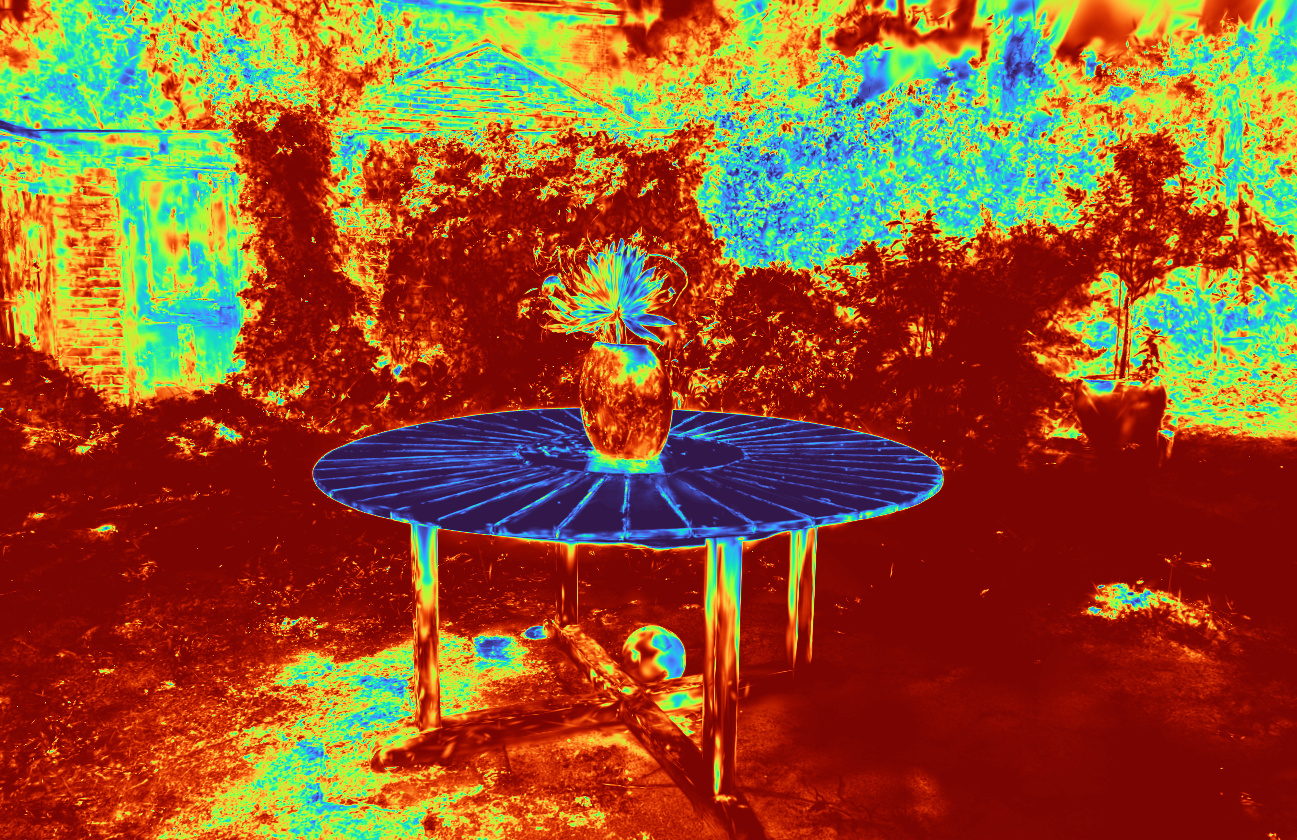} &
    \includegraphics[width=0.235\textwidth]{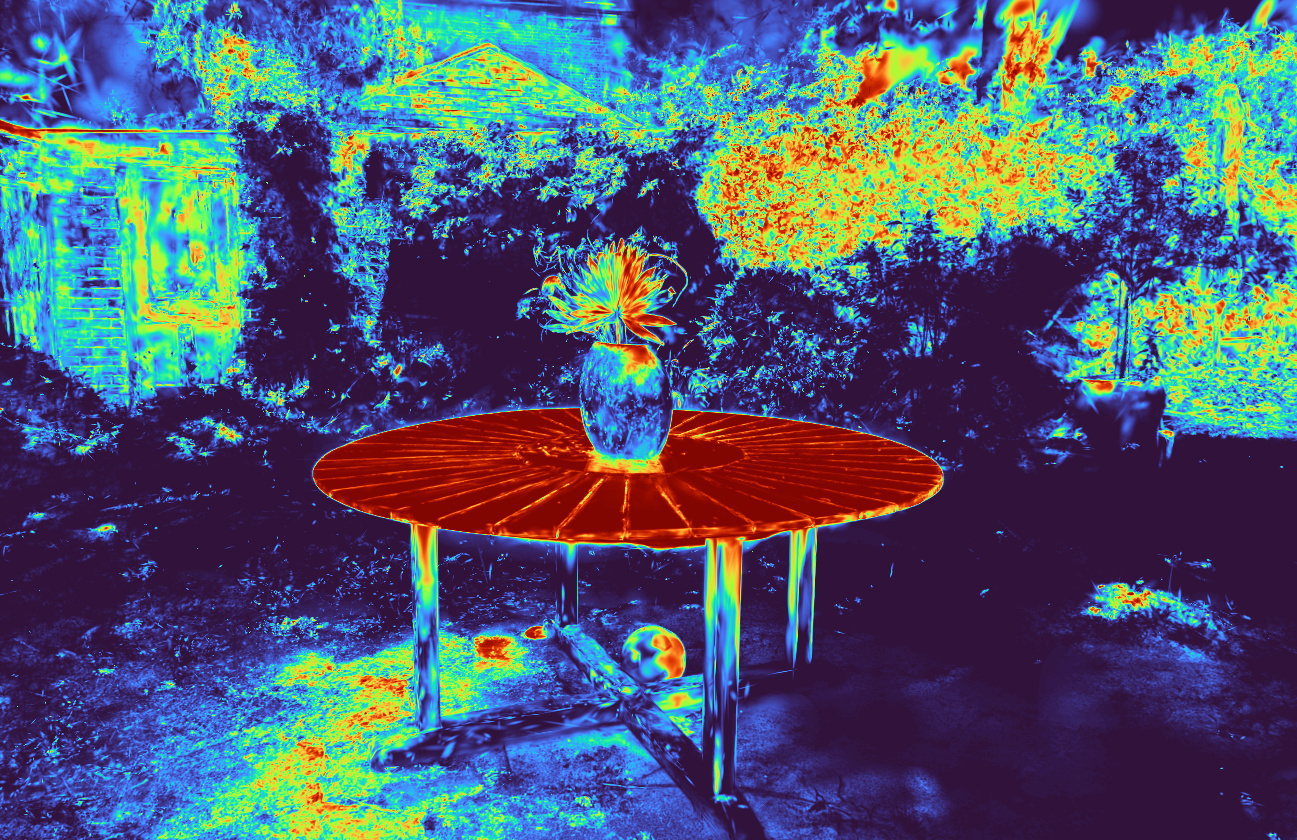} &
    \includegraphics[width=0.235\textwidth]{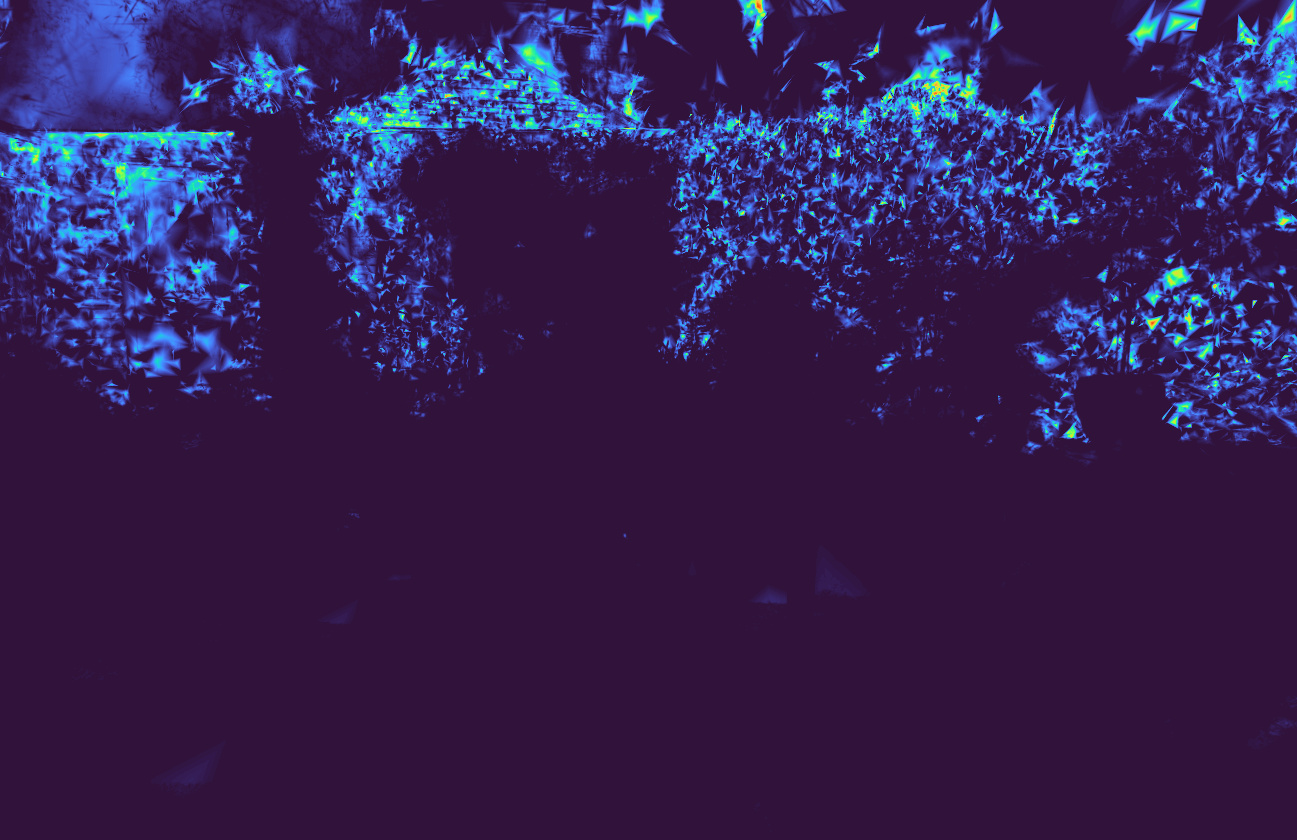} \\[2pt]

    \raisebox{15pt}{\rotatebox{90}{\small\hspace{8pt}Room}} &
    \includegraphics[width=0.235\textwidth]{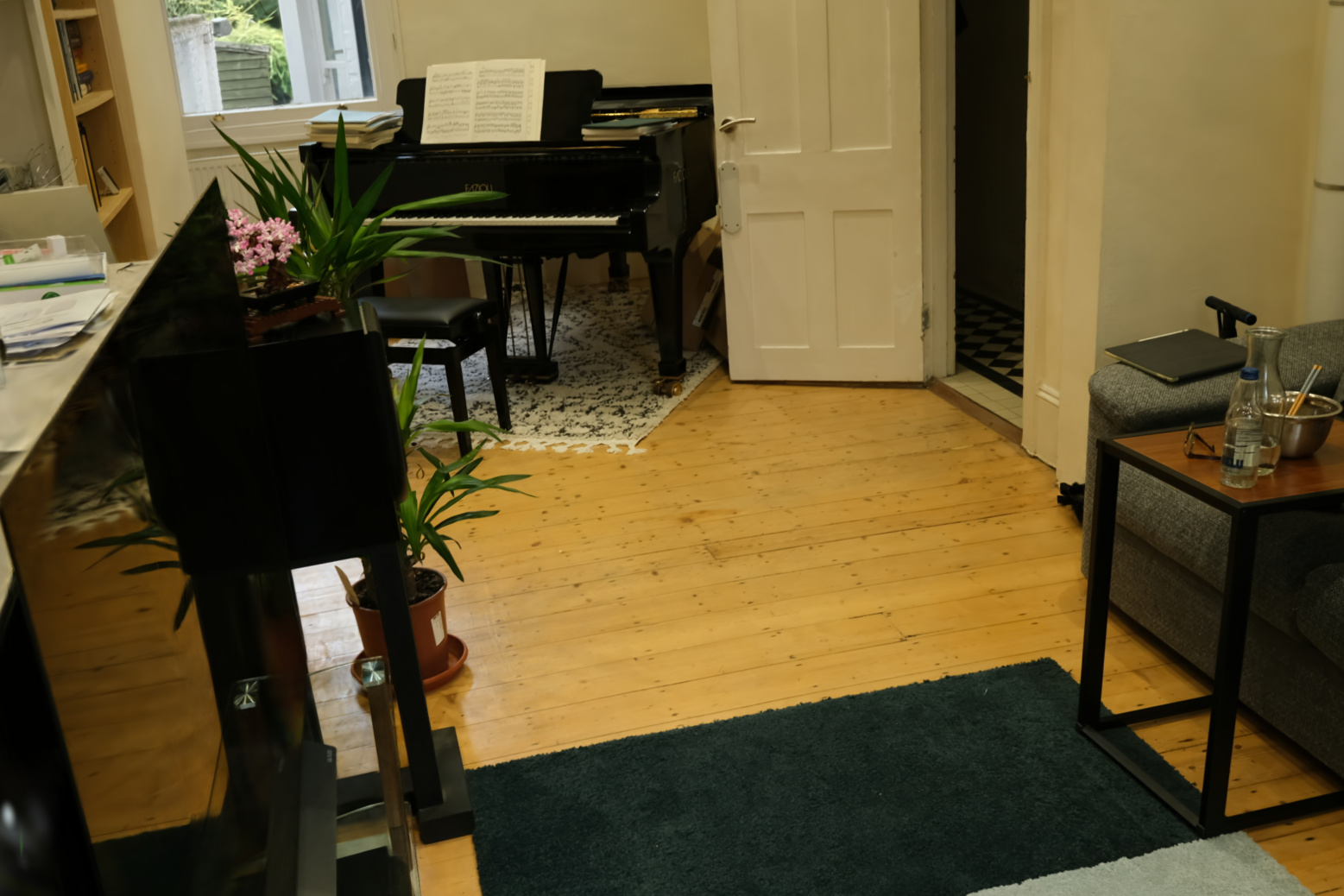} &
    \includegraphics[width=0.235\textwidth]{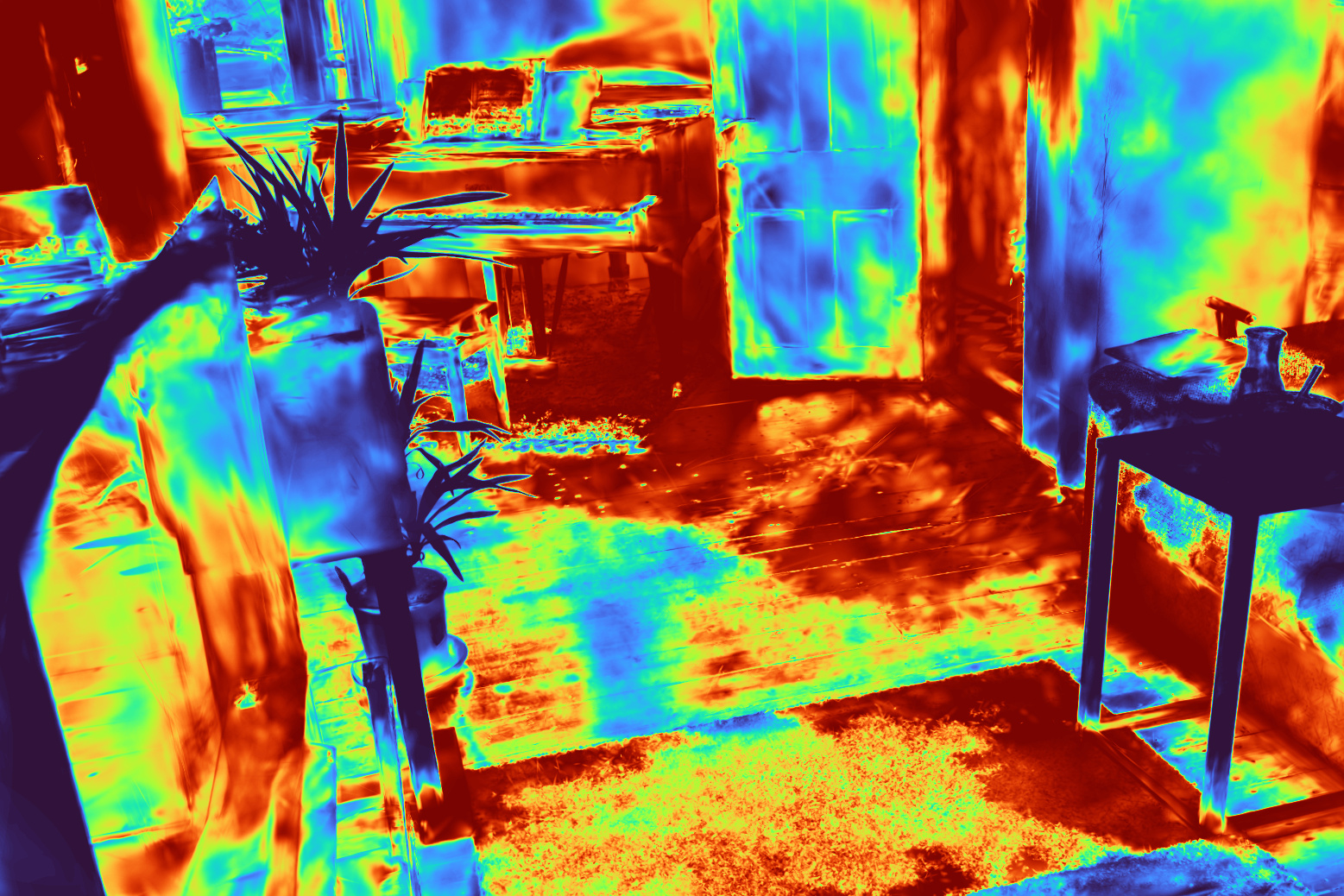} &
    \includegraphics[width=0.235\textwidth]{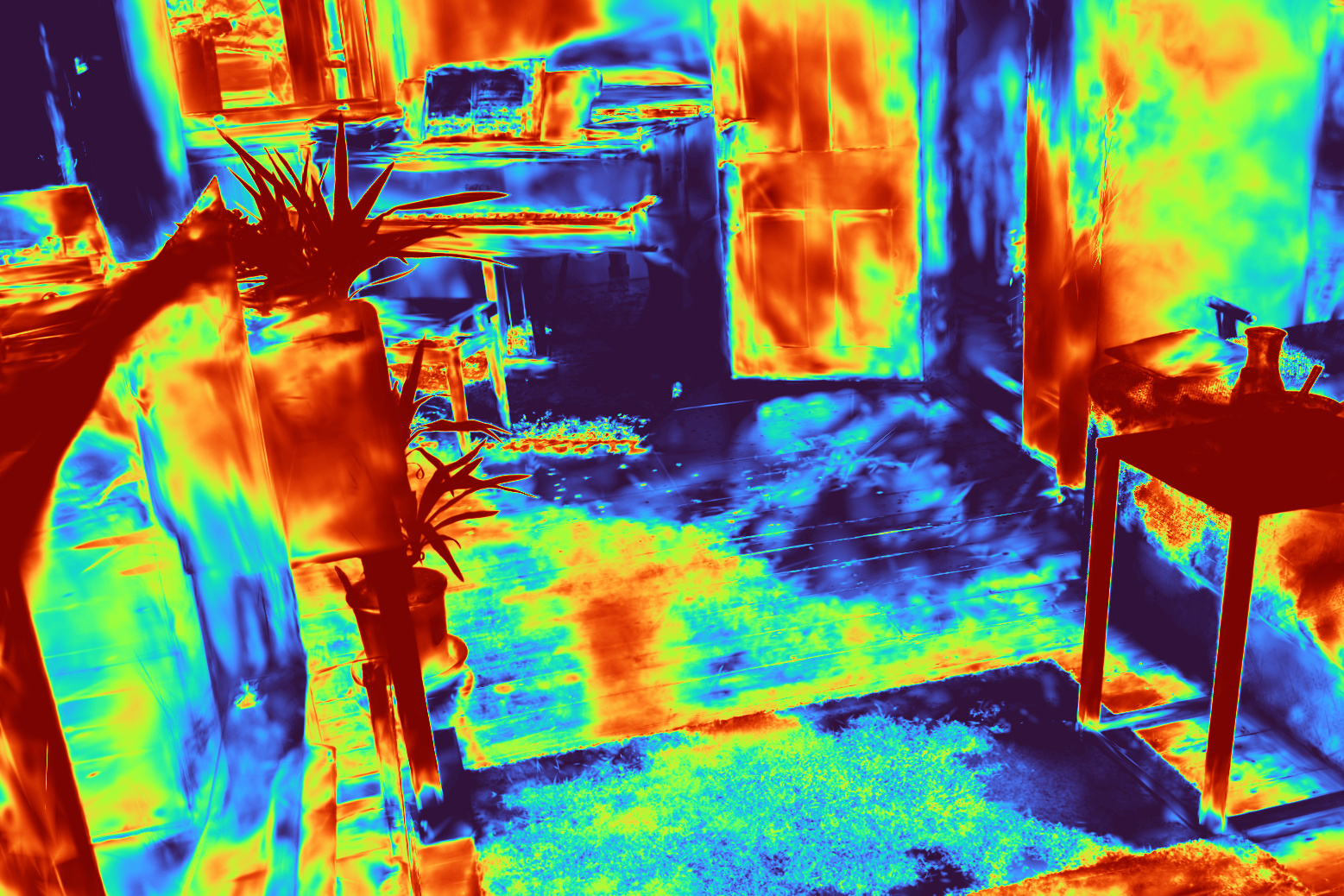} &
    \includegraphics[width=0.235\textwidth]{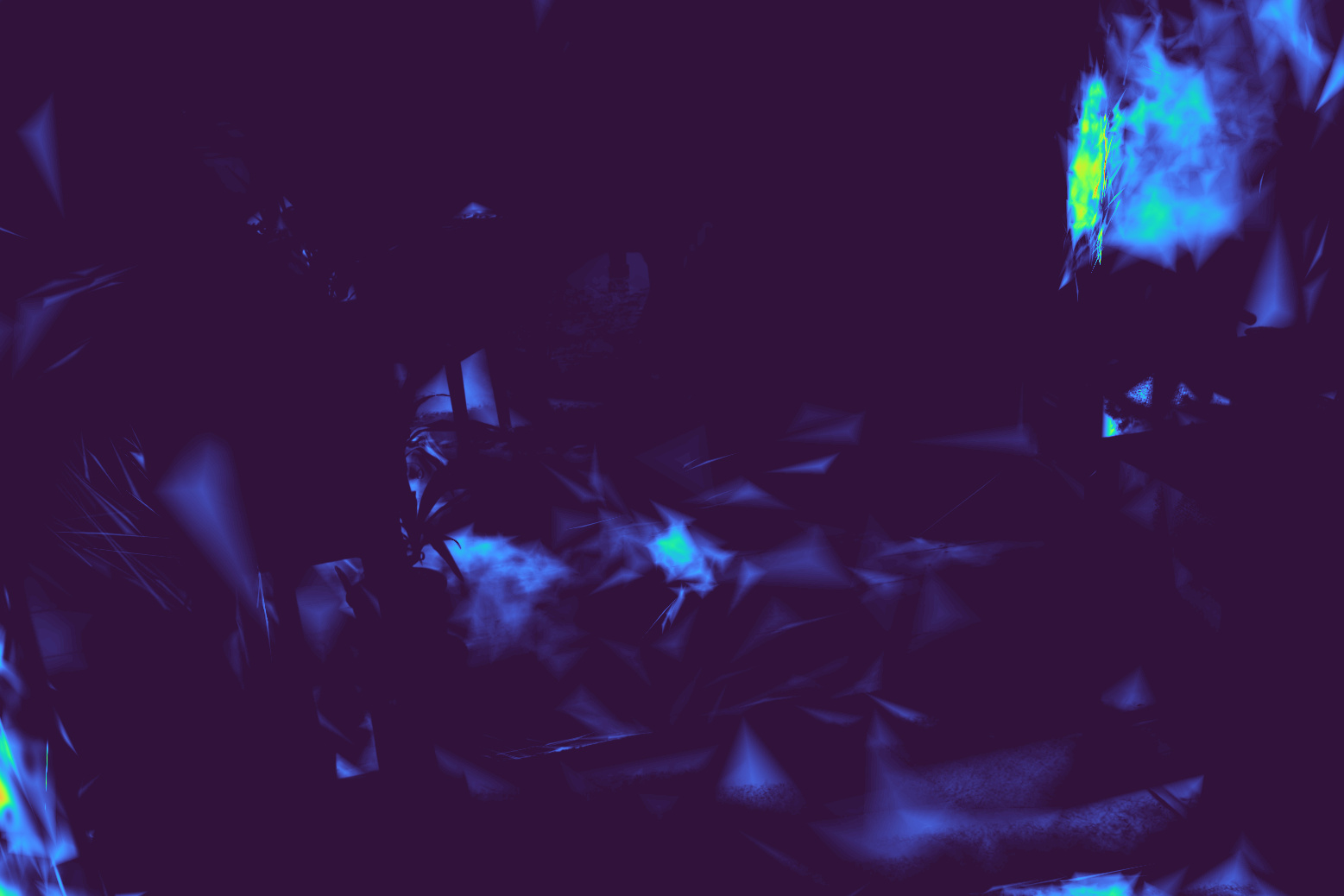} \\

    \end{tabular}
    \caption{Per-primitive contribution to the final image (alpha
    $\cdot$ T). Each row is a scene; columns show the rendered output
    and the contribution from each primitive type. Betas cover close
    and specular content, Triangles activate primarily in far regions,
    and Gaussians cover the diffuse or high-frequency rest. More scenes
    in Suppl.~\autoref{fig:alpha_maps_suppl}.}
    \label{fig:alpha_maps}
\end{figure*}

\begin{figure*}
    \centering
    \includegraphics[width=0.70\linewidth]{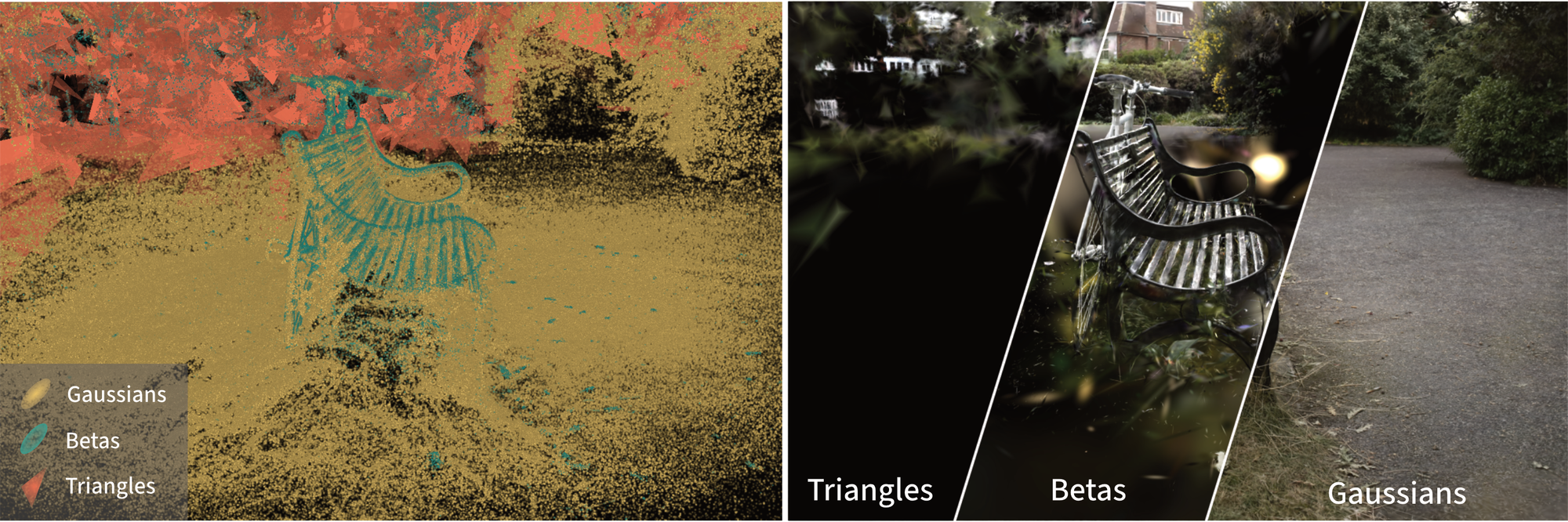}
    \caption{Primitive layout on the Bicycle scene. (a) Type-colored
    point cloud (Gaussians: yellow, Betas: blue, Triangles: orange).
    (b) Per-type rendering with only one primitive type active per
    slice.}
    \label{fig:additional_figure}
\end{figure*}

\paragraph{Visual comparison}
\autoref{fig:results_visual} compares renderings across all
three datasets against the strongest-performing baselines per
dataset.
Gaussians and Betas blur structural detail, while Gaussians struggle with specular content.
AMPS preserves both by efficiently allocating primitive types
to the regions where each performs best. \autoref{fig:alpha_maps} shows
this allocation at the pixel level, and \autoref{fig:additional_figure}
the resulting per-type layout on the Bicycle scene; the per-scene
composition is analyzed in ~\autoref{sec:per_scene_results}.

\begin{table*}[t]
  \caption{Performance comparison on Mip-NeRF 360 and Tanks \& Temples}
  \label{tab:performance_metrics}
  \centering
  \resizebox{\textwidth}{!}{%
  \begin{tabular}{lcccccccc}
    \toprule
    \multirow{2}{*}{Method} & \multicolumn{4}{c}{Mip-NeRF 360} & \multicolumn{4}{c}{Tanks \& Temples} \\
    \cmidrule(lr){2-5} \cmidrule(lr){6-9}
    & Mem (MB) $\downarrow$ & Train (s) $\downarrow$ & Render (ms) $\downarrow$ & \#Prim $\downarrow$
    & Mem (MB) $\downarrow$ & Train (s) $\downarrow$ & Render (ms) $\downarrow$ & \#Prim $\downarrow$ \\
    \midrule
 Beta-Splatting& \cellcolor{second}356& 2732& 23.9 & 3.1M& \cellcolor{second}200& 1505& 12.1 &1.8M\\
    3DGS-MCMC& 845& 3850&19.0 &3.6M& 438& 2035&10.3 &1.9M\\
    Triangle-Splatting& 998& 4558&22.4 &3.4M& 601& 2569&15.8 &2.1M\\
    ImprovedGS& 420& \cellcolor{first}998&\cellcolor{first}7.8 &\cellcolor{second}1.8M& 296& \cellcolor{first}658&\cellcolor{first}5.5 &\cellcolor{second}1.3M\\\midrule
    Ours (1M)& \cellcolor{first}185& \cellcolor{second}1379&\cellcolor{second}12.7 &\cellcolor{first}0.98M& \cellcolor{first}190& \cellcolor{second}1026&\cellcolor{second}9.2 &\cellcolor{first}0.98M\\
    Ours& \cellcolor{third}400& \cellcolor{third}1798&\cellcolor{third}15.4 &\cellcolor{third}2.1M& \cellcolor{third}254& \cellcolor{third}1153&\cellcolor{third}10.1&\cellcolor{third}1.4M\\
  \bottomrule
\end{tabular}%
}
\end{table*}

\paragraph{Efficiency}
\autoref{tab:performance_metrics} reports storage, training time, render
time, and primitive count against the best quality baselines plus
Triangle-Splatting. The 1M-primitive variant has the lowest storage of
any method (185 MB on Mip-NeRF 360), and the compact Beta footprint keeps
the full model smaller than ImprovedGS despite more primitives
(\autoref{tab:type_parameter_count}).
Despite the overhead from three primitive paths (\autoref{sec:rasterizer_backend}),
AMPS trains and renders faster than MCMC-based methods due to fewer primitives.

\subsection{Ablations}

\paragraph{Primitive type selection}
\autoref{tab:primitive_ablation} reports quality and efficiency
for every subset of $\{G,B,T\}$ on Mip-NeRF 360. Betas are the
strongest single type (28.73), ahead of Gaussians (28.52) and
Triangles (26.83). Combining Gaussians and Betas beats either
alone (28.85), and adding Triangles gives the best result
(28.91), with gains concentrated on outdoor scenes where routing
places them on far-field content. Pairs with Triangles trail
their stronger single type; these ablations reuse $W$ tuned for
all three types, so removing one shifts its mass onto Triangles
(7--9\% vs.\ 3\%).

Betas alone give the most compact single-type storage (243~MB),
but routing decides which regions become Betas and which
stay Gaussians. The per-scene mix
(\autoref{fig:primitive_percentage}) leans Gaussian outdoors
and Beta on specular indoor scenes, a split no fixed allocation
can follow.
Triangles account for 3\% of primitives and
move average PSNR little, but they recover far-field planar
geometry where ellipsoidal primitives struggle
(\autoref{fig:garden_crop}). Our Triangle integration
trails the original Triangle Splatting due to a
smaller budget (\autoref{sec:implementation_details}).

\begin{table}
\caption{Primitive type ablation on Mip-NeRF 360. All rows are
AMPS configurations, not source-work baselines.}
  \label{tab:primitive_ablation}
  \centering
  \resizebox{\linewidth}{!}{%
  \begin{tabular}{lcccccc}
    \toprule
    \multirow{2}{*}{Primitives} & \multirow{2}{*}{PSNR$\uparrow$}
      & Render & Storage
      & \multicolumn{3}{c}{Composition (\%)} \\
    \cmidrule(lr){5-7}
    & & (ms)$\downarrow$ & (MB)$\downarrow$ & G & B & T \\
    \midrule
    Triangles              & 26.83 & 16.58 & 580.5 & 0 & 0 & 100 \\
    Betas + Triangles      & 28.46 & 15.07 & 267.7 & 0 & 91 & 9 \\
    Gaussians + Triangles  & 28.49 & 13.11 & 467.8 & 93 & 0 & 7 \\
    Gaussians              & 28.52 & 12.91 & 461.3 & 100 & 0 & 0 \\
    Betas                  & 28.73 & 14.87 & 242.9 & 0 & 100 & 0 \\
    Gaussians + Betas      & 28.85 & 15.15 & 420.8 & 61 & 39 & 0 \\
    \midrule
    All three (Ours)       & \textbf{28.91} & 15.41 & 399.9 & 57 & 40 & 3 \\
    All three (Ours, 1M)   & 28.77 & \textbf{12.70} & \textbf{185.5} & 57 & 40 & 3 \\
    \bottomrule
  \end{tabular}
  }
\end{table}

\begin{table} [h]
  \caption{Ablation of conversion-mechanism components on
Mip-NeRF 360. Conversion is a prerequisite for
Inheritance and Top-K, so disabling Conversion implicitly
disables both. For w/o Conversion runs, primitives are
initialized with an equal SfM point split across the three
types.}
  \label{tab:feature_ablation}
  \centering
  \resizebox{\linewidth}{!}{%
  \begin{tabular}{lcc}
    \toprule
    Configuration & PSNR$\uparrow$ & LPIPS$\downarrow$ \\
    \midrule
    \textbf{Ours (Full)}                                  & \textbf{28.913} & \textbf{0.167} \\
    \midrule
    \quad w/o Top-K                                       & 28.789 & 0.168 \\
    \quad w/o Inheritance                                 & 28.747 & 0.169 \\
    \quad w/o Conversion                                  & 28.716 & 0.172 \\
    \quad w/o Adaptive Budget                             & 28.707 & 0.185 \\
    \midrule
    \quad w/o Inheritance, Top-K                          & 28.657 & 0.170 \\
    \quad w/o Conversion, Adaptive Budget                 & 28.634 & 0.177 \\
    \quad w/o Adaptive Budget, Inheritance, Top-K         & 28.558 & 0.186 \\
    \bottomrule
  \end{tabular}%
  }
\end{table}

\paragraph{Feature ablation}
From \autoref{tab:feature_ablation}, removing any single component
degrades quality, most sharply for adaptive budgeting, and compound
removals degrade further. Routing is the foundational decision, but the
surrounding mechanisms turn it into effective optimization.

\section{Conclusions}

We presented AMPS, a framework to adaptively reassign primitives across
heterogeneous splatting types during training, guided by
scene-derived signals.
At matched or lower primitive counts and storage, AMPS meets or exceeds
homogeneous baselines in quality, with the largest gains under
constrained budgets where routing spends each primitive where it is
most cost-effective.

AMPS suggests a promising direction for heterogeneous reconstruction frameworks in which complementary advances in areas such as primitive design, appearance modeling, and
densification can be composed within a unified system rather than in isolation.

\paragraph{Limitations}

The routing mechanism relies on a fixed affine mapping $\mathbf{W}$ encoding hand-specified
priors~(\autoref{sec:w_sensitivity})
; a natural extension is a learned routing mechanism that discovers
assignment patterns from data. The specular signal from a pretrained intrinsic decomposition network~\cite{careagaIntrinsic, careagaColorful} can be unreliable under strong colored ambient lighting, causing misrouting in regions such as open sky ~\autoref{sec:failure_cases}.

{
    \small
    \bibliographystyle{ieeenat_fullname}
    \bibliography{final}
}

\clearpage
\setcounter{page}{1}
\maketitlesupplementary
\appendix

\section{More Info on primitives}
\label{sec:primitive_info}

\subsection{Background on Primitives}

\autoref{tab:type_parameter_count} summarizes the parameters stored per primitive
and their dimensions. All three primitives share a position and opacity, but
differ in geometry, appearance, and how they compute per-pixel alpha.

\paragraph{3D Gaussians}
Defined by a position, rotation, and scale forming an ellipsoid, with
exponentially decaying alpha giving smooth, unbounded support.
Color is encoded via degree-3 spherical harmonics (48 coefficients).

\paragraph{3D Betas}
Share the same ellipsoidal geometry as Gaussians but add a scalar shape
parameter $b$ that controls kernel deformity, with \emph{compact bounded
support};the alpha contribution is strictly zero outside a finite radius.
Appearance uses Spherical Beta (SB) features with Phong-inspired specular
lobes instead of SH, enabling sharper view-dependent effects at a lower
parameter cost.

\paragraph{2D Triangles}
Flat primitives defined by three 3D vertices projected to the image plane.
Per-pixel alpha is computed via a \emph{signed distance field} (SDF) of
the projected triangle, with a smoothness parameter $\sigma$ softening the
edges. Well-suited for flat geometry.

\begin{table} [h]
  \caption{Per-primitive parameter breakdown.}
  \label{tab:type_parameter_count}
  \centering
  \begin{tabular}{lc ccc}
    \toprule
    Parameter & Count & 3DGS & Beta & Triangle \\
    \midrule
    Position $\boldsymbol{\mu}$      & 3  & \checkmark & \checkmark & --- \\
    Vertices $\mathbf{v}_{1,2,3}$   & 9  & ---        & ---        & \checkmark \\
    Rotation $\mathbf{q}$            & 4  & \checkmark & \checkmark & --- \\
    Scale $\mathbf{s}$               & 3  & \checkmark & \checkmark & --- \\
    Opacity $o$                      & 1  & \checkmark & \checkmark & \checkmark \\
    Smoothness $\sigma$              & 1  & ---        & ---        & \checkmark \\
    Shape $b$                        & 1  & ---        & \checkmark & --- \\
    SH color $\mathbf{f}_\text{SH}$ & 48 & \checkmark & ---        & \checkmark \\
    SB color $\mathbf{f}_\text{SB}$ & 15 & ---        & \checkmark & --- \\
    \midrule
    \textbf{Total Parameters}                   &    & \textbf{59} & \textbf{27} & \textbf{59} \\
    \bottomrule
  \end{tabular}
\end{table}

\begin{figure}[h]
  \centering
  \begin{subfigure}[b]{0.49\linewidth}
    \includegraphics[width=\linewidth]
      {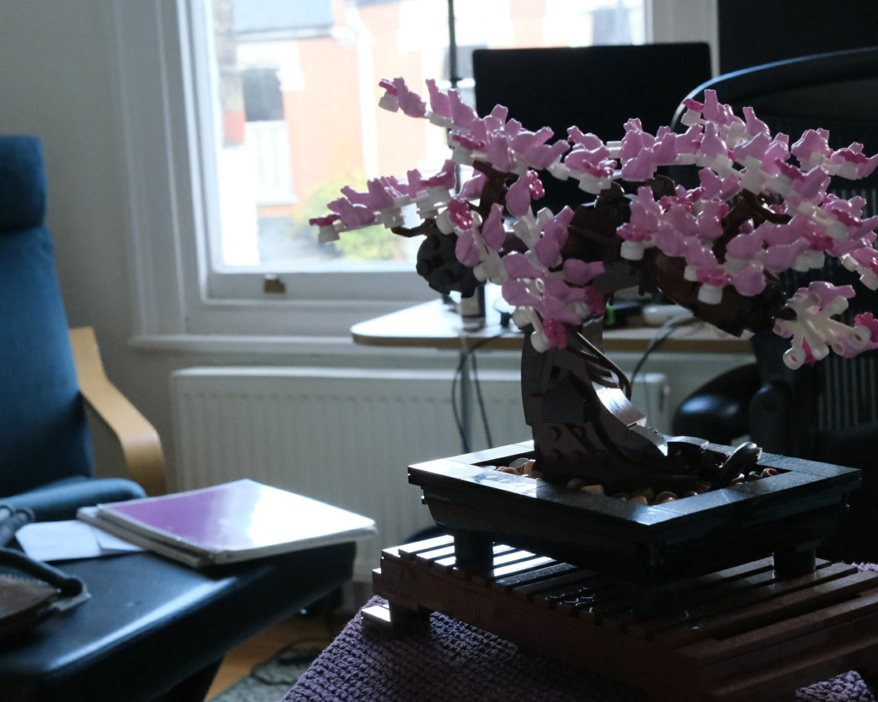}
    \caption{GT}
  \end{subfigure}
  \hfill
  \begin{subfigure}[b]{0.49\linewidth}
    \includegraphics[width=\linewidth]
      {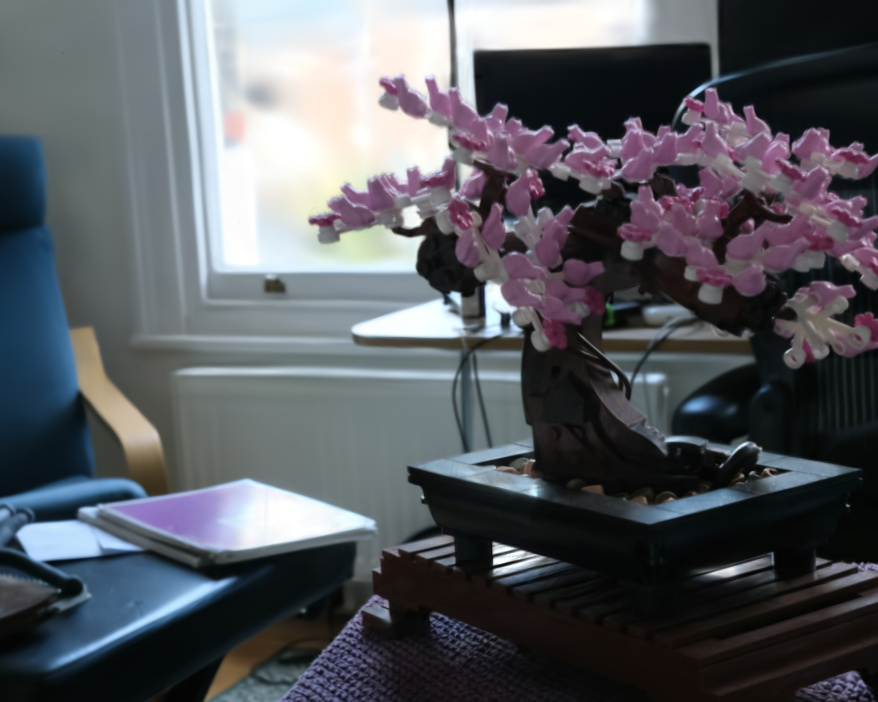}
    \caption{Gaussians}
  \end{subfigure}

  \vspace{0.5em}

  \begin{subfigure}[b]{0.49\linewidth}
    \includegraphics[width=\linewidth]
      {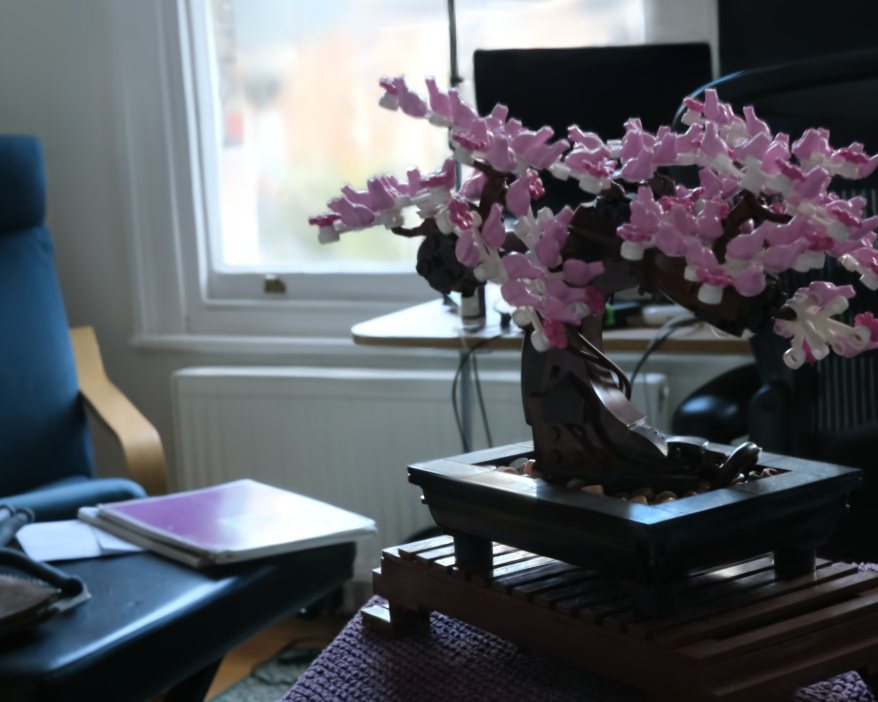}
    \caption{Beta}
  \end{subfigure}
  \hfill
  \begin{subfigure}[b]{0.49\linewidth}
    \includegraphics[width=\linewidth]
      {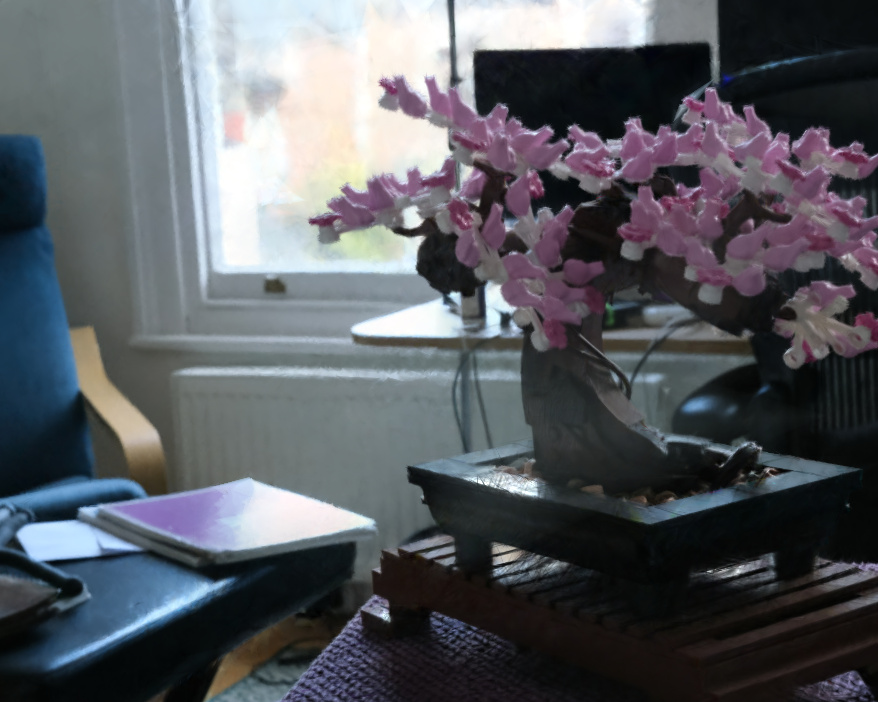}
    \caption{Triangles}
  \end{subfigure}

  \caption{Specular response on the Bonsai scene.}
  \label{fig:bonsai_crop}
\end{figure}

\begin{figure}
  \centering
  \begin{subfigure}[b]{0.49\linewidth}
    \includegraphics[width=\linewidth]
      {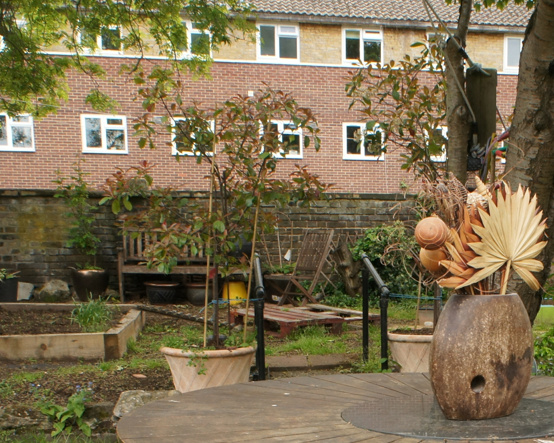}
    \caption{GT}
  \end{subfigure}
  \hfill
  \begin{subfigure}[b]{0.49\linewidth}
    \includegraphics[width=\linewidth]
      {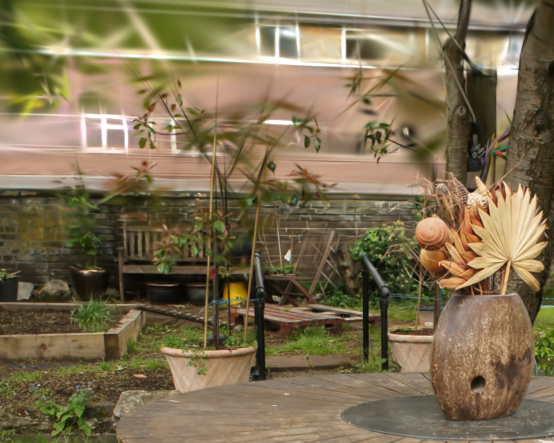}
    \caption{Gaussians}
  \end{subfigure}

  \vspace{0.5em}

  \begin{subfigure}[b]{0.49\linewidth}
    \includegraphics[width=\linewidth]
      {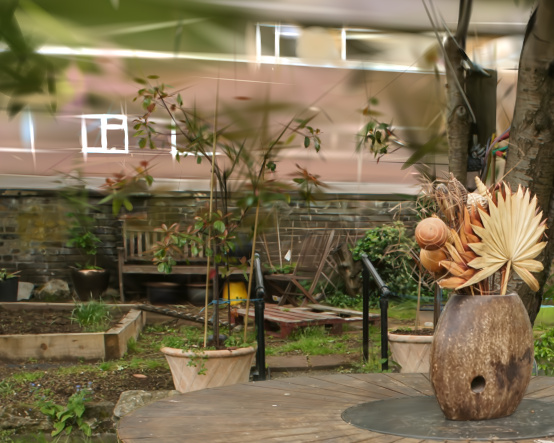}
    \caption{Beta}
  \end{subfigure}
  \hfill
  \begin{subfigure}[b]{0.49\linewidth}
    \includegraphics[width=\linewidth]
      {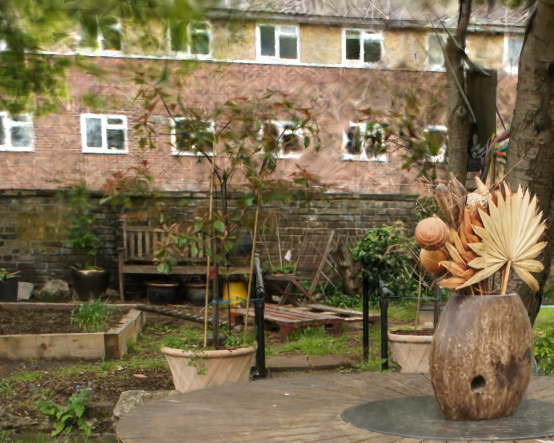}
    \caption{Triangles}
  \end{subfigure}

  \caption{Far-region recovery at a 1M primitive cap on the Garden scene.}
  \label{fig:garden_crop}
\end{figure}

\subsection{Strengths and Weaknesses by Primitive Type}

We compare the three primitive types on scenes that isolate their strengths.

\paragraph{Beta: Sharp Specularities at Lower Cost}
\autoref{fig:bonsai_crop} compares each primitive on an indoor
scene with pronounced specular reflections. The Spherical Beta
appearance model in Beta-Splatting~\cite{liu2025deformablebetasplatting}
captures sharp specularities cleanly, while Gaussians and
Triangles both relying on degree-3 spherical harmonics smear
or miss them. Betas also use only 15 color parameters against 48
for SH, for a per-primitive total of 27 against 59, roughly a
55\% storage reduction at matched primitive count.

The kernel matters too, not just the appearance model. With
appearance held to SH, the Beta kernel still outperforms the
Gaussian kernel~\cite{liu2025deformablebetasplatting}, and
Spec-Gaussians, which enrich Gaussian appearance rather than the
kernel, stay below Beta-Splatting (\autoref{tab:quality_metrics}).
Betas do not win everywhere: they trail Gaussians on
high-frequency outdoor content
(\autoref{tab:primitive_type_analysis}), which is why AMPS routes
instead of committing to one type. A Gaussian with a stronger
appearance model could be added as a further routed type.

\paragraph{Triangles: Distant Planar Regions on a Tight Budget}
\autoref{fig:garden_crop} compares each primitive at a 1M
primitive cap on an outdoor scene with a distant building in the
background. Under this constraint, Gaussians and Betas struggle
to resolve far planar geometry, while Triangles recover the
building reasonably well: flat surfaces map naturally onto a
small number of triangles, whereas ellipsoidal primitives need
many to cover the same area.

\begin{table} [b]
  \caption{Primitive type analysis on high-frequency scenes.}
  \label{tab:primitive_type_analysis}
  \begin{tabular}{ll l ccc}
    \toprule
    \multirow{2}{*}{Scene} & \multirow{2}{*}{Method} & \multirow{2}{*}{PSNR$\uparrow$} & Render$\downarrow$ & Mem$\downarrow$ \\
     & & & (ms) & (MB) \\
    \midrule
    \multirow{3}{*}{garden}
      & 3DGS-MCMC & 28.21 & 20.06 & 1229\\
      & DBS       & 28.08 & 26.93 & 572\\
      & Triangle  & 27.52 & 22.34 & 1381\\
    \midrule
    \multirow{3}{*}{stump}
      & 3DGS-MCMC & 27.80 & 21.70 & 1123\\
      & DBS       & 27.30 & 31.06 & 515\\
      & Triangle  & 26.61 & 43.47 & 1239\\
    \bottomrule
  \end{tabular}
\end{table}

\paragraph{Gaussians: High-Frequency Detail and Throughput}
\autoref{tab:primitive_type_analysis} reports per-scene metrics
on two high-frequency outdoor scenes (\textit{garden},
\textit{stump}). Gaussians achieve the highest PSNR and the
fastest rendering of the three, reflecting both their
ellipsoidal flexibility for fine detail and the maturity of the
Gaussian rasterization pipeline.

No single primitive covers all of this, which is what AMPS routing
is for.

\paragraph{Extensibility}
Adding a primitive type is a local change. Each type is self-contained, having its
own densification along with its own projection and appearance kernels,
which run on separate CUDA streams
(\autoref{fig:hybrid_rasterizer}). A new type needs only those
kernels, its inheritance rules for conversion, and one extra row
in $\mathbf{W}$ (\autoref{sub:conversion}); routing, budgeting,
and blending are untouched.

\section{W-Matrix Sensitivity}
\label{sec:w_sensitivity}

Type conversion routes each primitive through a fixed weight
matrix $\mathbf{W} \in \mathbb{R}^{3\times6}$ and temperature
$\tau{=}4$ that map the signal vector
$\mathbf{f}_p = (f_\text{far}, f_\text{spec}, f_\text{close},
f_\text{edge}, f_\text{vis}, 1)$ to a distribution over the three
types via
$\mathbf{p}_p = \mathrm{softmax}(\tau\,\mathbf{W}\,\mathbf{f}_p)$
(\autoref{sub:conversion}). $\mathbf{W}$ is shared across all
scenes, with one row per type:
\begin{equation}
\setlength{\arraycolsep}{3pt}
\mathbf{W} =
\begin{array}{c}
\mathcal{G} \\ \mathcal{B} \\ \mathcal{T}
\end{array}\!\!
\begin{bmatrix}
 0.0 & \!-2.0 &  0.0 &  0.6 &  0.1 &  3.0\\
\!-1.0 &  3.0 &  1.5 &  0.2 &  0.6 &  0.0\\
 2.0 & \!-1.0 &  0.0 &  0.0 &  0.0 &  1.0
\end{bmatrix},
\label{eq:W}
\end{equation}
except for the Triangle row in bounded indoor scenes, which is
$\mathbf{w}_\mathcal{T}^\text{in} = (1.0, -0.5, 0, 0, 0, 0)$.
The indoor row halves the Triangle weights and removes the bias,
since bounded scenes contain little distant geometry where
Triangles help; for the same reason, the far threshold in
$f_\text{far}$ is raised from $\delta$ to $4\delta$ indoors.

The entries were set by hand from per-type priors (e.g., $+3.0$ on
$f_\text{spec}$ for Betas, $+2.0$ on $f_\text{far}$ for Triangles),
and the last column makes Gaussians the default. Since $\mathbf{W}$
is not learned, we test how much results depend on it. Random
initial assignment already costs $0.2$~dB
(\autoref{tab:init_comparison}); here we ask whether the specific
weights matter.

\paragraph{Feature drops}
Zeroing one signal at a time (\autoref{tab:w_drop}), only the two
strongest change the composition: without $f_\text{spec}$ Betas
nearly vanish, and without $f_\text{far}$ Triangles do, with
Gaussians absorbing the freed budget. The remaining signals act as
minor refinements.

\begin{table}[h]
  \caption{Feature drops on \textit{garden}. Each row zeros one
  signal in $\mathbf{f}_p$.}
  \label{tab:w_drop}
  \centering
  \resizebox{\linewidth}{!}{%
  \begin{tabular}{l c rrr}
    \toprule
    Dropped signal & PSNR$\uparrow$
      & Gaussians & Betas & Triangles \\
    \midrule
    None (full $\mathbf{W}$) & 28.568 & 2,783,793 & 842,147 & 148,359 \\
    \midrule
    $f_\text{far}$   & 28.469 & 3,176,721 & 478,591 & \textbf{117} \\
    $f_\text{spec}$  & 28.557 & 3,592,340 & \textbf{17,854} & 286 \\
    $f_\text{close}$ & 28.510 & 2,822,107 & 799,700 & 151,750 \\
    $f_\text{edge}$  & 28.597 & 2,590,146 & 985,520 & 188,679 \\
    $f_\text{vis}$   & 28.541 & 2,787,820 & 840,970 & 149,634 \\
    \bottomrule
  \end{tabular}}
\end{table}

\paragraph{Weight robustness}
We scale each entry of $\mathbf{W}$ by an independent factor from
$\mathcal{U}[1{-}p,\,1{+}p]$, preserving signs, or replace
$\mathbf{W}$ with a random matrix drawn from $\mathcal{U}[-3,3]$
(\autoref{tab:w_robustness}). Any change to $\mathbf{W}$ shifts the
type mix, but at $p{=}0.5$ quality is unchanged on both scenes as
the remaining types compensate. Larger perturbations and random
matrices shift the mix further and less predictably, lowering PSNR
and increasing its variance across runs; the worst random draw
loses $0.68$~dB on \textit{bonsai}. $\mathbf{W}$ thus tolerates
moderate changes in magnitude, but its structure is what keeps
routing reliable. Learning $\mathbf{W}$ from data is left to future
work.

\begin{table}[h]
  \caption{Weight robustness, mean\,$\pm$\,std over 3 runs.
  Perturbation scales each entry of $\mathbf{W}$ by a random
  factor in $[1{-}p,\,1{+}p]$ (signs preserved); random draws
  each entry from $\mathcal{U}[-3,3]$. Each run draws its own
  matrix, fixed for the run.}
  \label{tab:w_robustness}
  \centering
  \resizebox{\linewidth}{!}{%
  \begin{tabular}{lcccc}
    \toprule
    \multirow{2}{*}{Setting} & \multirow{2}{*}{PSNR$\uparrow$}
      & \multicolumn{3}{c}{Composition (\%)} \\
    \cmidrule(lr){3-5}
    & & G & B & T \\
    \midrule
    \multicolumn{5}{l}{\textit{garden} (outdoor)} \\
    Baseline            & 28.62\,{\scriptsize$\pm$0.05} & 69\,{\scriptsize$\pm$0}  & 27\,{\scriptsize$\pm$0}  & 4\,{\scriptsize$\pm$0} \\
    Perturb $p{=}0.5$   & 28.60\,{\scriptsize$\pm$0.11} & 65\,{\scriptsize$\pm$25} & 24\,{\scriptsize$\pm$8}  & 10\,{\scriptsize$\pm$17} \\
    Perturb $p{=}1.0$   & 28.46\,{\scriptsize$\pm$0.26} & 57\,{\scriptsize$\pm$48} & 19\,{\scriptsize$\pm$8}  & 24\,{\scriptsize$\pm$42} \\
    Random $\mathbf{W}$ & 28.52\,{\scriptsize$\pm$0.13} & 54\,{\scriptsize$\pm$47} & 40\,{\scriptsize$\pm$42} & 5\,{\scriptsize$\pm$6} \\
    \midrule
    \multicolumn{5}{l}{\textit{bonsai} (indoor)} \\
    Baseline            & 34.56\,{\scriptsize$\pm$0.06} & 38\,{\scriptsize$\pm$0}  & 61\,{\scriptsize$\pm$0}  & 0.3\,{\scriptsize$\pm$0.1} \\
    Perturb $p{=}0.5$   & 34.57\,{\scriptsize$\pm$0.02} & 39\,{\scriptsize$\pm$3}  & 61\,{\scriptsize$\pm$3}  & 0.4\,{\scriptsize$\pm$0.2} \\
    Perturb $p{=}1.0$   & 34.49\,{\scriptsize$\pm$0.10} & 30\,{\scriptsize$\pm$21} & 69\,{\scriptsize$\pm$21} & 0.6\,{\scriptsize$\pm$0.4} \\
    Random $\mathbf{W}$ & 34.29\,{\scriptsize$\pm$0.36} & 16\,{\scriptsize$\pm$13} & 80\,{\scriptsize$\pm$11} & 4.7\,{\scriptsize$\pm$4.0} \\
    \bottomrule
  \end{tabular}}
\end{table}

\section{Unified Multi-Primitive Rasterizer Backend}
\label{sec:rasterizer_backend}

\begin{figure}[h]
    \centering
    \includegraphics[width=0.95\linewidth]{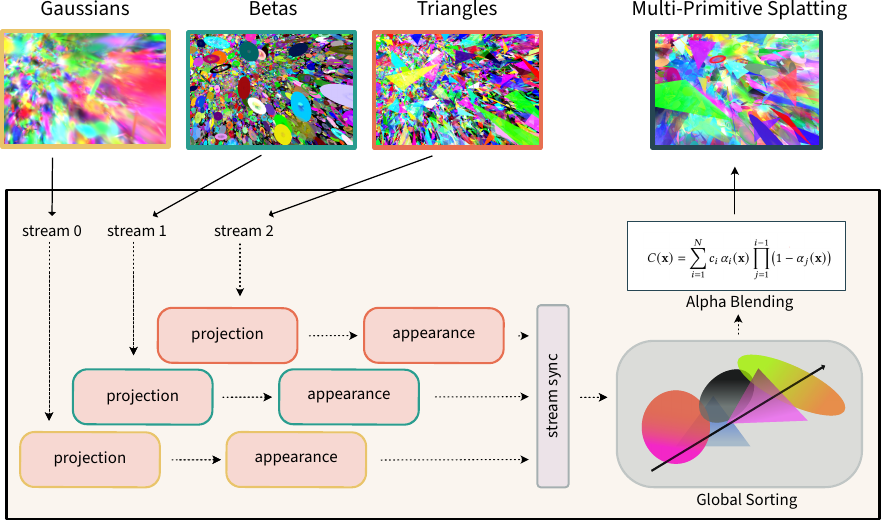}
    \caption{Architecture of the unified multi-primitive rasterizer
    used in AMPS. Per-type projection and appearance kernels run
    asynchronously on parallel CUDA streams; outputs are merged into
    a single buffer for tile intersection, depth sorting, and alpha
    blending.}
    \label{fig:hybrid_rasterizer}
\end{figure}

A unified differentiable rasterizer that jointly renders Gaussians,
Betas, and Triangles in a single forward and backward pass is a
prerequisite for the heterogeneous representation: without a shared
rendering pipeline, primitives could not be freely reassigned across
types during training (\autoref{sub:conversion}).
\autoref{fig:hybrid_rasterizer} illustrates the full architecture,
including the per-type asynchronous streams, the merge point at tile
intersection, and the shared blending kernel.

\paragraph{Forward Pass}
Each primitive type uses a distinct projection and appearance model
(\autoref{sub:primitives}). We keep these as separate kernels
rather than one fused kernel, and dispatch projection and appearance
asynchronously across parallel CUDA streams, one per active type.
This keeps the per-type logic isolated and makes the rasterizer
easy to extend to new primitive or appearance models. After
projection, visible primitives from all types are merged into a
single buffer, tile-intersected, and globally depth-sorted. Alpha
blending then runs in a single kernel; because all threads in a
tile process the same primitive at each step, mixed-primitive
batches add no thread divergence over single-primitive
rasterization at this stage.

\paragraph{Backward Pass}
The backward pass mirrors the forward structure. Gradients are propagated
from screen-space to per-primitive parameters via warp reductions in a
shared blending kernel, after which projection and appearance backward
kernels run asynchronously per type on their respective streams.

\paragraph{Tile Intersection}
We compute tile intersections from projected radii for all types,
Triangles included. A precise edge-based method exists for Triangles,
but the radius-based test lets tile intersection share one code
path across types and keeps the post-projection merge simple. The
edge-based test can still be run for Triangles asynchronously in
the same stream before the merge, with some additional code,
when the extra precision is wanted.

\paragraph{Auxiliary Outputs}
We drop the auxiliary outputs used by the original Triangle
Splatting work~\cite{Held2025Triangle}: distortion, normal, depth,
and alpha maps. These support regularizers and gradients specific
to that pipeline and are not used in our setting, and storing them
would raise shared-memory pressure in the blending kernel.

\paragraph{Sorting}
For globally sorting visible primitives by depth, we use radix sort
following the original 3DGS pipeline~\cite{kerbl3Dgaussians}, applied
once over the merged cross-type buffer rather than per type.

Our rasterizer is built on \textsc{gsplat}~\cite{ye2025gsplat} and
extended with native support for Beta and Triangle primitives.

\begin{table*} [t]
  \caption{Per-scene image quality metrics.}
  \label{tab:quality_per_scene}
  \centering
  \resizebox{\textwidth}{!}{%
  \begin{tabular}{l ccc ccc ccc ccc}
    \toprule
    & \multicolumn{3}{c}{Def.\ Beta Splatting}
    & \multicolumn{3}{c}{3DGS-MCMC}
    & \multicolumn{3}{c}{Ours (1M)}
    & \multicolumn{3}{c}{Ours} \\
    \cmidrule(lr){2-4}\cmidrule(lr){5-7}\cmidrule(lr){8-10}\cmidrule(lr){11-13}
    Scene
    & PSNR$\uparrow$ & SSIM$\uparrow$ & LPIPS$\downarrow$
    & PSNR$\uparrow$ & SSIM$\uparrow$ & LPIPS$\downarrow$
    & PSNR$\uparrow$ & SSIM$\uparrow$ & LPIPS$\downarrow$
    & PSNR$\uparrow$ & SSIM$\uparrow$ & LPIPS$\downarrow$ \\
    \midrule
    bicycle       & 25.723& 0.798& 0.166& 26.166& 0.812& 0.161& 26.133& 0.797& 0.196& 26.300& 0.819& 0.146\\
    bonsai        & 34.015& 0.959& 0.154& 32.842& 0.954& 0.164& 34.401& 0.959& 0.154& 34.573& 0.960& 0.149\\
    counter       & 30.277& 0.930& 0.154& 29.508& 0.925& 0.165& 30.947& 0.932& 0.152& 31.031& 0.934& 0.146\\
    flowers       & 22.227& 0.651& 0.291& 22.401& 0.665& 0.261& 22.143& 0.648& 0.295& 22.214& 0.659& 0.274\\
    garden        & 28.086& 0.880& 0.095& 28.210& 0.886& 0.089& 28.176& 0.870& 0.119& 28.631& 0.890& 0.084\\
    kitchen       & 32.531& 0.938& 0.110& 32.398& 0.940& 0.109& 33.057& 0.941& 0.105& 33.327& 0.944& 0.100\\
    room          & 32.728& 0.941& 0.167& 32.435& 0.939& 0.174& 33.176& 0.942& 0.167& 33.188& 0.943& 0.162\\
    stump         & 27.305& 0.809& 0.176& 27.807& 0.823& 0.164& 27.501& 0.810& 0.189& 27.672& 0.819& 0.172\\
    treehill      & 23.090& 0.665& 0.277& 23.224& 0.676& 0.255& 23.399& 0.678& 0.289& 23.284& 0.680& 0.271\\
    \textit{Avg.} & \textit{28.443}& \textit{0.841}& \textit{0.177}& \textit{28.332}& \textit{0.847}& \textit{0.171}& \textit{28.770}& \textit{0.842}& \textit{0.185}& \textit{28.913}& \textit{0.850}& \textit{0.167}\\
    \midrule
    train         & 22.704& 0.839& 0.180& 22.797& 0.843& 0.182& 22.618& 0.852& 0.162& 22.642& 0.854& 0.157\\
    truck         & 26.411& 0.900& 0.108& 26.533& 0.902& 0.112& 26.548& 0.898& 0.124& 26.548& 0.900& 0.115\\
    \textit{Avg.} & \textit{24.557}& \textit{0.869}& \textit{0.144}& \textit{24.665}& \textit{0.872}& \textit{0.147}& \textit{24.583}& \textit{0.875}& \textit{0.143}& \textit{24.595}& \textit{0.877}& \textit{0.136}\\
    \midrule
    drjohnson     & 29.295& 0.909& 0.237& 29.498& 0.904& 0.238& 29.967& 0.912& 0.237& 29.897& 0.912& 0.229\\
    playroom      & 29.072& 0.903& 0.254& 30.322& 0.907& 0.236& 30.653& 0.915& 0.235& 30.778& 0.915& 0.229\\
    \textit{Avg.} & \textit{29.183}& \textit{0.906}& \textit{0.246}& \textit{29.910}& \textit{0.906}& \textit{0.237}& \textit{30.310}& \textit{0.913}& \textit{0.236}& \textit{30.338}& \textit{0.913}& \textit{0.229}\\
    \bottomrule
  \end{tabular}}
\end{table*}

\begin{table*}
  \caption{Per-scene efficiency metrics.}
  \label{tab:performance_per_scene}
  \centering
  \setlength{\tabcolsep}{3.5pt}
  \begin{tabular}{l cccc cccc cccc ccc}
    \toprule
    & \multicolumn{4}{c}{Def.\ Beta Splatting}
    & \multicolumn{4}{c}{3DGS-MCMC}
    & \multicolumn{4}{c}{Ours}
    & \multicolumn{3}{c}{Ours (1M)} \\
    \cmidrule(lr){2-5}\cmidrule(lr){6-9}\cmidrule(lr){10-13}\cmidrule(lr){14-16}
    Scene
    & Count & Size & Render & Train
    & Count & Size & Render & Train
    & Count & Size & Render & Train
    & Size & Render & Train \\
    & (M) & (MB) & (ms) & (s)
    & (M) & (MB) & (ms) & (s)
    & (M) & (MB) & (ms) & (s)
    & (MB) & (ms) & (s) \\
    \midrule
    bicycle  & 6.0& 687& 36& 3702& 5.9& 1395& 27& 4518& 4.5& 923& 18& 2405& 211& 11& 1199\\
    bonsai   & 1.5& 172& 17& 2125& 1.3& 308& 12& 2970& 1.4& 231& 16& 1751& 164& 15& 1540\\
    counter  & 1.5& 172& 23& 2818& 1.2& 284& 15& 3366& 1.4& 214& 18& 1971& 152& 16& 1708\\
    flowers  & 3.0& 343& 22& 2351& 5.5& 1301& 25& 4381& 1.5& 306& 12& 1402& 205& 11& 1225\\
    garden   & 5.0& 572& 27& 3456& 5.2& 1230& 20& 4508& 3.8& 763& 17& 2152& 215& 11& 1263\\
    kitchen  & 1.5& 172& 21& 2509& 1.8& 426& 17& 3707& 1.4& 216& 18& 1898& 153& 16& 1610\\
    room     & 1.5& 172& 18& 2291& 1.5& 355& 14& 3469& 1.4& 231& 15& 1656& 162& 13& 1457\\
    stump    & 4.5& 515& 31& 2885& 4.8& 1123& 22& 3708& 2.0& 397& 13& 1513& 194& 10& 1142\\
    treehill & 3.5& 401& 22& 2453& 5.0& 1183& 20& 4024& 1.5& 318& 11& 1433& 214& 11& 1262\\
    \textit{Avg.} & \textit{3.1}& \textit{356}& \textit{24}& \textit{2732}& \textit{3.6}& \textit{845}& \textit{19}& \textit{3850}& \textit{2.1}& \textit{400}& \textit{15}& \textit{1798}& \textit{186}& \textit{13}& \textit{1379}\\
    \midrule
    train    & 1.0& 114&  8& 1015& 1.1& 260&  7& 1479& 1.2& 220& 9& 1076& 183& 9& 999\\
    truck    & 2.5& 286& 16& 1994& 2.6& 615& 13& 2591& 1.5& 288& 11& 1230& 197& 9& 1052\\
    \textit{Avg.} & \textit{1.8}& \textit{200}& \textit{12}& \textit{1505}& \textit{1.9}& \textit{438}& \textit{10}& \textit{2035}& \textit{1.4}& \textit{254}& \textit{10}& \textit{1153}& \textit{190}& \textit{9}& \textit{1026}\\
    \midrule
    drjohnson & 3.5& 401& 19& 2729& 3.4& 804& 11& 3252& 1.9& 318& 13& 1537& 166& 12& 1263\\
    playroom  & 2.5& 286& 14& 1912& 2.5& 591&  8& 2439& 1.4& 233& 12& 1383& 163& 11& 1227\\
    \textit{Avg.} & \textit{3.0}& \textit{343}& \textit{16}& \textit{2321}& \textit{3.0}& \textit{698}& \textit{10}& \textit{2845}& \textit{1.7}& \textit{276}& \textit{13}& \textit{1460}& \textit{164}& \textit{11}& \textit{1245}\\
    \bottomrule
  \end{tabular}
\end{table*}

\section{Per-Scene Results}
\label{sec:per_scene_results}

We report per-scene quality and efficiency metrics underlying
the averages in \autoref{tab:quality_metrics} and
\autoref{tab:performance_metrics}.

\begin{figure*}[!tbp]
    \centering
    \setlength{\tabcolsep}{0.5pt}
    \renewcommand{\arraystretch}{0}
    \begin{tabular}{cccccc}

    & Ground Truth & Beta-Splatting & 3DGS-MCMC & ImprovedGS & \textbf{Ours} \\[2.5pt]

    \raisebox{25pt}{\rotatebox{90}{\small Room}} &
    \spyimg{0.196\linewidth}{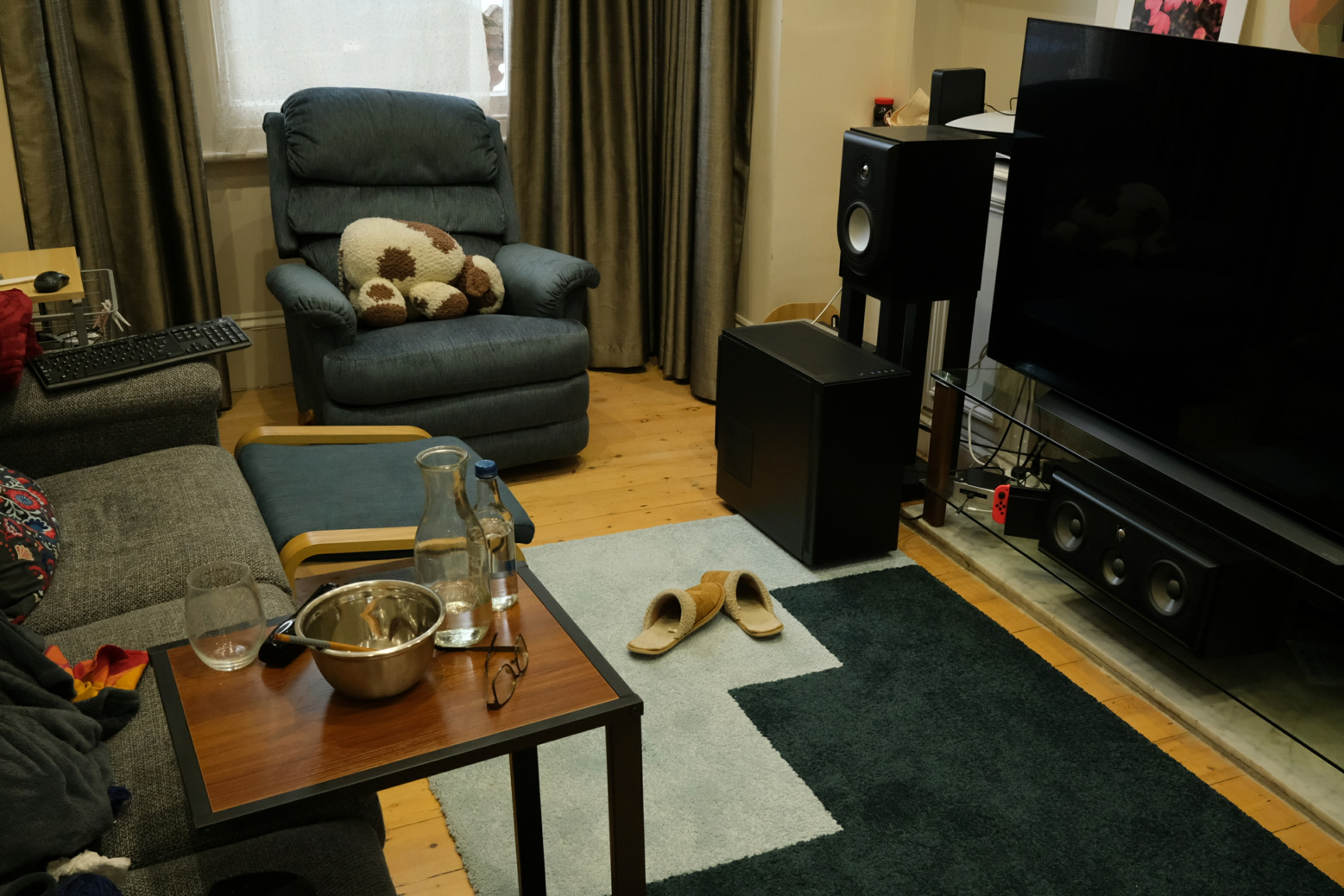}{2.8,2.1}{3.4,0.6}&
    \spyimg{0.196\linewidth}{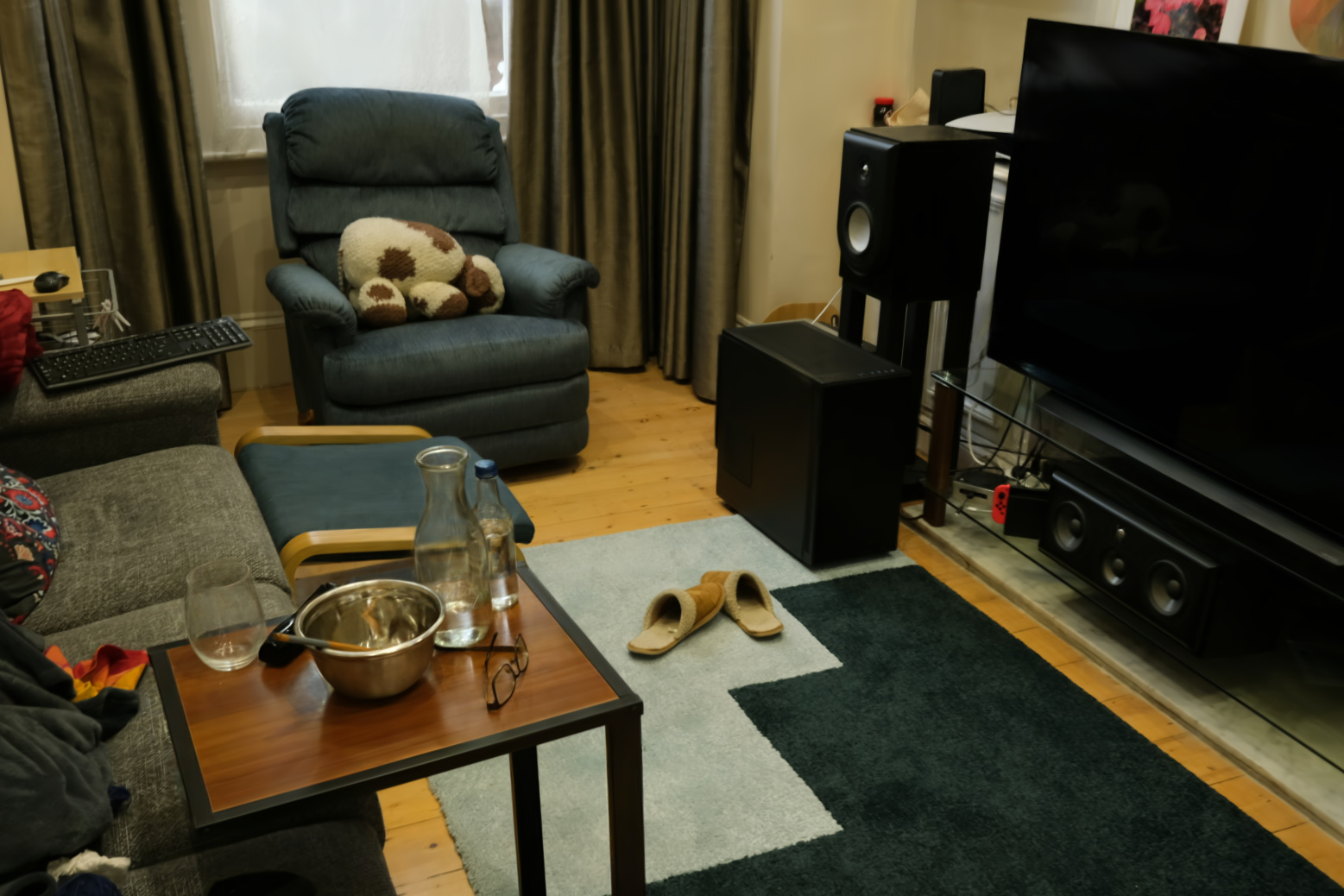}{2.8,2.1}{3.4,0.6}&
    \spyimg{0.196\linewidth}{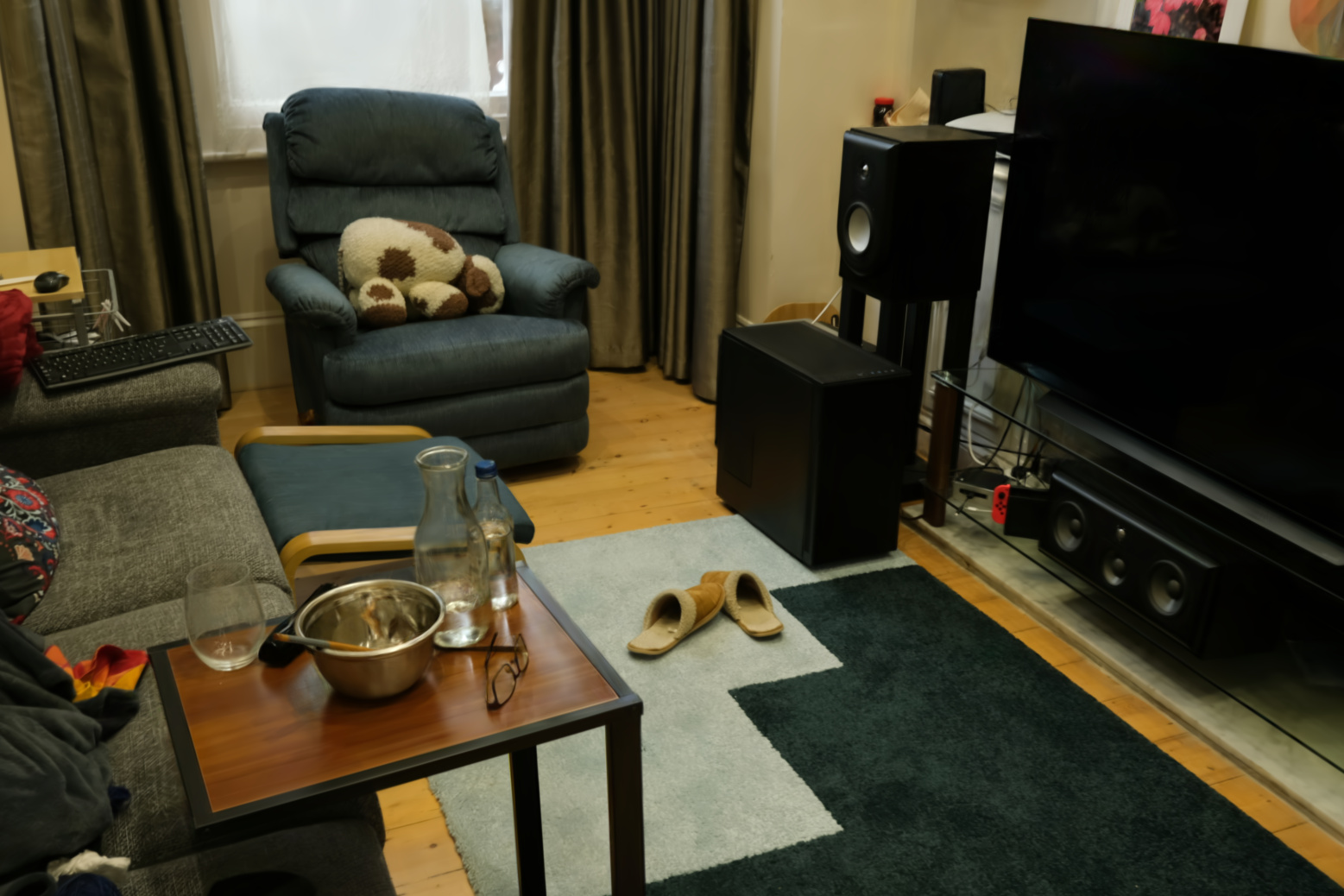}{2.8,2.1}{3.4,0.6}&
    \spyimg{0.196\linewidth}{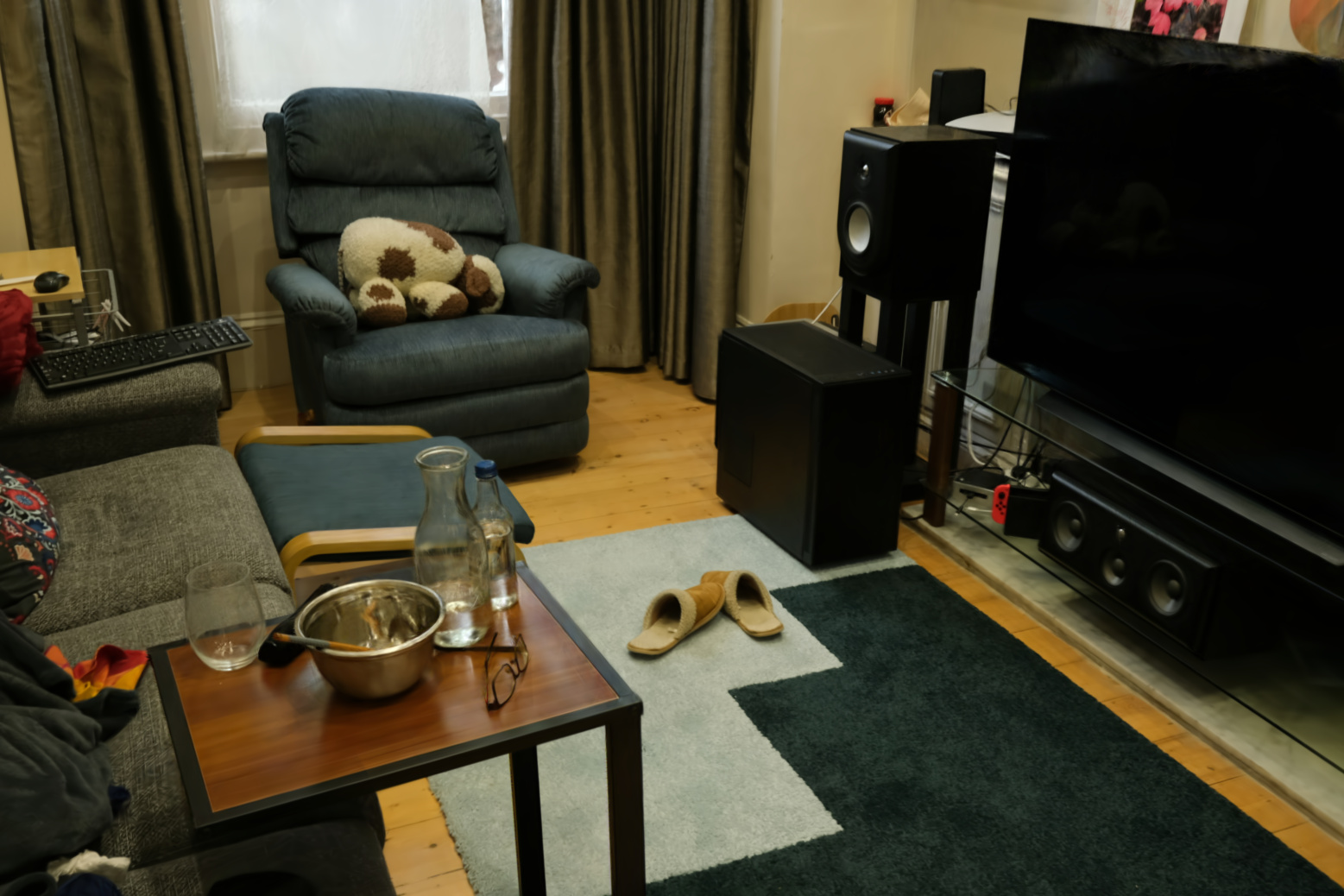}{2.8,2.1}{3.4,0.6}&
    \spyimg{0.196\linewidth}{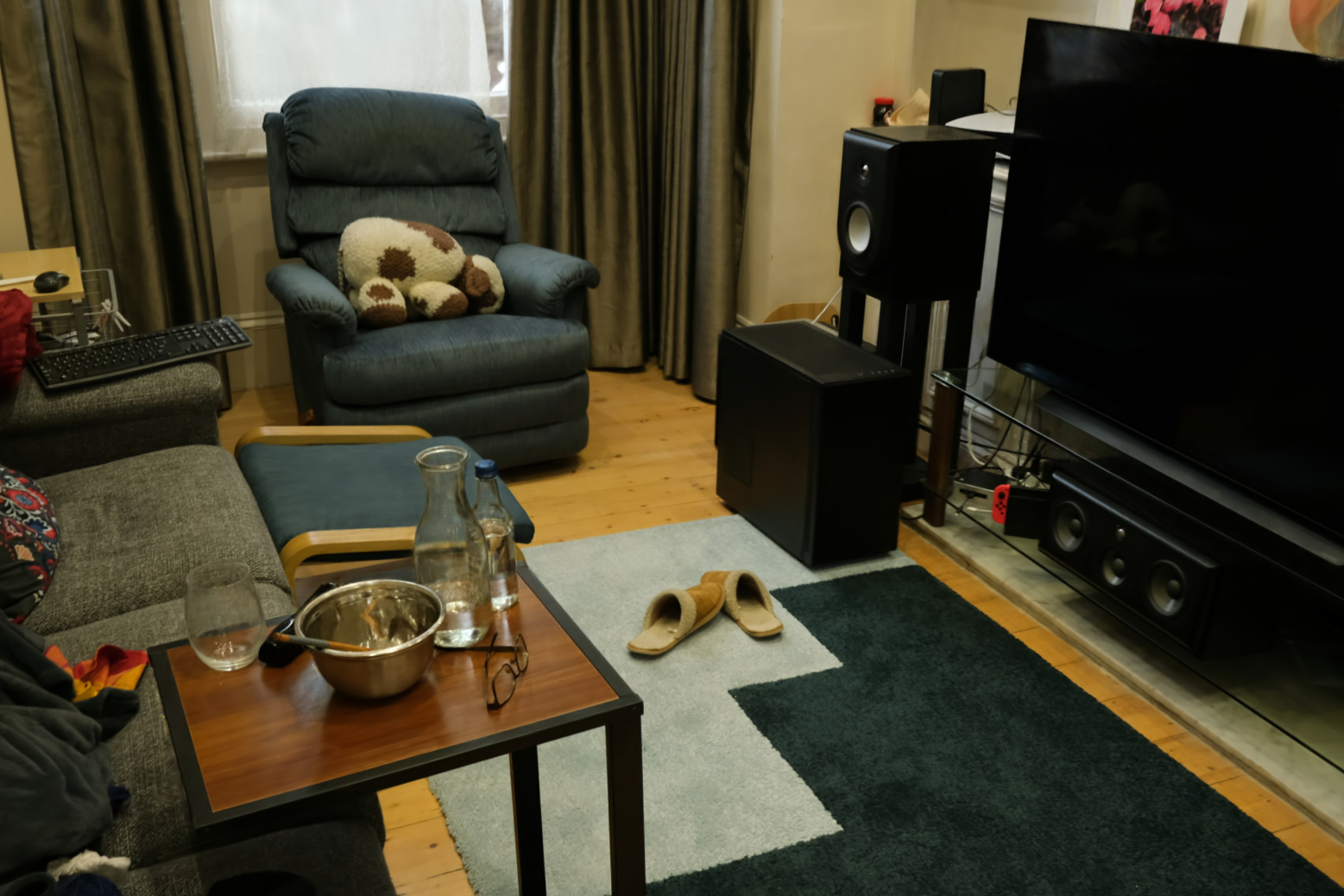}{2.8,2.1}{3.4,0.6} \\[2pt]

    \raisebox{20pt}{\rotatebox{90}{\small Counter}} &
    \spyimgtwo{0.196\linewidth}{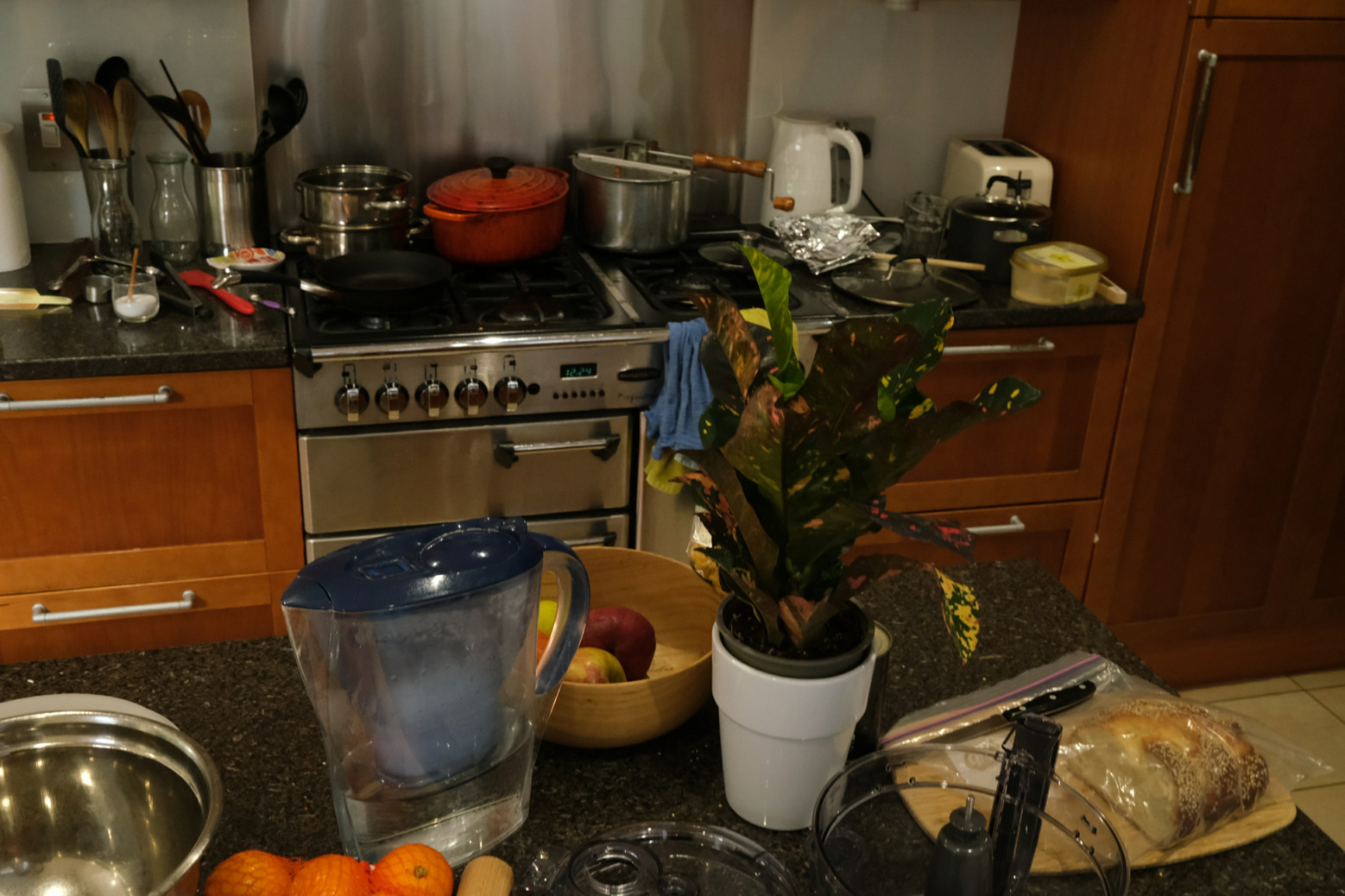}{1.1,0.8}{1.1,1.7}{3.2,2.1}{3.4,0.6}&
    \spyimgtwo{0.196\linewidth}{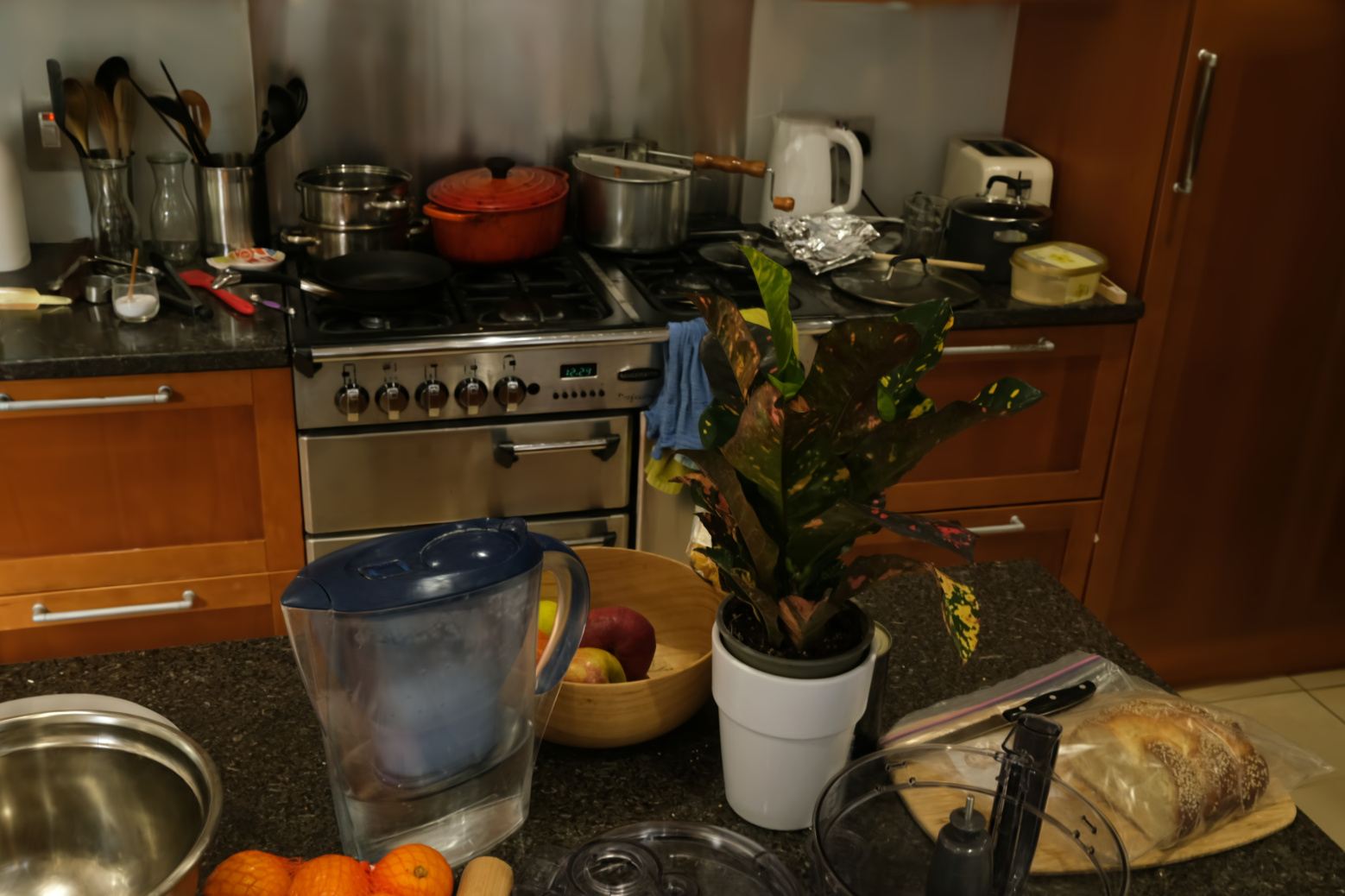}{1.1,0.8}{1.1,1.7}{3.2,2.1}{3.4,0.6}&
    \spyimgtwo{0.196\linewidth}{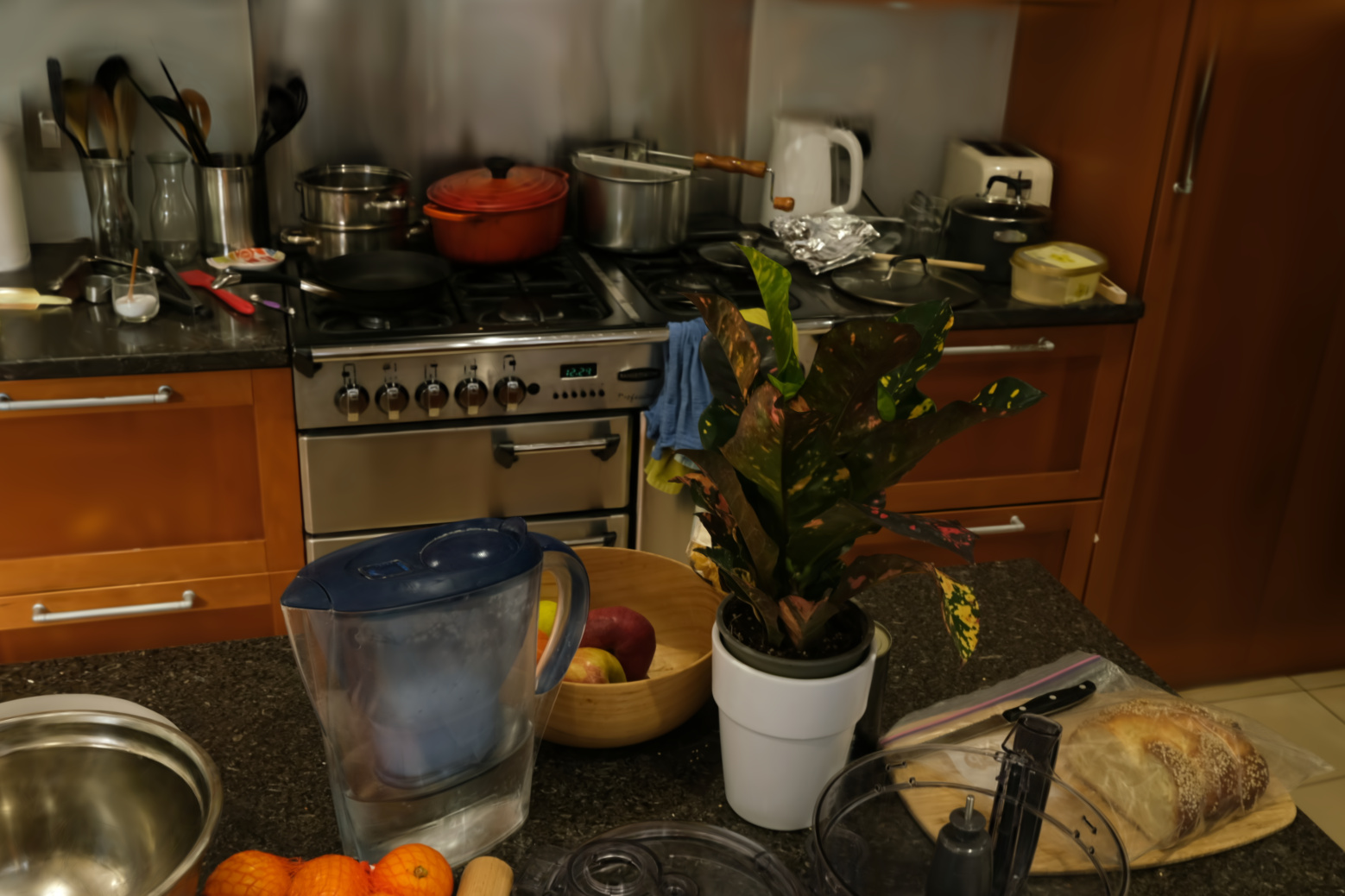}{1.1,0.8}{1.1,1.7}{3.2,2.1}{3.4,0.6}&
    \spyimgtwo{0.196\linewidth}{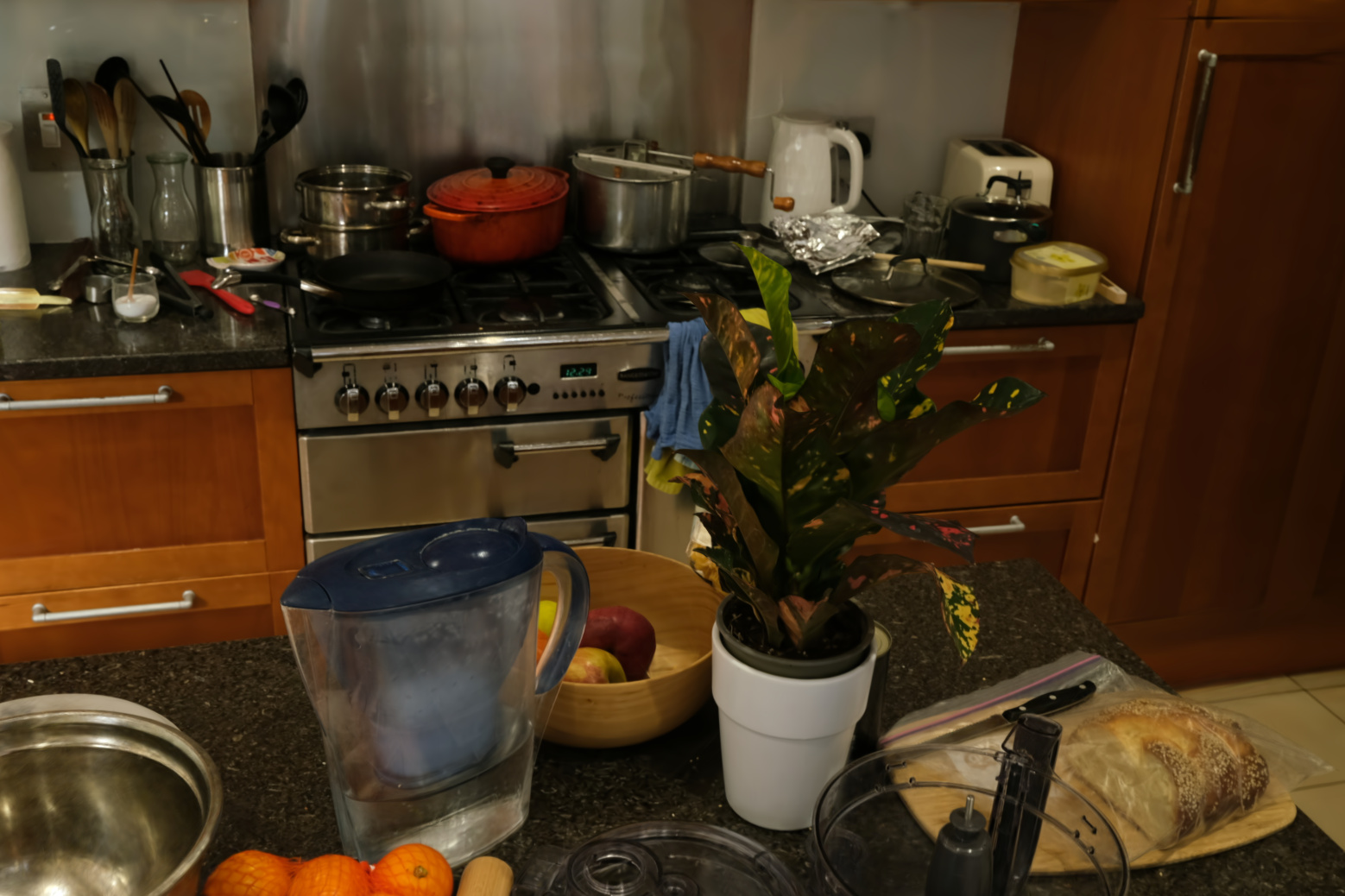}{1.1,0.8}{1.1,1.7}{3.2,2.1}{3.4,0.6}&
    \spyimgtwo{0.196\linewidth}{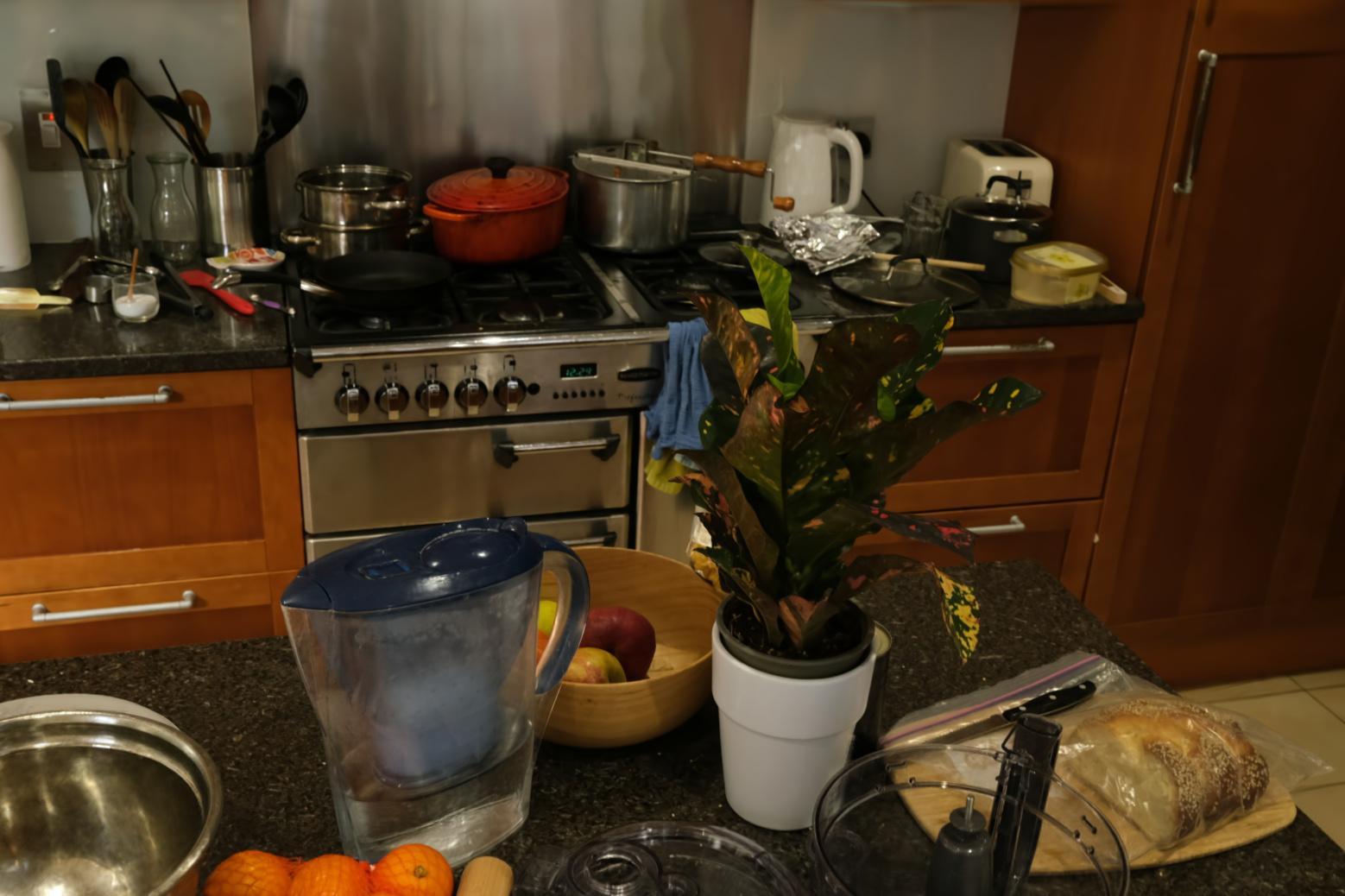}{1.1,0.8}{1.1,1.7}{3.2,2.1}{3.4,0.6} \\[2pt]
    \raisebox{15pt}{\rotatebox{90}{\small Drjohnson}} &
    \spyimg{0.196\linewidth}{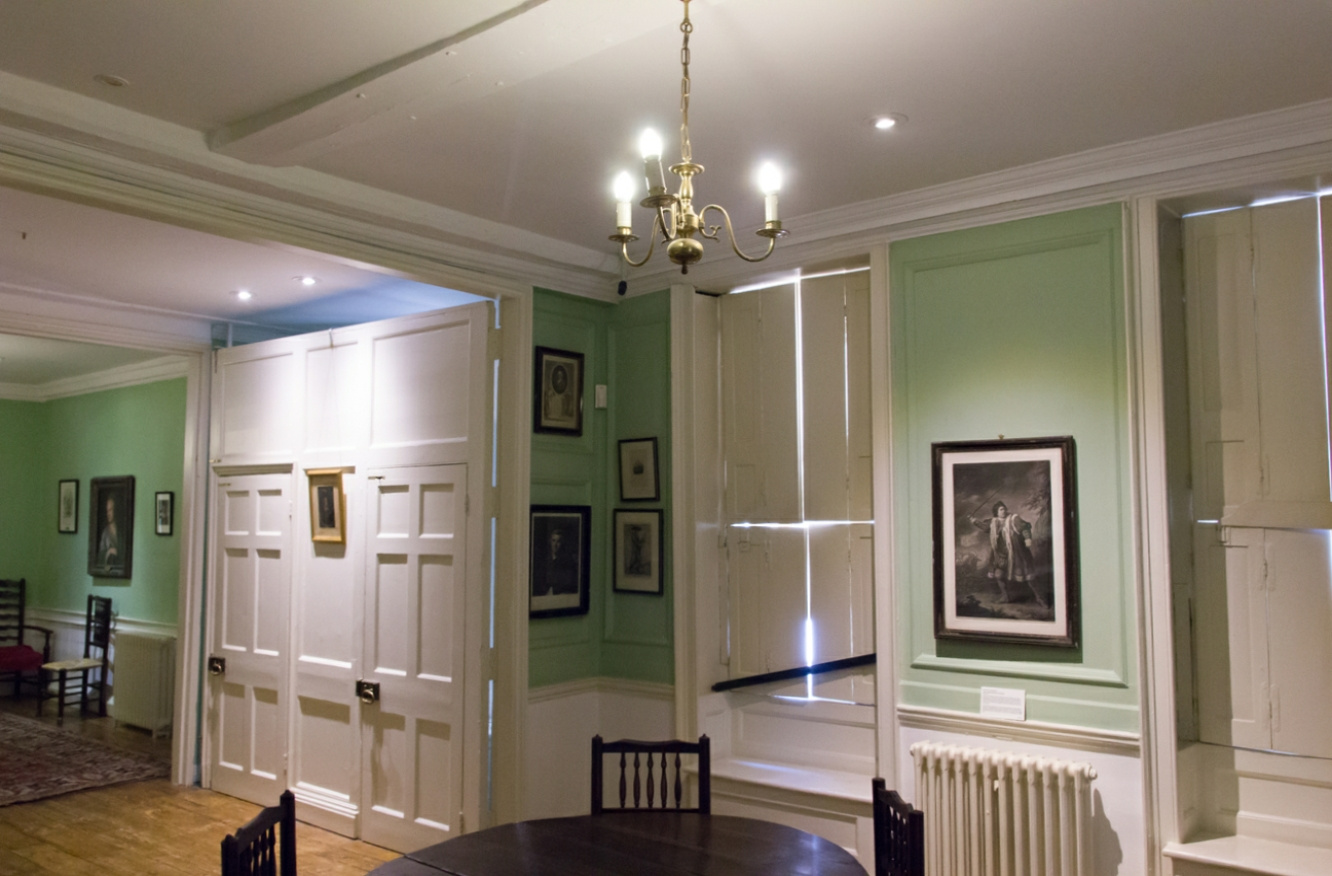}{1.4,0.24}{3.4, 1.7}&
    \spyimg{0.196\linewidth}{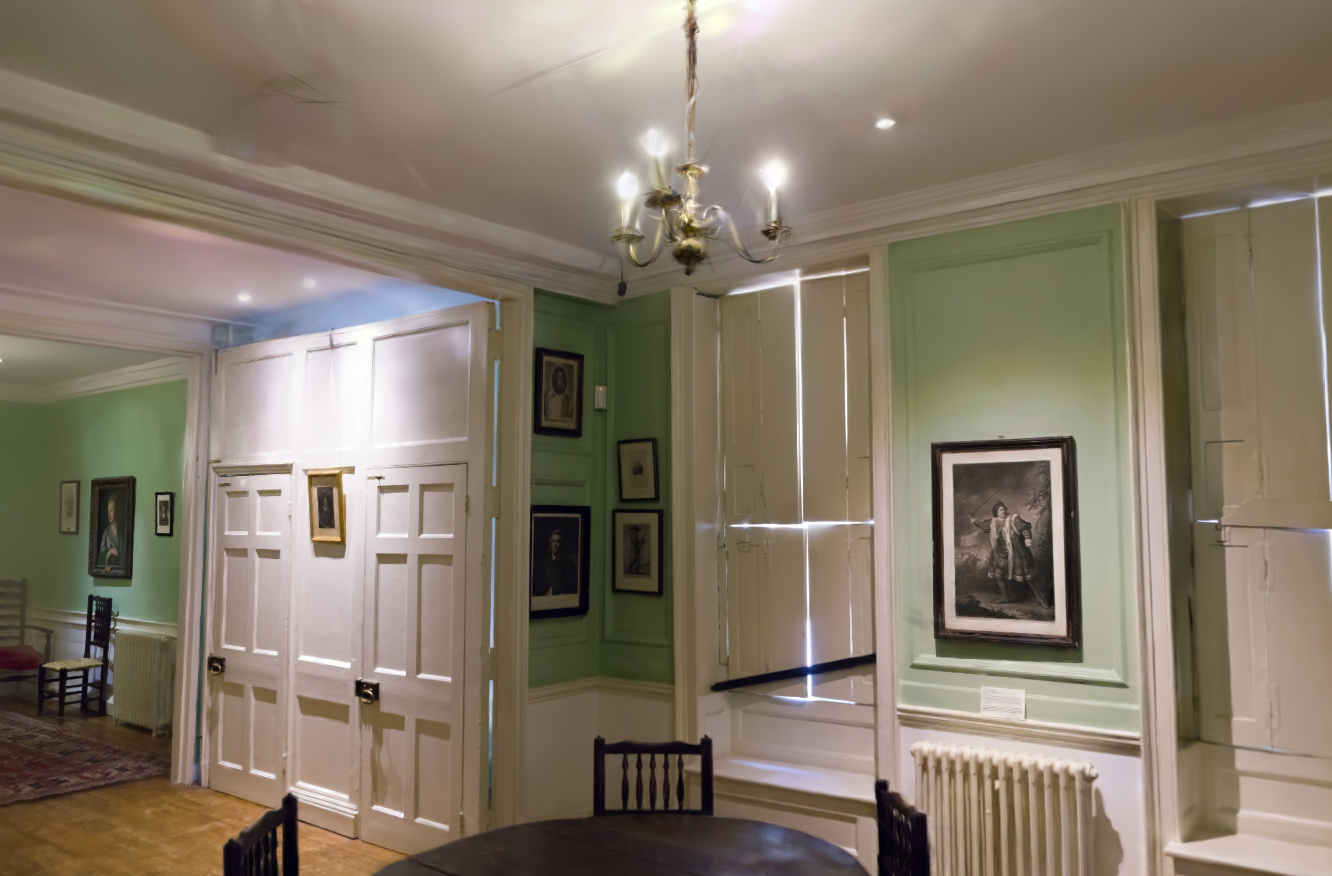}{1.4,0.24}{3.4, 1.7}&
    \spyimg{0.196\linewidth}{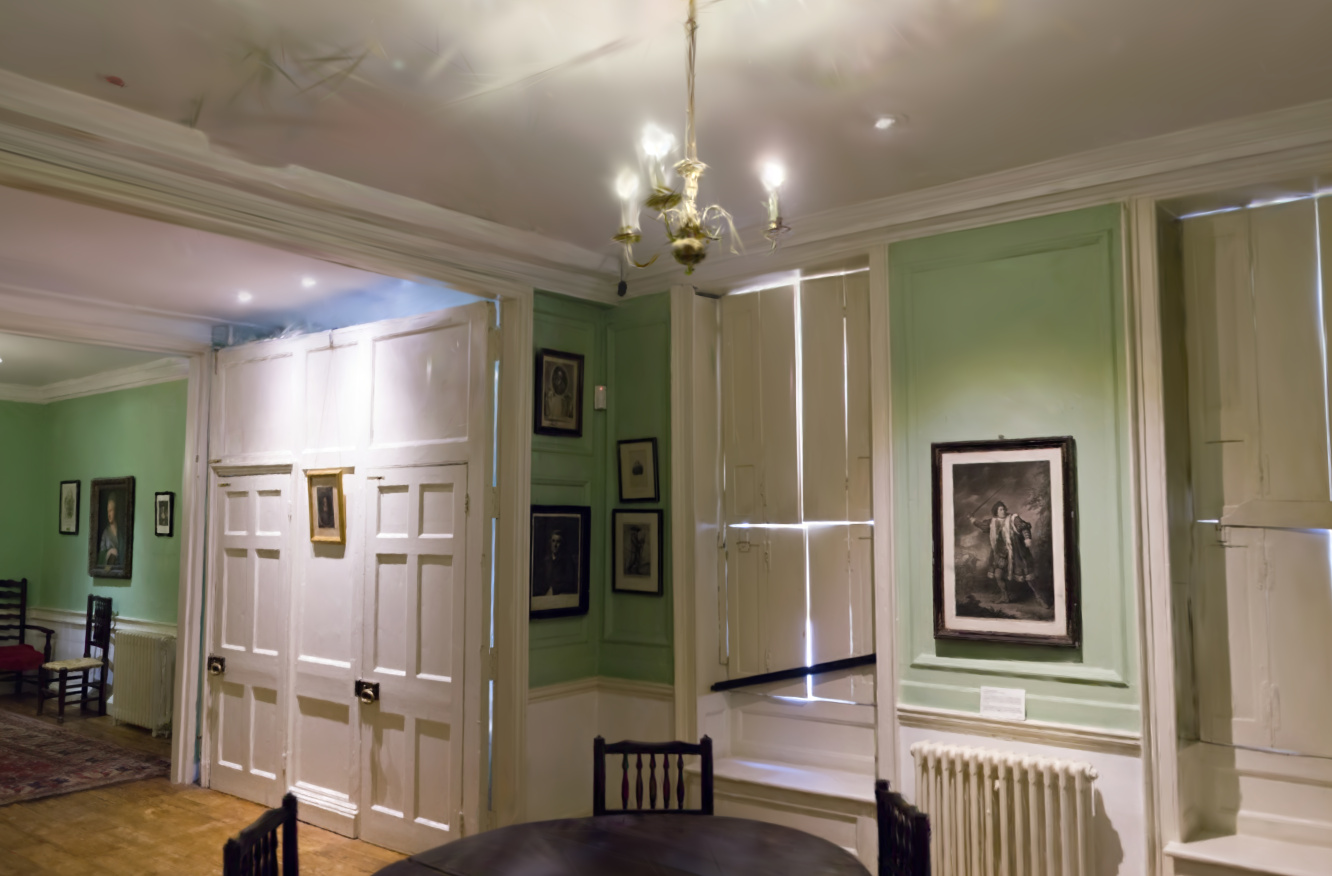}{1.4,0.24}{3.4, 1.7}&
    \spyimg{0.196\linewidth}{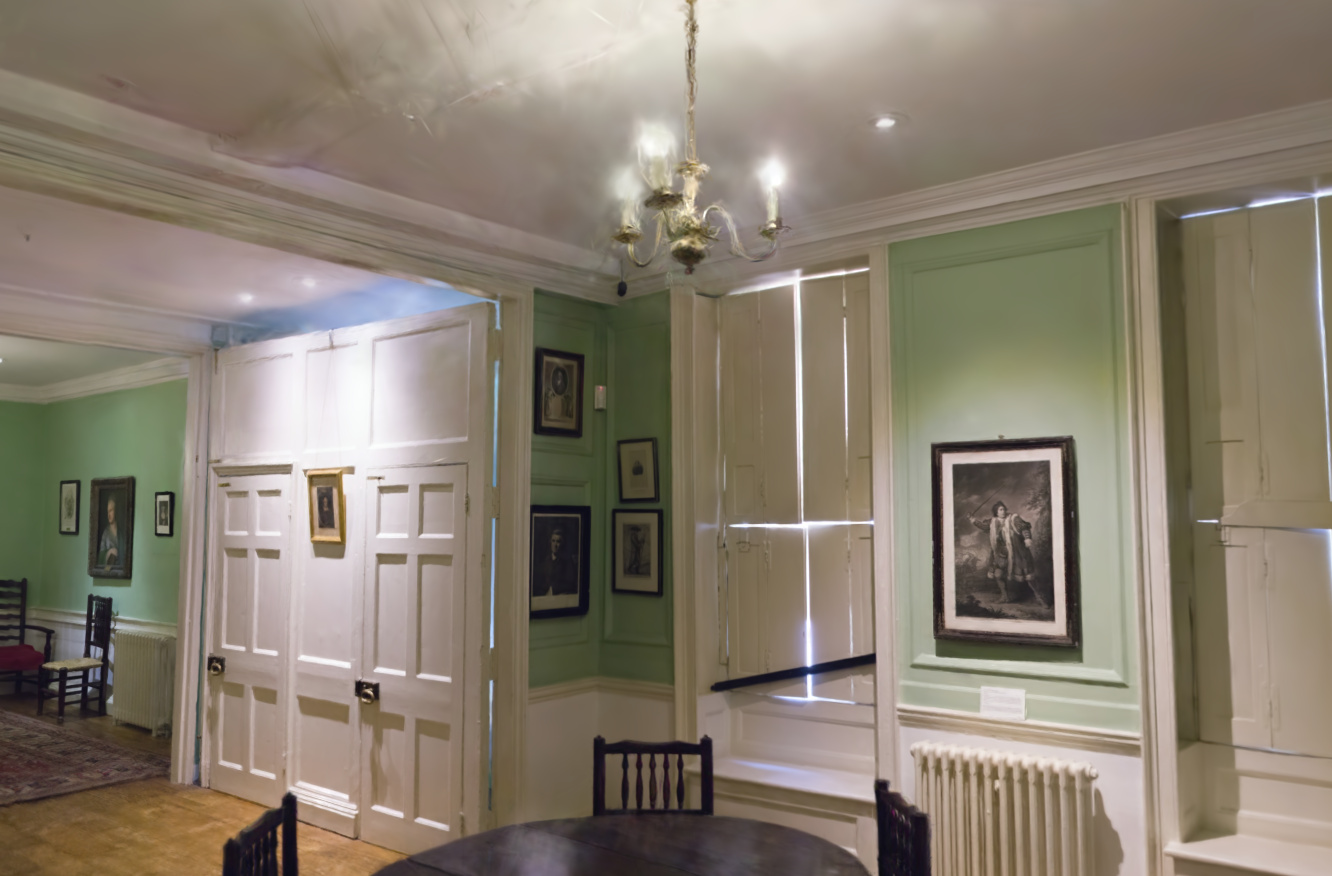}{1.4,0.24}{3.4, 1.7}&
    \spyimg{0.196\linewidth}{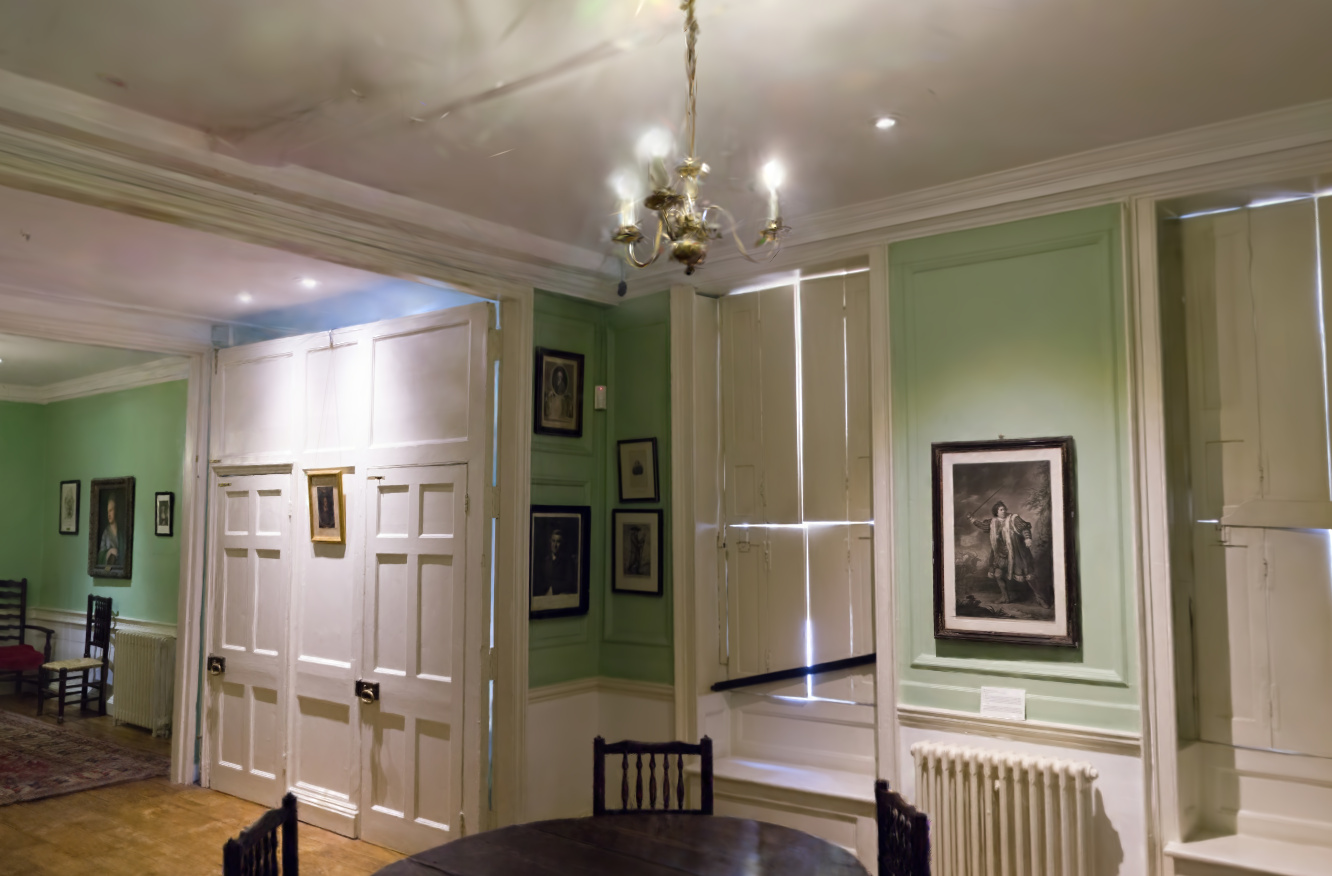}{1.4,0.24}{3.4, 1.7} \\[2pt]
\raisebox{18pt}{\rotatebox{90}{\small Playroom}} &
    \spyimg{0.196\linewidth}{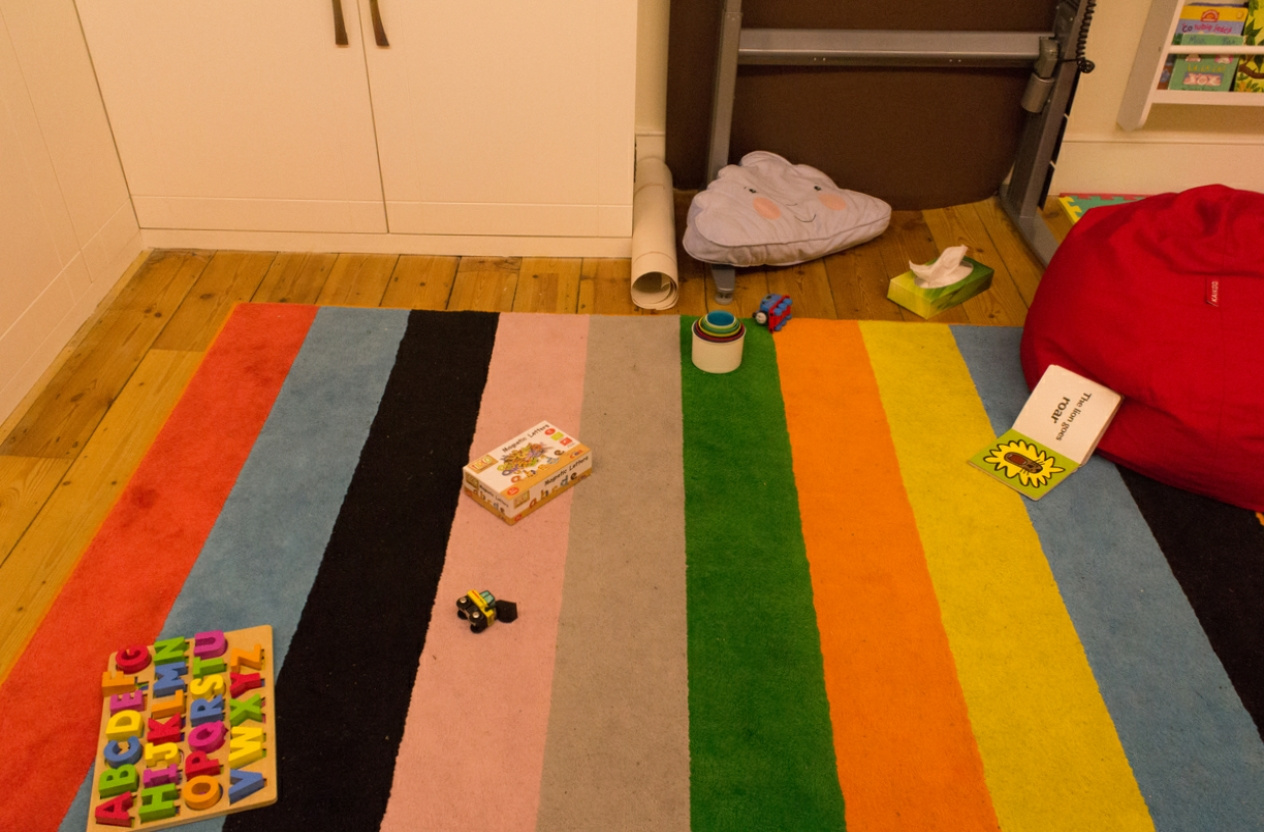}{0.60,0.40}{2.72,0.6}&
    \spyimg{0.196\linewidth}{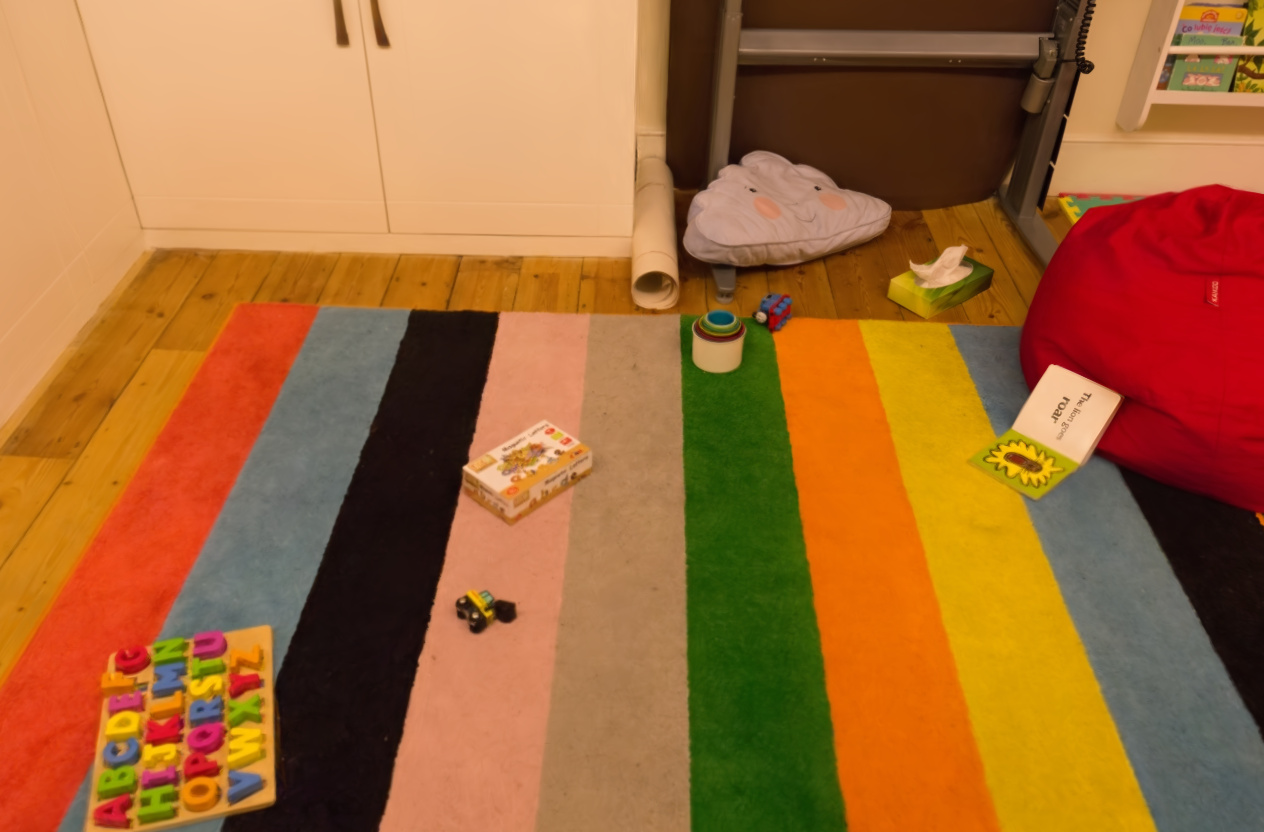}{0.60,0.40}{2.72,0.6}&
    \spyimg{0.196\linewidth}{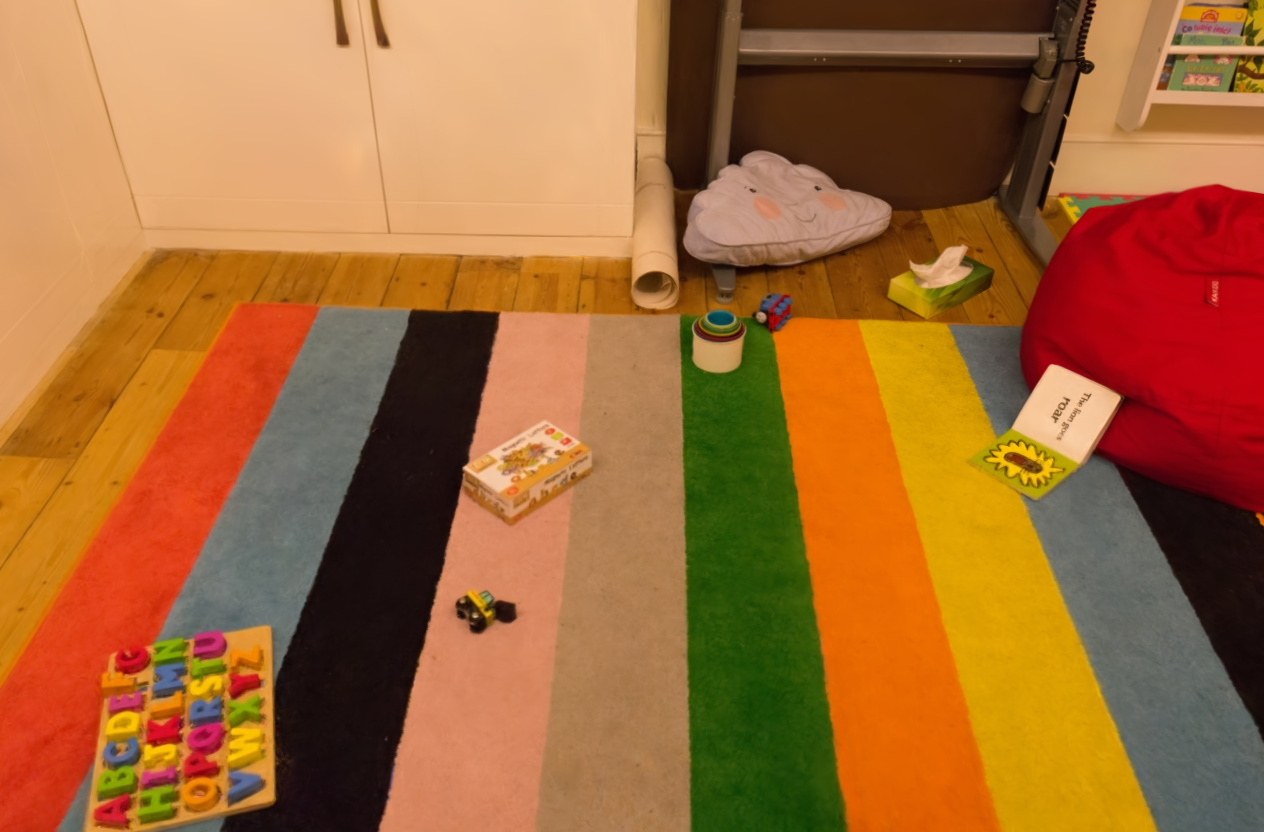}{0.60,0.40}{2.72,0.6}&
    \spyimg{0.196\linewidth}{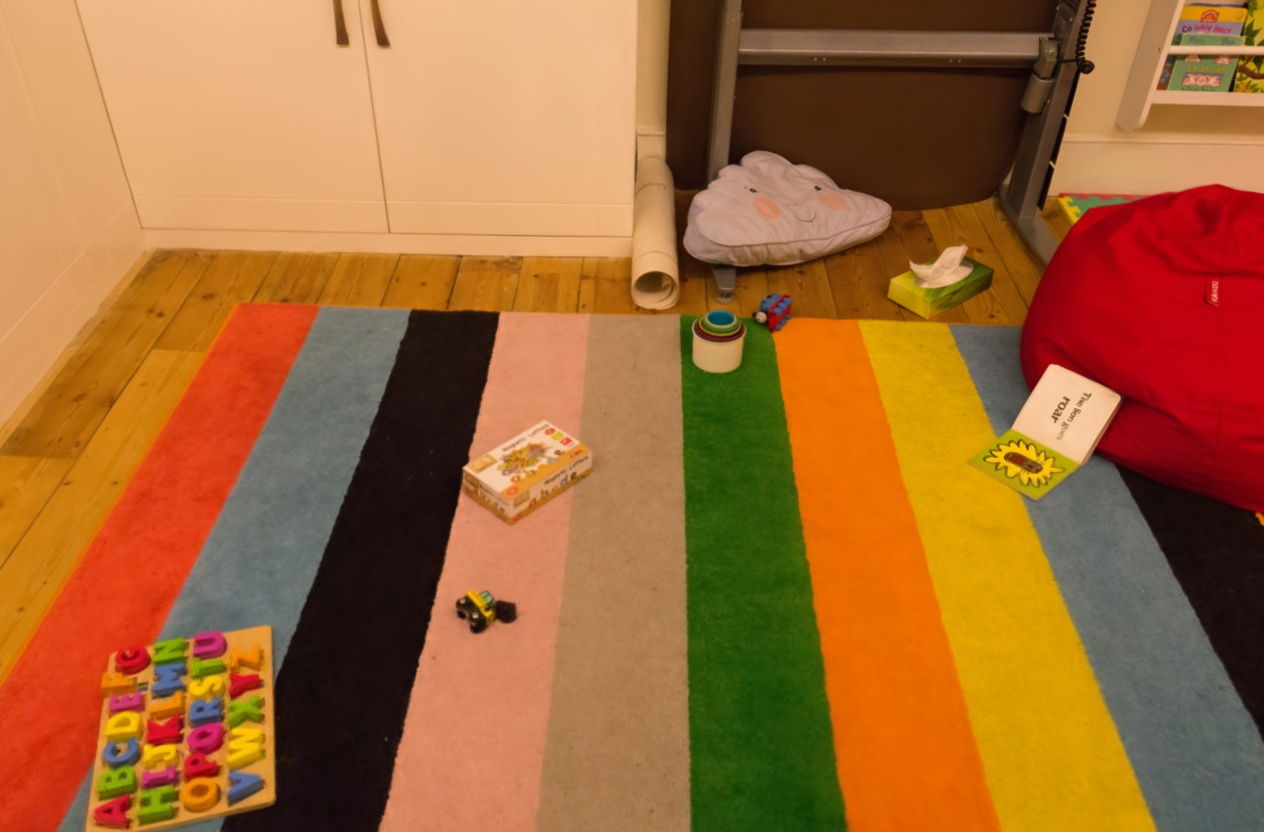}{0.60,0.40}{2.72,0.6}&
    \spyimg{0.196\linewidth}{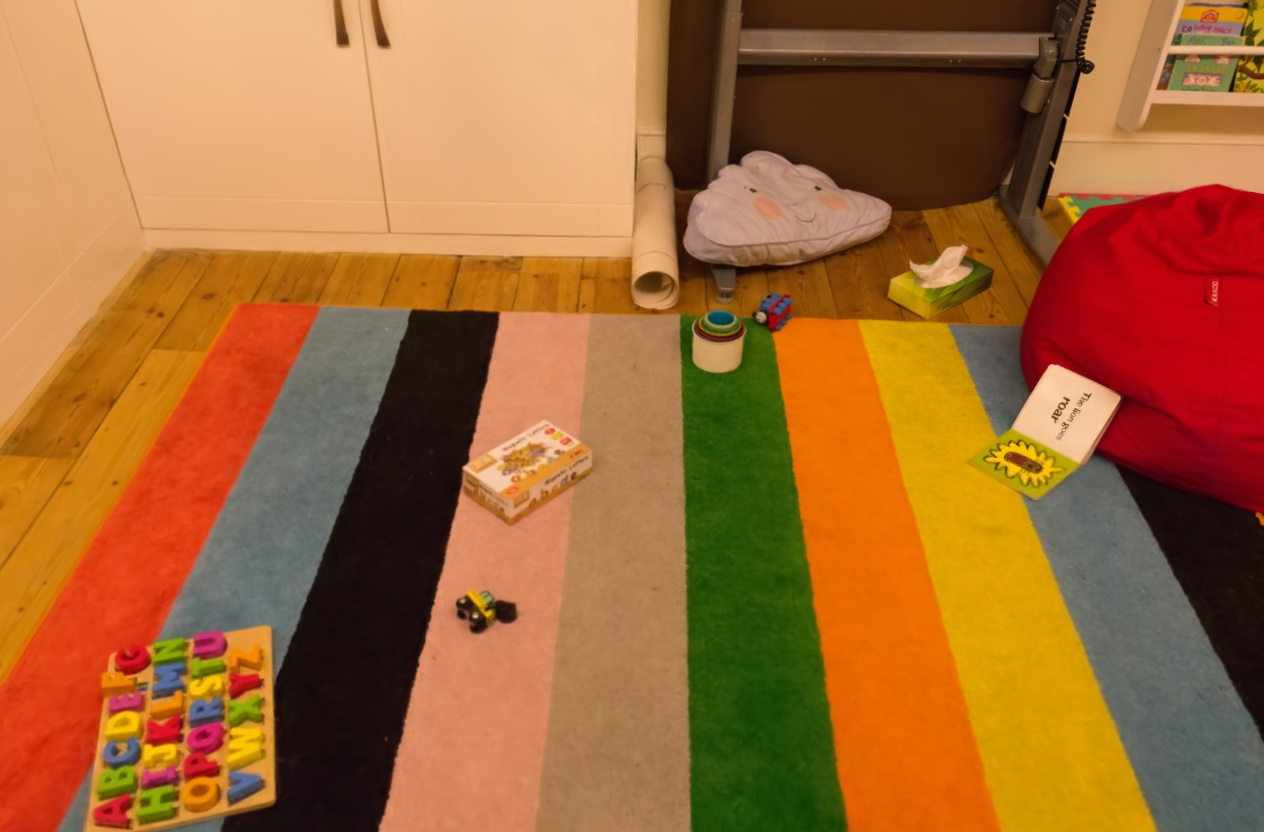}{0.60,0.40}{2.72,0.6} \\[2pt]
\raisebox{18pt}{\rotatebox{90}{\small Train}} &
    \spyimg{0.196\linewidth}{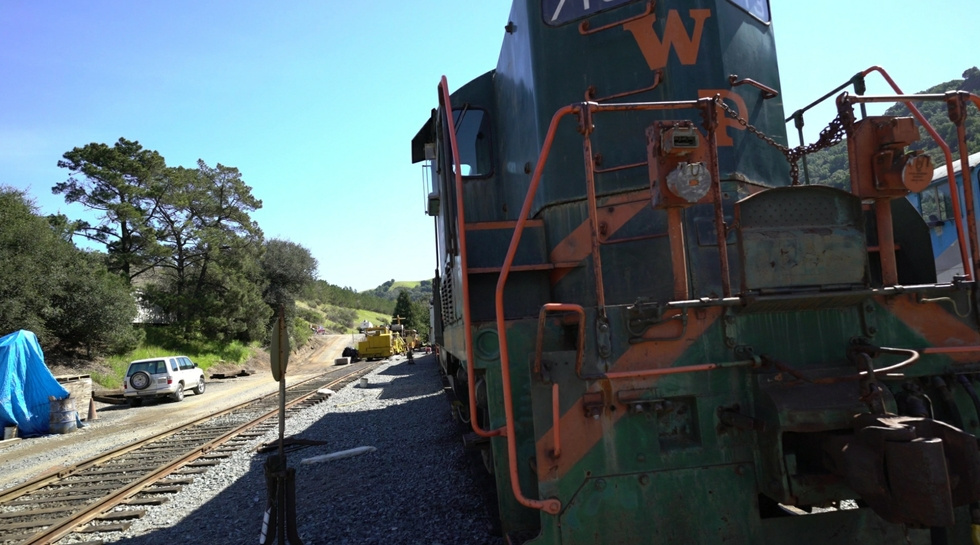}{1.45,0.9}{1.15,1.3}&
    \spyimg{0.196\linewidth}{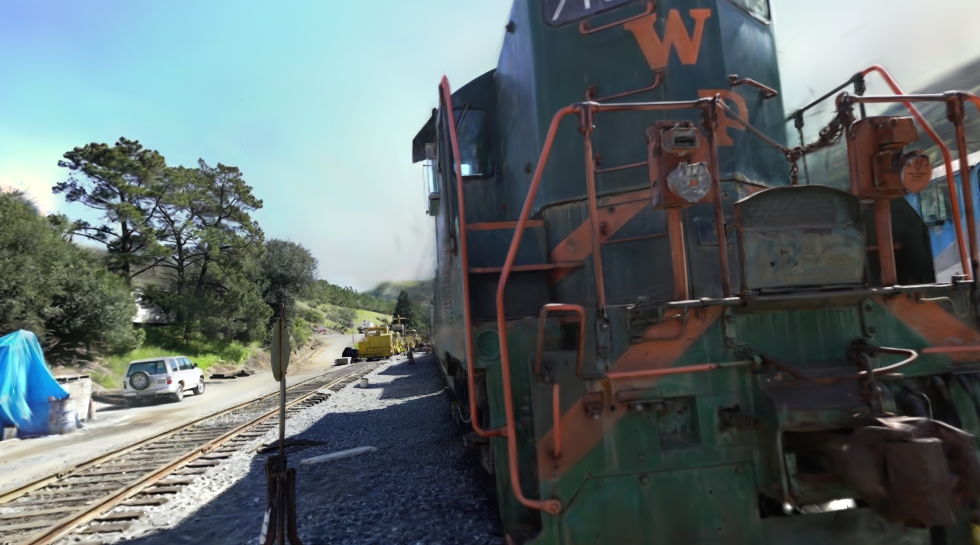}{1.45,0.9}{1.15,1.3}&
    \spyimg{0.196\linewidth}{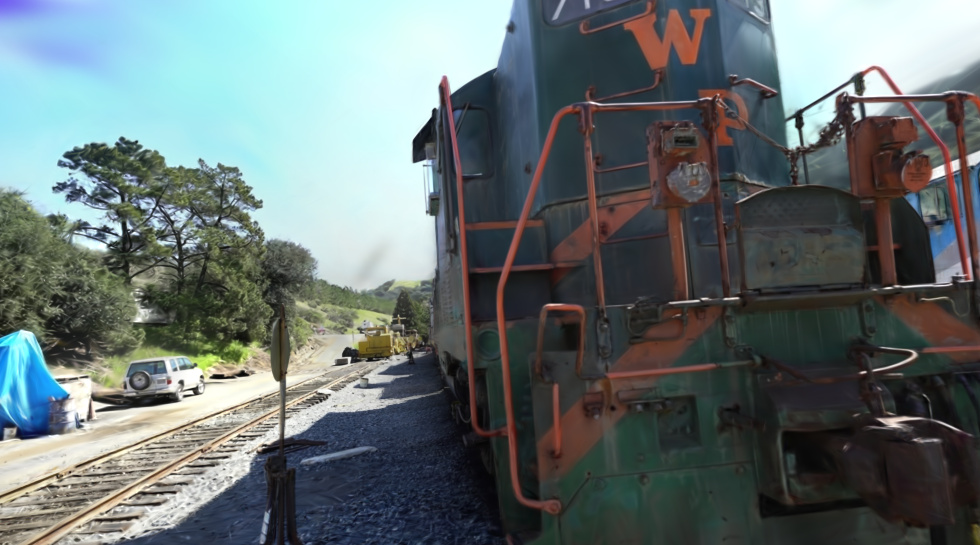}{1.45,0.9}{1.15,1.3}&
    \spyimg{0.196\linewidth}{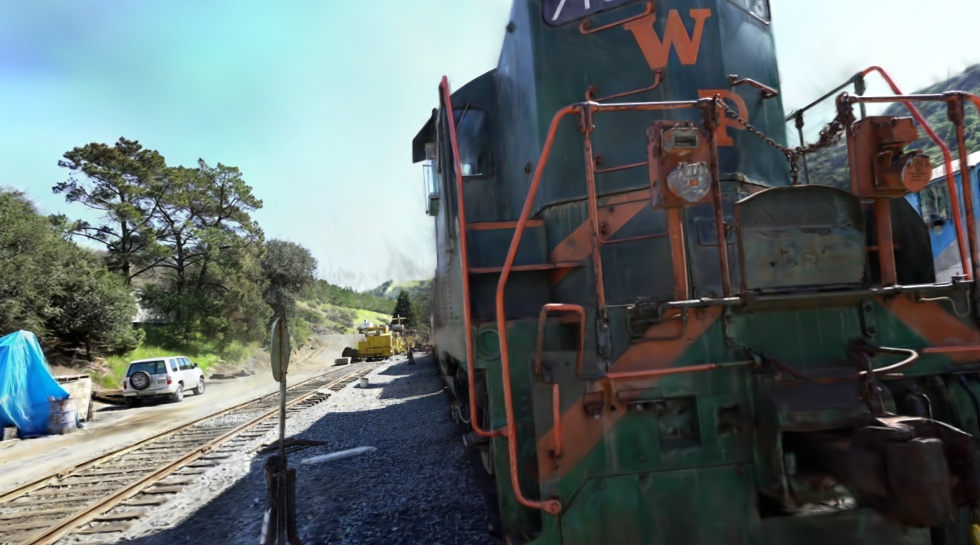}{1.45,0.9}{1.15,1.3}&
    \spyimg{0.196\linewidth}{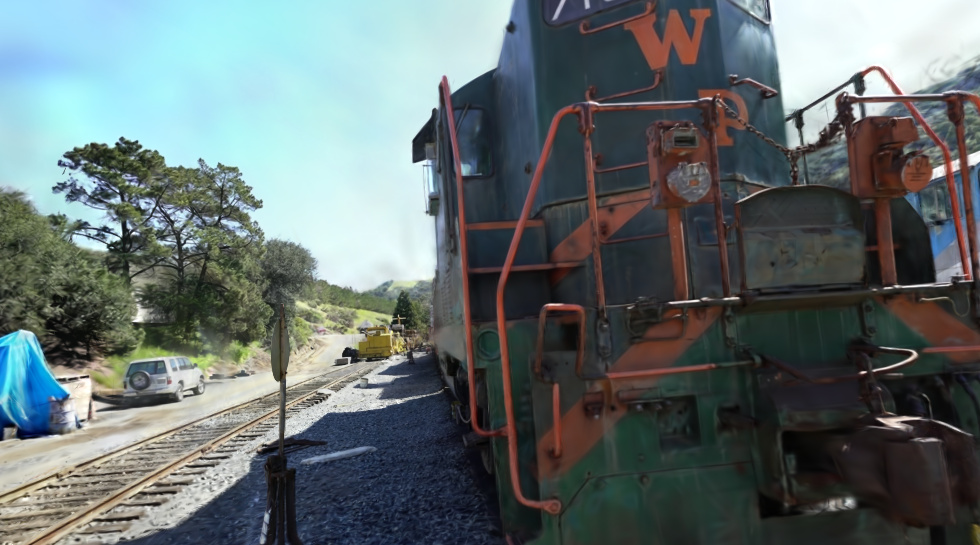}{1.45,0.9}{1.15,1.3} \\[2pt]
\raisebox{18pt}{\rotatebox{90}{\small Truck}} &
    \spyimg{0.196\linewidth}{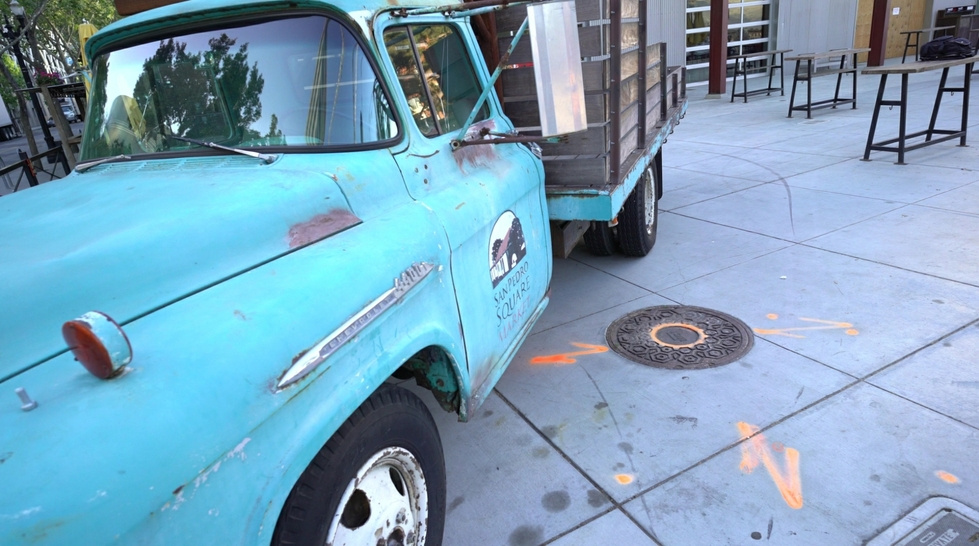}{0.35,1.65}{3.4,0.6}&
    \spyimg{0.196\linewidth}{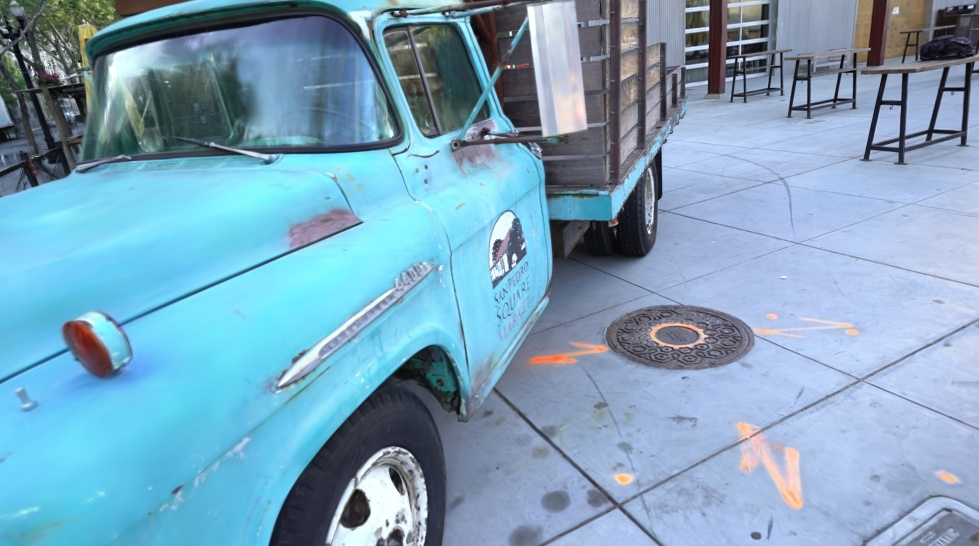}{0.35,1.65}{3.4,0.6}&
    \spyimg{0.196\linewidth}{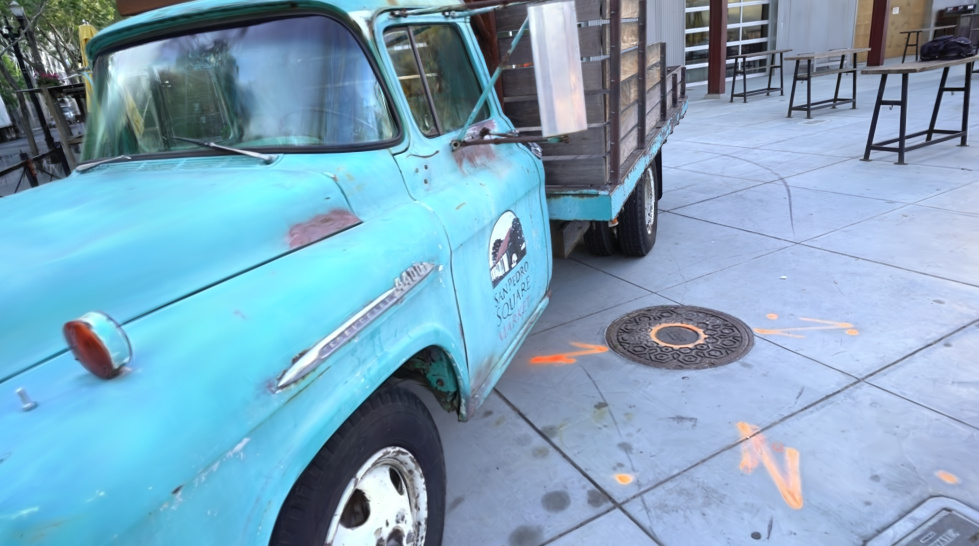}{0.35,1.65}{3.4,0.6}&
    \spyimg{0.196\linewidth}{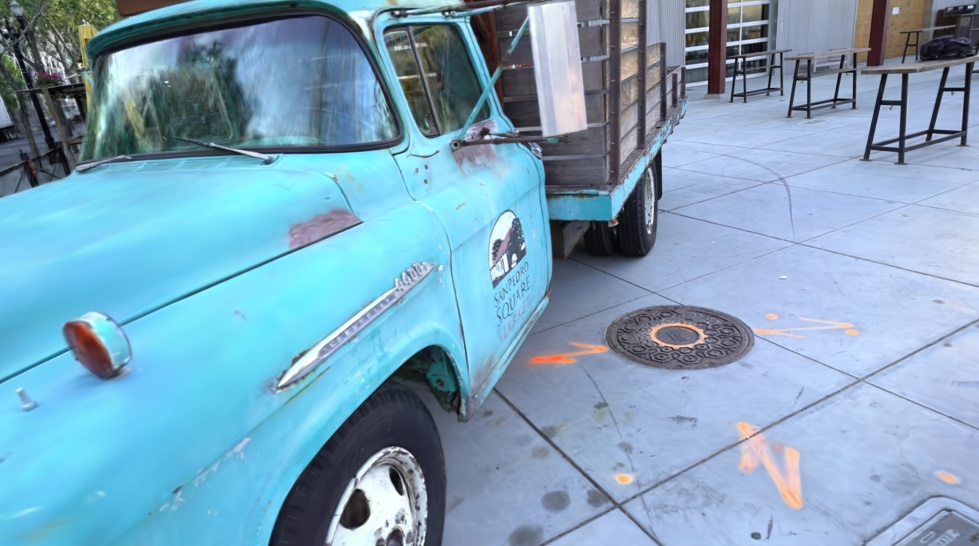}{0.35,1.65}{3.4,0.6}&
    \spyimg{0.196\linewidth}{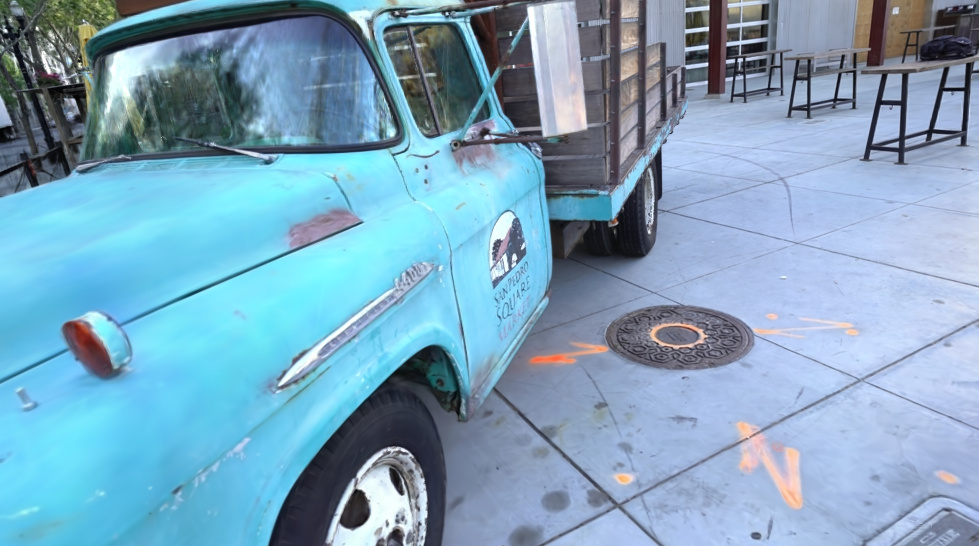}{0.35,1.65}{3.4,0.6} \\
    \end{tabular}
    \caption{Additional qualitative comparisons, extending
    \autoref{fig:results_visual}. Yellow boxes mark zoomed regions
    chosen for specular content, fine detail, and far backgrounds.}
    \label{fig:results_visual_suppl}
\end{figure*}

\begin{figure*}[!tbp]
    \centering
    \setlength{\tabcolsep}{1pt}
    \renewcommand{\arraystretch}{0}
    \begin{tabular}{lcccc}

    & Render & Gaussians & Beta & Triangles \\[2pt]

    \raisebox{12pt}{\rotatebox{90}{\small\hspace{8pt}Drjohnson}} &
    \includegraphics[width=0.235\textwidth]{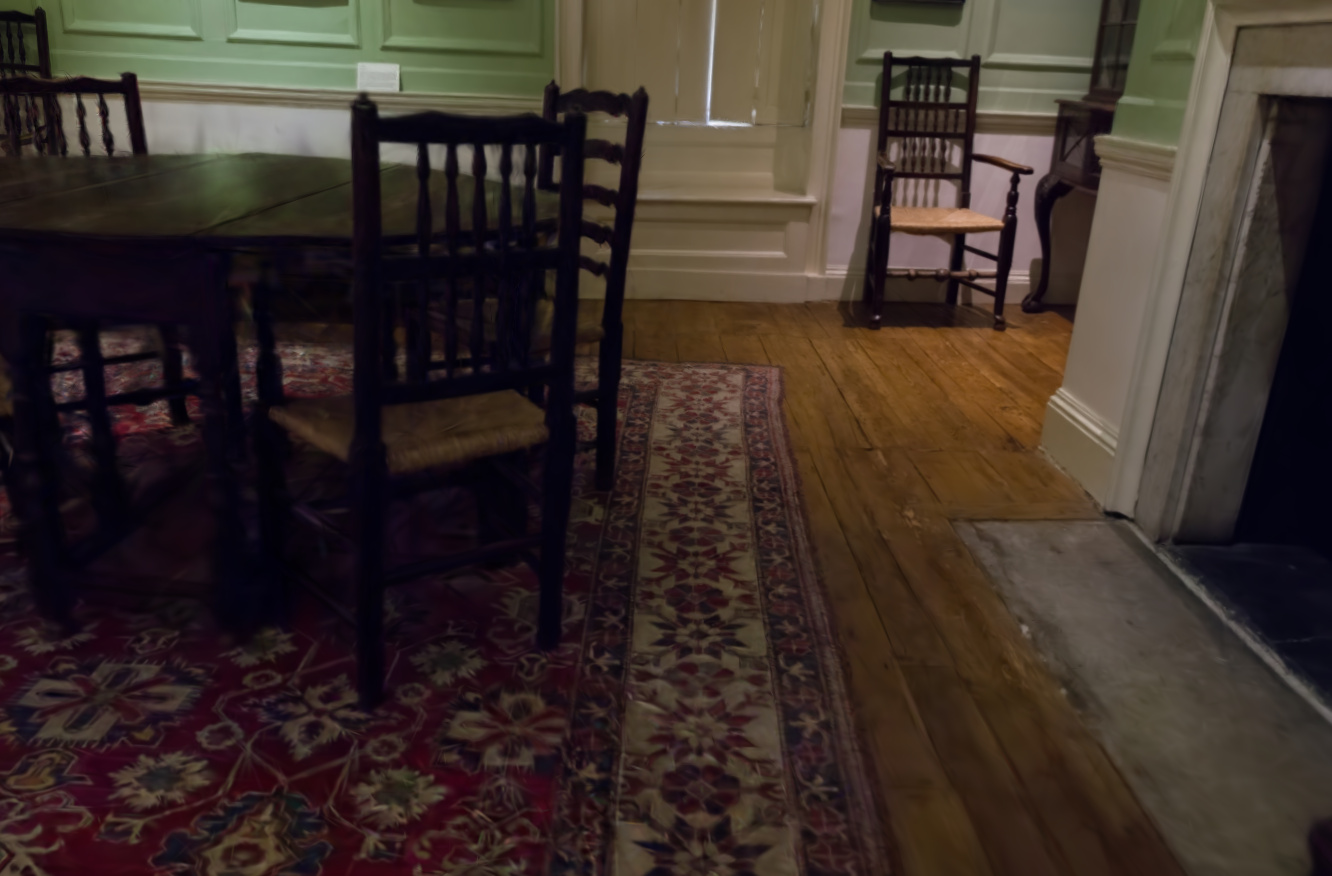} &
    \includegraphics[width=0.235\textwidth]{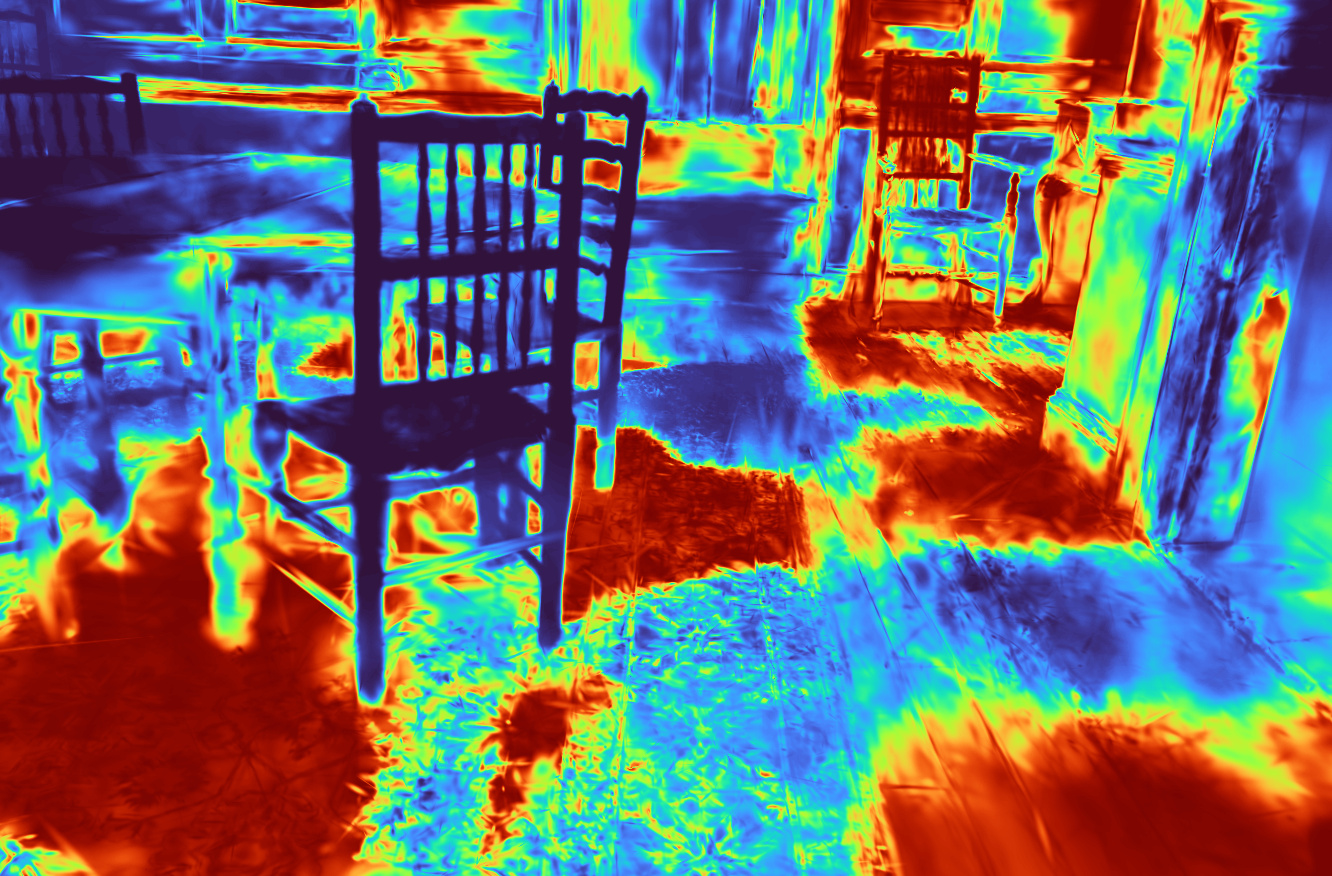} &
    \includegraphics[width=0.235\textwidth]{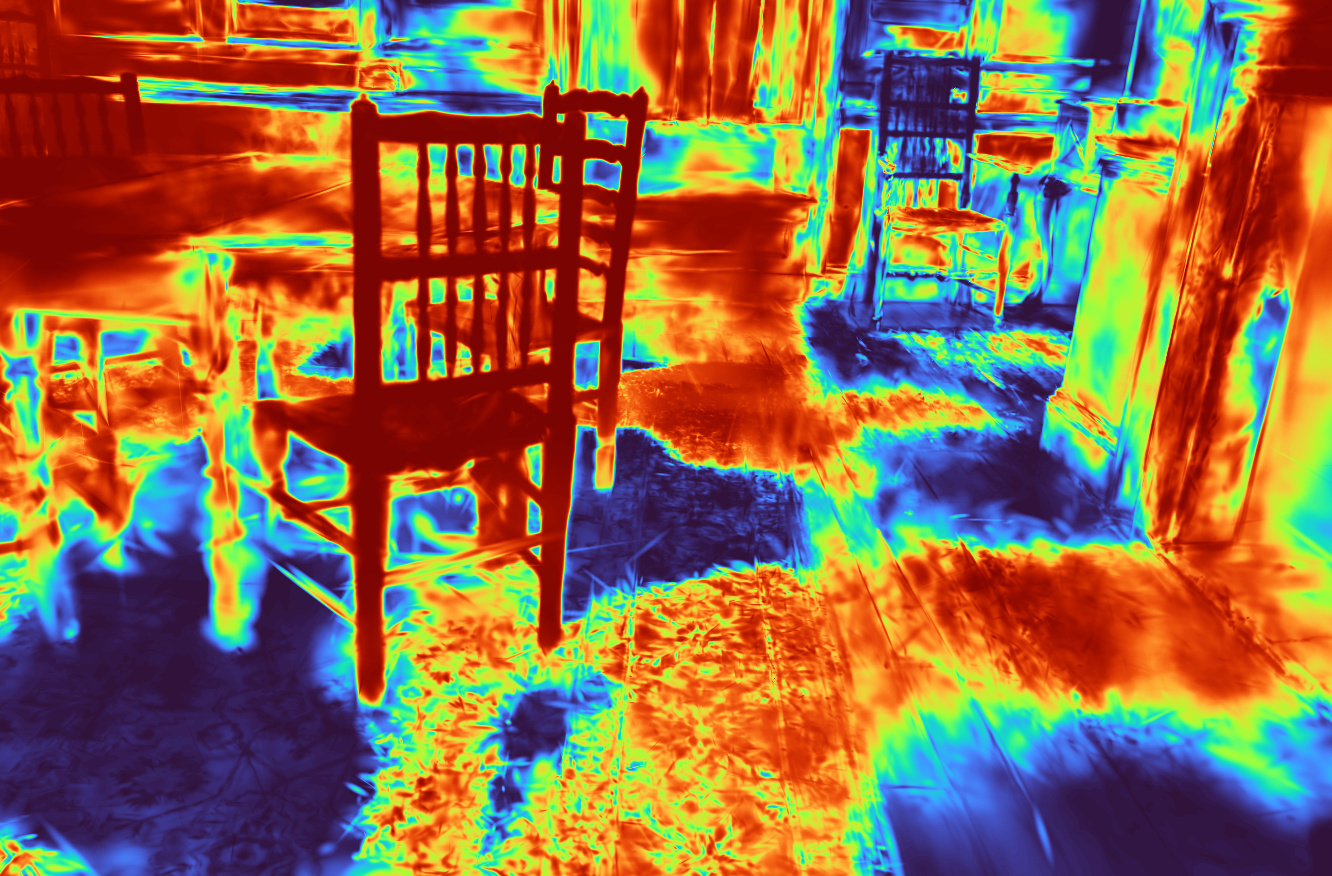} &
    \includegraphics[width=0.235\textwidth]{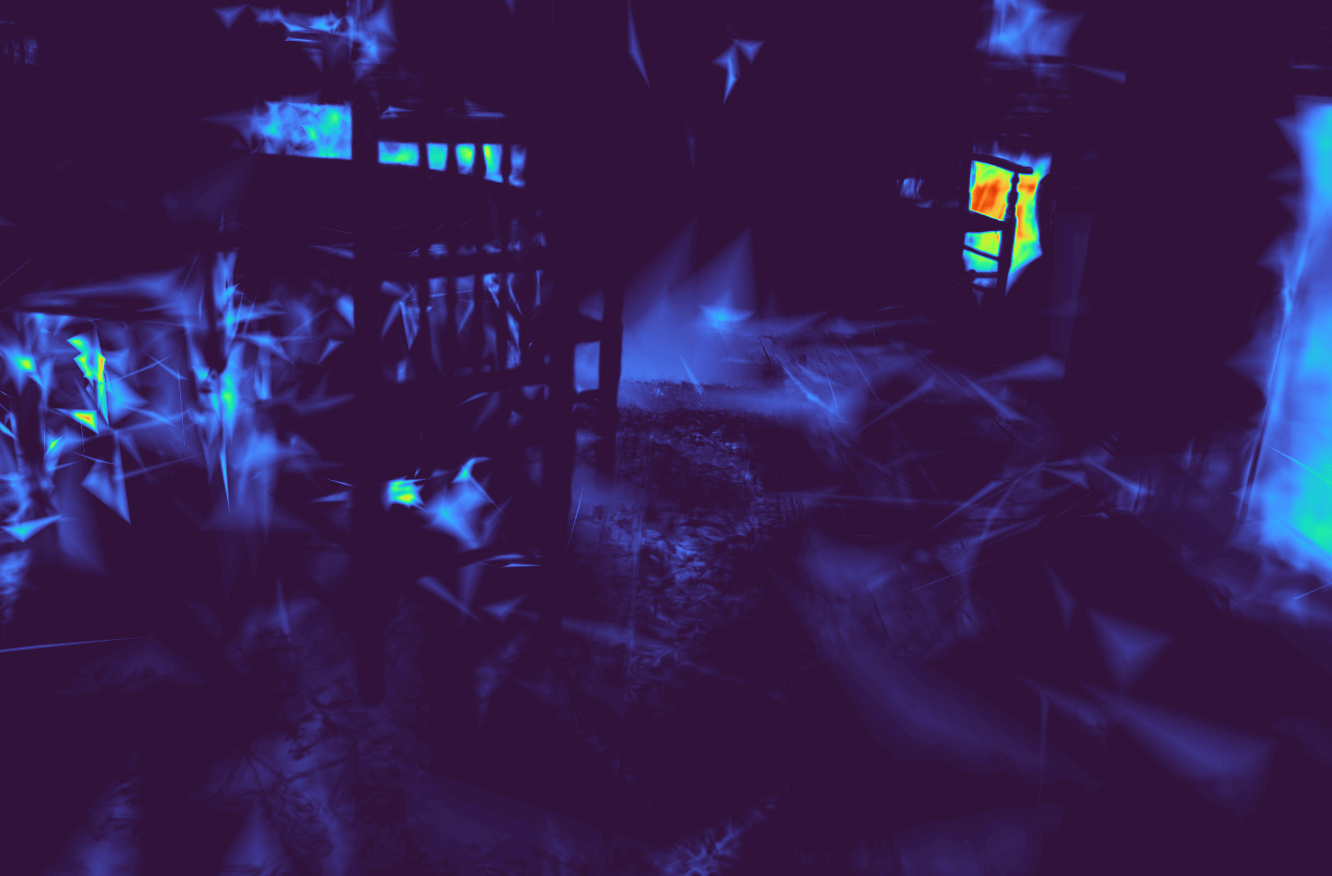} \\[2pt]

    \raisebox{15pt}{\rotatebox{90}{\small\hspace{8pt}Flowers}} &
    \includegraphics[width=0.235\textwidth]{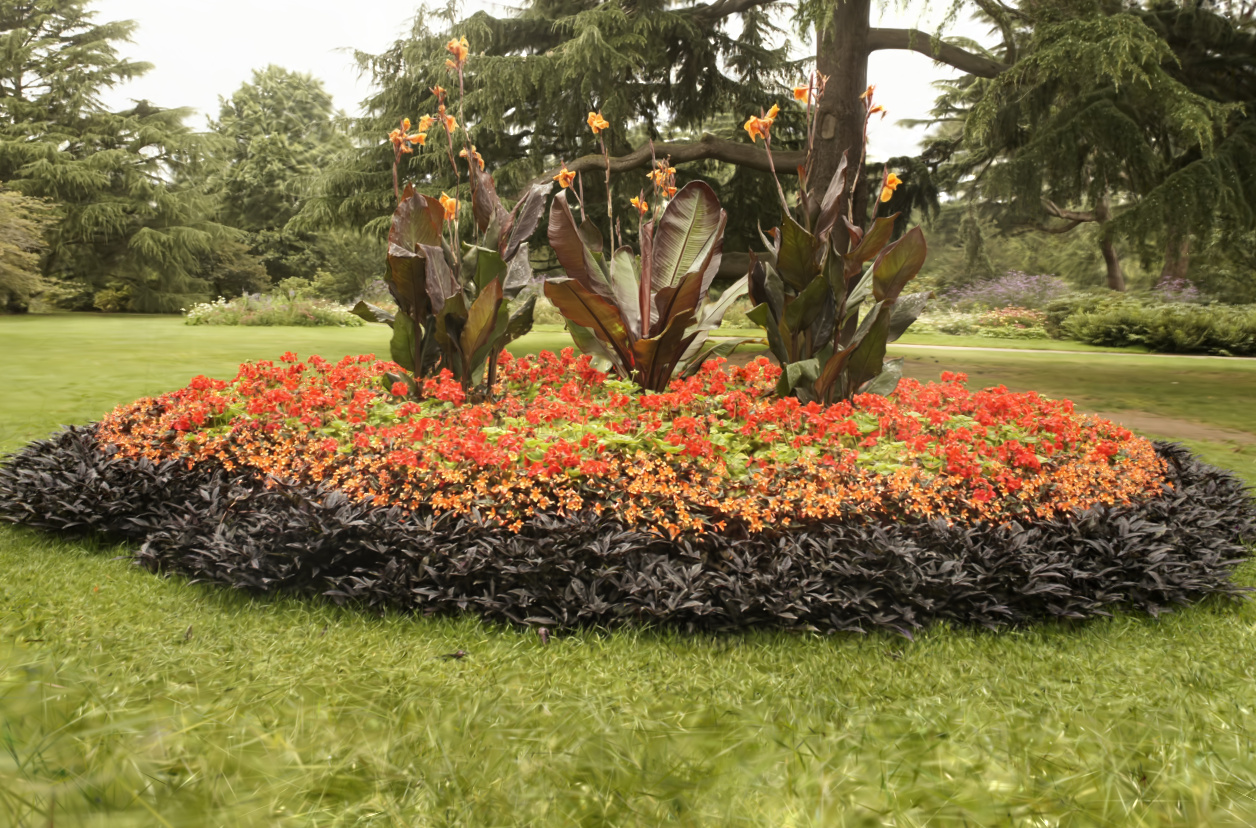} &
    \includegraphics[width=0.235\textwidth]{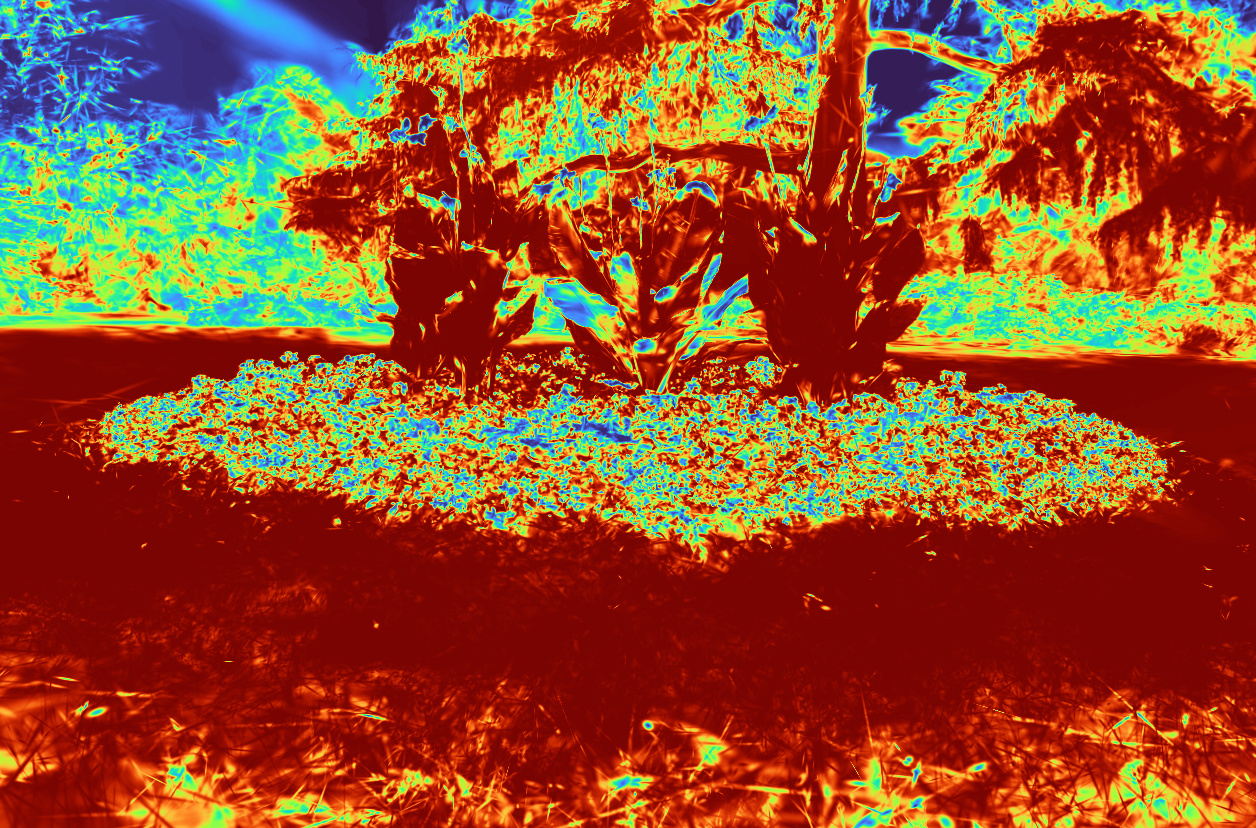} &
    \includegraphics[width=0.235\textwidth]{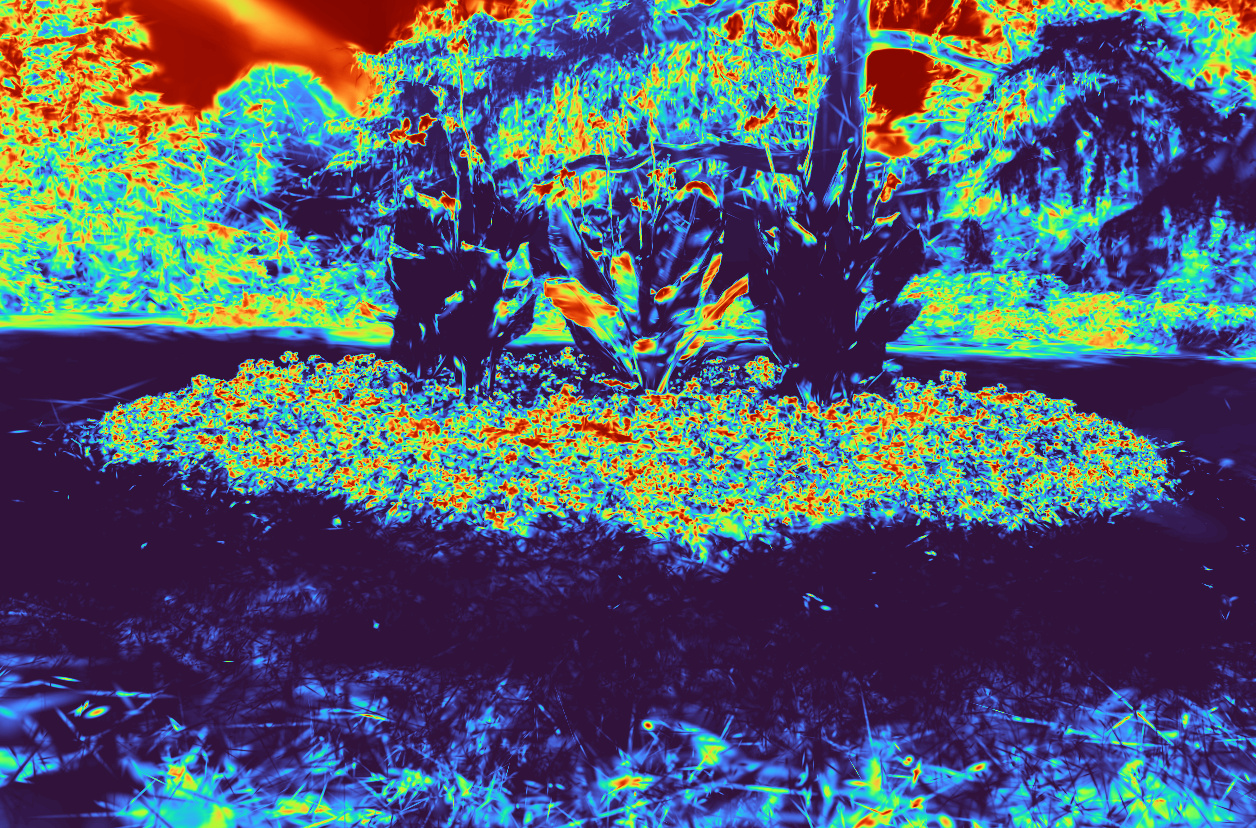} &
    \includegraphics[width=0.235\textwidth]{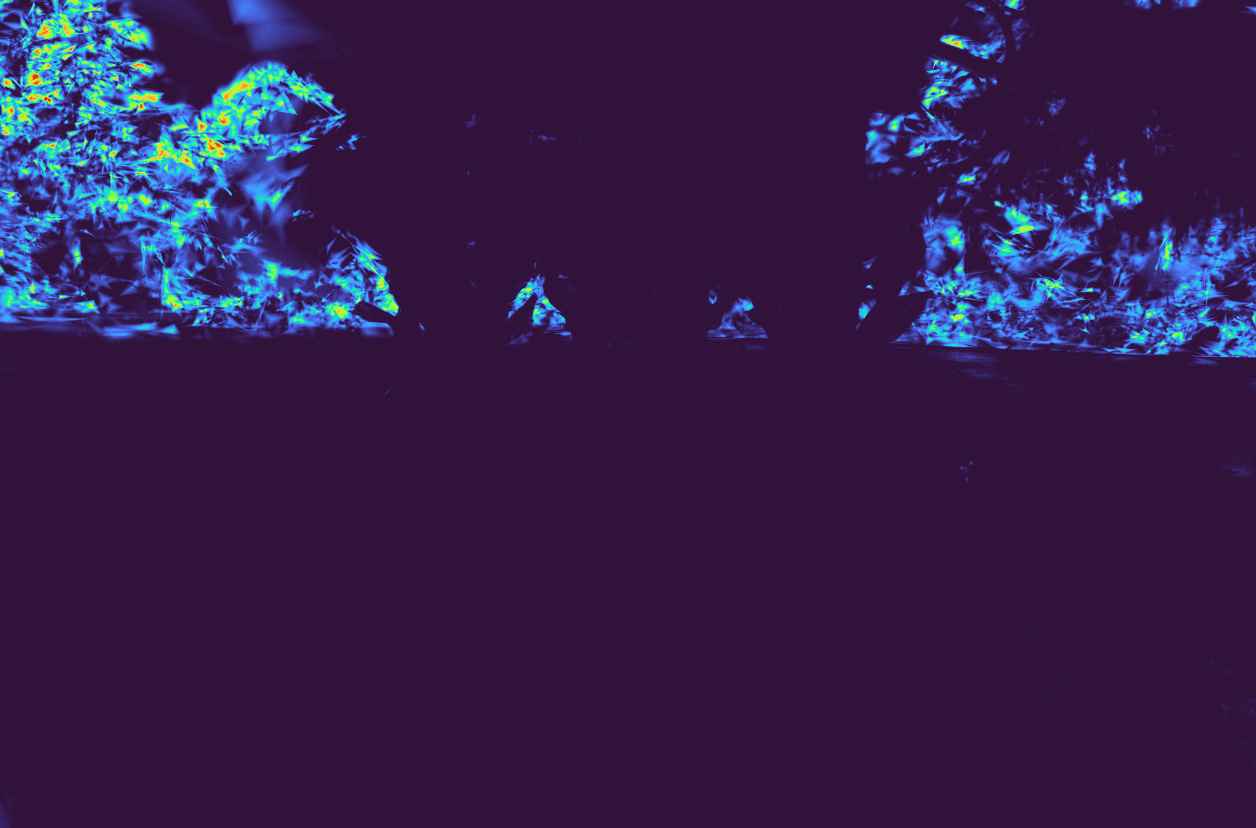} \\

    \end{tabular}
    \caption{Additional per-primitive contribution maps, extending
    \autoref{fig:alpha_maps}. Betas cover close and specular content,
    Triangles activate in far regions, and Gaussians cover the rest.}
    \label{fig:alpha_maps_suppl}
\end{figure*}

\paragraph{Quality}
\autoref{tab:quality_per_scene} shows the per-method bias behind
a multi-primitive approach: Beta-Splatting leads on specular
indoor scenes (\textit{bonsai}, \textit{counter}, \textit{kitchen},
\textit{room}), while 3DGS-MCMC leads on high-frequency outdoor
scenes (\textit{bicycle}, \textit{flowers}, \textit{stump}).
Neither wins across content. By composing primitives suited to the
locally dominant content, AMPS matches or beats the stronger
baseline on most scenes; where it trails on PSNR (\textit{flowers},
\textit{stump}, \textit{train}) it usually recovers on SSIM and
LPIPS. The 1M variant preserves most of this advantage: on
indoor scenes such as \textit{bonsai} and \textit{counter},
where Betas dominate the mix, it nearly matches the full model,
while on outdoor scenes the tighter budget costs some PSNR but
still exceeds both single-type baselines on average.

\paragraph{Efficiency}
\autoref{tab:performance_per_scene} reports primitive count,
storage, render time, and training time per scene. AMPS uses fewer
primitives than either baseline in nearly every scene, a direct
effect of adaptive budgeting, which also lowers training time.
Storage sits between Beta-Splatting, lowest thanks to the compact
spherical-Beta color model, and 3DGS-MCMC, highest; render time
follows a similar trade-off in most scenes. The 1M variant
roughly halves storage and training time relative to the full
model across all datasets, while rendering faster than every
baseline except ImprovedGS. The gap that remains to pure
Gaussian rasterization comes from dispatching three primitive
paths per frame.

\begin{figure}[h]
    \centering
    \includegraphics[width=1.00\linewidth]{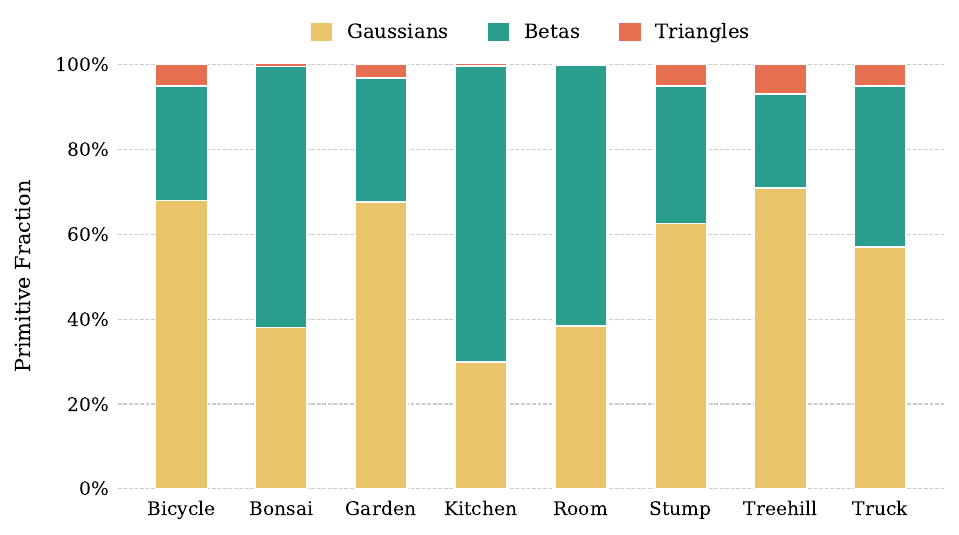}
    \caption{Per-scene primitive distribution under AMPS on
Mip-NeRF 360.}
    \label{fig:primitive_percentage}
\end{figure}

\paragraph{Per-scene composition}
\autoref{tab:composition_per_scene} lists the final G/B/T
composition of the full AMPS model for every scene, and
\mbox{\autoref{fig:primitive_percentage}} shows the same for Mip-NeRF 360.
The mix follows scene content: specular indoor scenes lean Beta,
scenes with strong far-region content take on more Triangles, and
balanced or outdoor scenes lean Gaussian.

\begin{table}[h]
  \caption{Final primitive composition of the full AMPS model per
  scene. Percentages are of the total primitive count.}
  \label{tab:composition_per_scene}
  \centering
  \begin{tabular}{l c ccc}
    \toprule
    Scene & Count (M) & G (\%) & B (\%) & T (\%) \\
    \midrule
    bicycle  & 4.50 & 68 & 27 & 5 \\
    bonsai   & 1.43 & 38 & 62 & 0 \\
    counter  & 1.43 & 29 & 71 & 0 \\
    flowers  & 1.50 & 67 & 28 & 5 \\
    garden   & 3.78 & 68 & 29 & 3 \\
    kitchen  & 1.43 & 30 & 70 & 0 \\
    room     & 1.43 & 38 & 61 & 0 \\
    stump    & 2.00 & 63 & 32 & 5 \\
    treehill & 1.50 & 71 & 22 & 7 \\
    \textit{Avg.} & \textit{2.11} & \textit{52.4} & \textit{44.7} & \textit{2.8} \\
    \midrule
    train    & 0.97 & 58 & 40 & 2 \\
    truck    & 1.50 & 57 & 38 & 5 \\
    \textit{Avg.} & \textit{1.23} & \textit{57.5} & \textit{39.0} & \textit{3.5} \\
    \midrule
    drjohnson & 1.43 & 46 & 54 & 0 \\
    playroom  & 0.96 & 45 & 54 & 1 \\
    \textit{Avg.} & \textit{1.19} & \textit{45.5} & \textit{54.0} & \textit{0.5} \\
    \bottomrule
  \end{tabular}
\end{table}

\section{Implementation Details}
\label{sec:implementation_details}
AMPS is implemented as a CUDA backend built on
gsplat~\cite{ye2025gsplat}, with a Python frontend
extending ImprovedGS~\cite{deng2025improvingdensification3dgaussian}.
Per-view specular residual maps are precomputed using a
pretrained intrinsic decomposition
network~\cite{careagaIntrinsic, careagaColorful}; edge maps are from Pillow's FIND\_EDGES filter. Both are one-time processing costs excluded from the training time reported. The specular maps take $\approx{1.0}$\,s per view and the edge maps $\approx{24.0}$\,ms per view. The far/close depth threshold is the
q-th quantile of monocular depths (Depth Anything V3~\cite{depthanything3}, $\approx$ 91.7 ms/view) at SfM point locations, scale–shift aligned to COLMAP. All values are computed on an NVIDIA RTX A4500 GPU.

\begin{table}[H]
  \caption{AMPS-specific hyperparameters used in our experiments.
  Symbols correspond to the notation in \autoref{sec:method}.}
  \label{tab:hyperparameters}
  \centering
  \small
  \begin{tabular}{@{}lcc@{}}
    \toprule
    Parameter & Indoor & Outdoor \\
    \midrule
    \multicolumn{3}{@{}l}{\textbf{Initialization}} \\
    \quad Initial split G / B / T (\%) & \multicolumn{2}{c}{0.5 / 99 / 0.5} \\
    \addlinespace[3pt]
    \multicolumn{3}{@{}l}{\textbf{Precomputation}} \\
    \quad Specularity threshold & 0.1 & 0.25 \\
    \addlinespace[3pt]
    \multicolumn{3}{@{}l}{\textbf{Adaptive Primitive Conversion}} \\
    \quad Conversion iterations $\mathcal{I}$ & \multicolumn{2}{c}{$\{1500, 2500, 4000, 5000\}$} \\
    \quad Sigmoid sharpness $\kappa$ & \multicolumn{2}{c}{10} \\
    \quad Depth quantile $q$ & 0.95 & 0.90 \\
    \quad Close-depth fraction $\beta_c$ & \multicolumn{2}{c}{0.25} \\
    \quad Edge threshold $\theta_e$ & \multicolumn{2}{c}{0.3} \\
    \quad Visibility threshold $\theta_v$ & \multicolumn{2}{c}{0.5} \\
    \quad Temperature $\tau$ & \multicolumn{2}{c}{4} \\
    \quad Rate multiplier $\lambda$ & 1.0 & 2.4 \\
    \addlinespace[3pt]
    \multicolumn{3}{@{}l}{\textbf{Densification}} \\
    \quad Budget floor $\phi$ & \multicolumn{2}{c}{0.15} \\
    \quad Beta grad threshold & 0.0001 & 0.0003 \\
    \quad Triangle grad threshold & \multicolumn{2}{c}{0.0003} \\
    \bottomrule
  \end{tabular}
\end{table}

\paragraph{Densification}
We extend the gradient-based densification of ImprovedGS to all
three primitive types. Gaussians and Betas use long-axis
splitting only (cloning disabled), with the splitting logic
adapted to the non-Gaussian Beta kernel. Triangles use the 4-way
midpoint split from Triangle
Splatting~\cite{Held2025Triangle}, with cloning enabled. We
disable the equilateral and area regularizers from Triangle
Splatting; their auxiliary outputs (distortion, normal, depth,
and alpha maps) are also dropped from the rasterizer
(\autoref{sec:rasterizer_backend}).

\paragraph{Limitations of the Triangle integration}
\label{sec:supp_triangle}
Triangles-only AMPS (\autoref{tab:primitive_ablation}) trails
the original Triangle Splatting~\cite{Held2025Triangle}
(\autoref{tab:quality_metrics}) on Mip-NeRF 360 (26.83 vs.\ 27.41
PSNR; 0.247 vs.\ 0.181 LPIPS). This is largely due to primitive
count: our shared budget allocates fewer Triangles than Triangle
Splatting uses, which especially affects LPIPS. The remaining
differences are described above.

\paragraph{Hyperparameters}
We inherit the default hyperparameters of each source work for
its corresponding primitive type. Densification gradient
thresholds for Beta and Triangle primitives are AMPS-specific,
since the source works use MCMC-based densification rather than
gradient-based. The remaining AMPS-specific hyperparameters fall
into four groups: initialization, precomputation of the
specular and edge maps, the adaptive conversion mechanism, and
densification, summarized in
\autoref{tab:hyperparameters}. A small subset is adjusted between
bounded indoor and unbounded outdoor scenes (specularity and depth
quantile thresholds, conversion rate multiplier, and the Beta
grad threshold) to account for differences in scene scale and
specular content distribution. The conversion-rate ramp length
$T_{\text{stop}}$ is set to the last conversion iteration.
SfM points are initialized as 99\% Betas and 0.5\% each of Gaussians
and Triangles; empirically, starting from Betas and letting conversion
populate the other types outperformed more balanced splits.

\section{Ablation on Primitive Assignment Strategies}
We compare adaptive conversion against two simpler strategies:
\textit{Random}, which assigns each SfM point uniformly at random
to a primitive type, and \textit{Priors}, which performs a
one-shot assignment at initialization using precomputed specular
and depth maps, assigning Betas to specular regions and Triangles
to far regions based on per-pixel thresholds.

\autoref{tab:init_comparison} reports quality on MipNeRF360 at
both regular and 1M-primitive budgets. Random and Priors perform
comparably on PSNR, with Priors recovering a small edge on SSIM
and LPIPS, confirming that scene-derived signals carry useful
information for primitive assignment. Adaptive conversion
improves over both.

\begin{figure}[h]
  \centering
  \setlength{\tabcolsep}{1pt}
  \renewcommand{\arraystretch}{0}
  \begin{tabular}{lccc}
    & Gaussians & Betas & Triangles \\[2pt]
    \rotatebox{90}{\makebox[40pt][c]{\small Random}} &
    \includegraphics[width=0.30\linewidth]{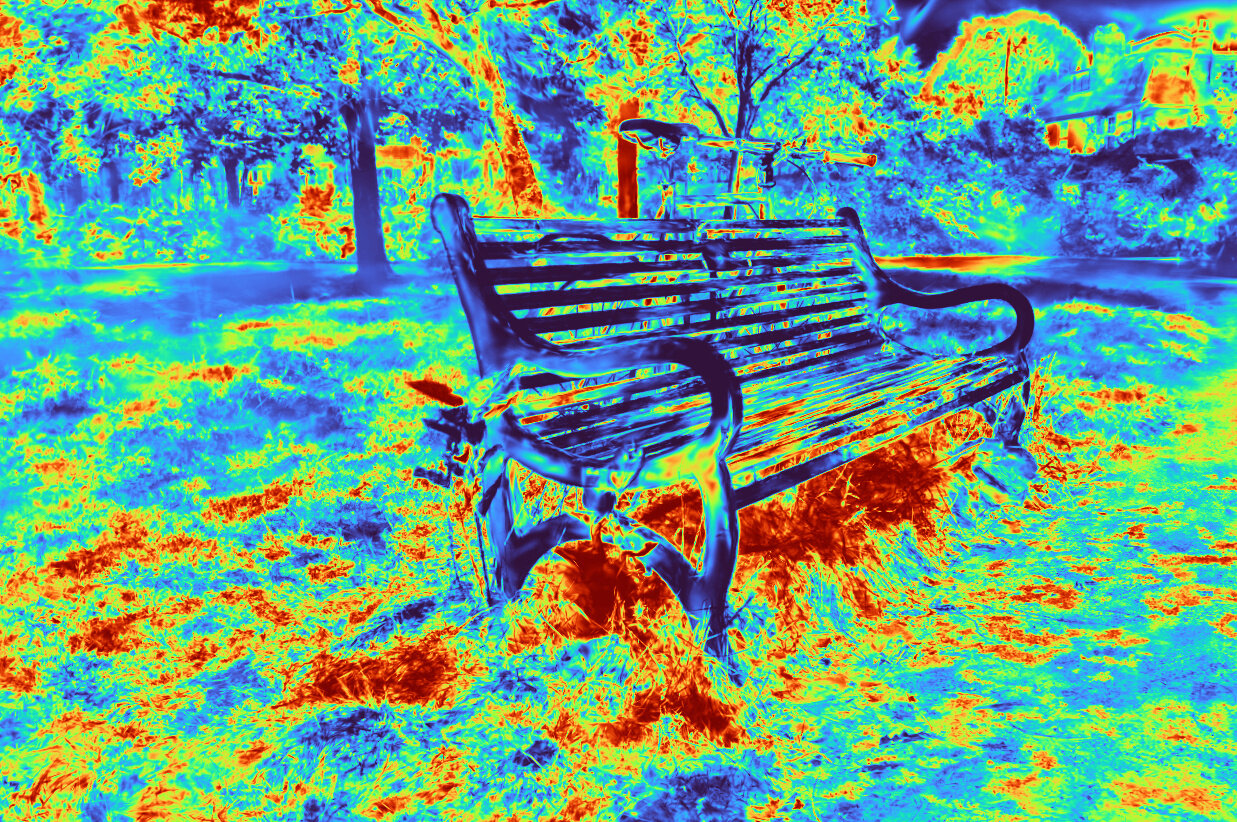} &
    \includegraphics[width=0.30\linewidth]{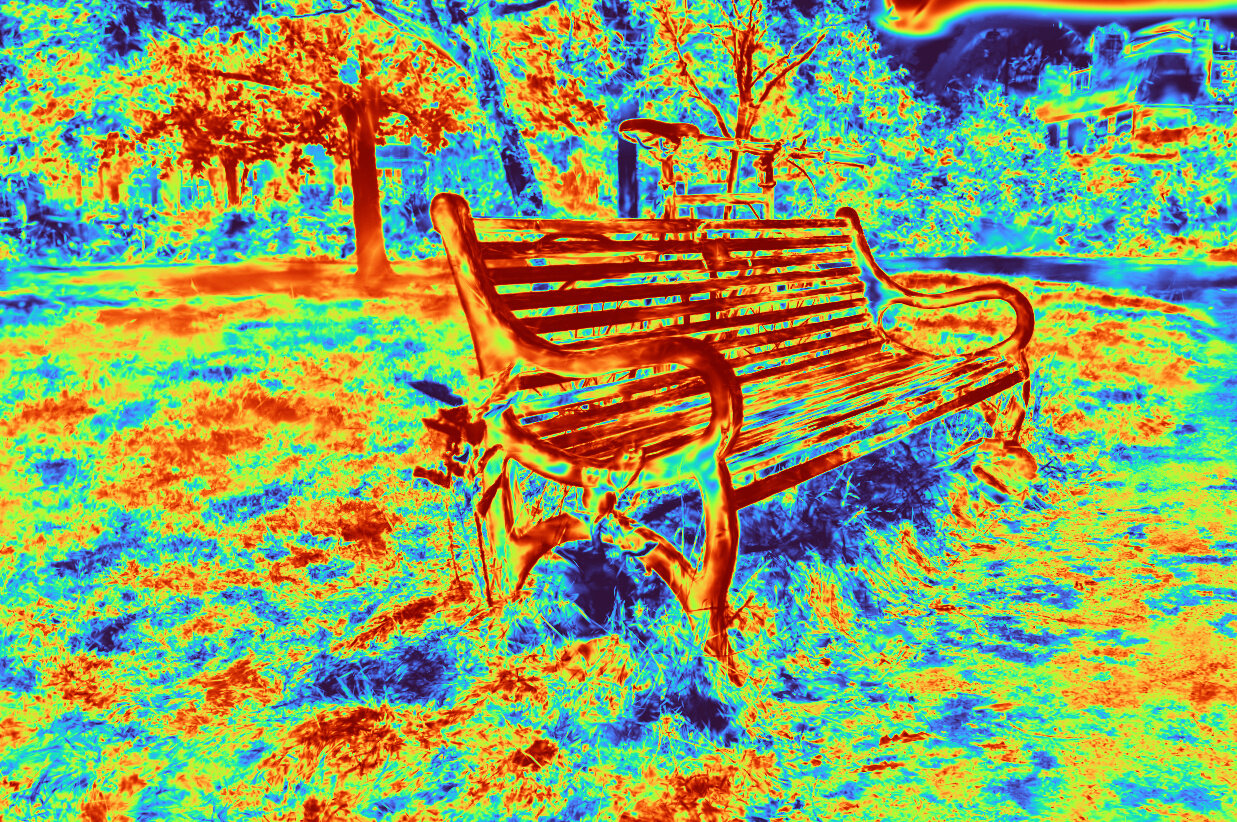} &
    \includegraphics[width=0.30\linewidth]{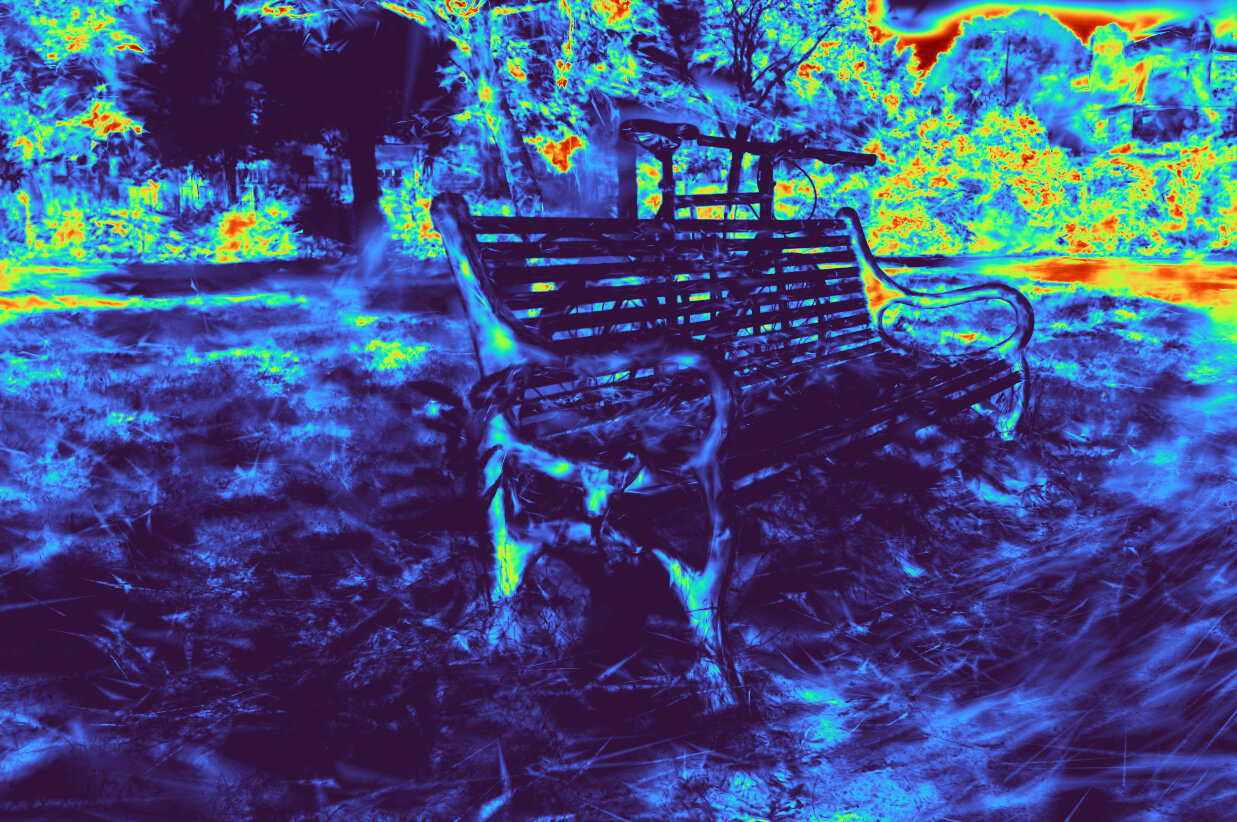} \\[2pt]
    \rotatebox{90}{\makebox[40pt][c]{\small Priors}} &
    \includegraphics[width=0.30\linewidth]{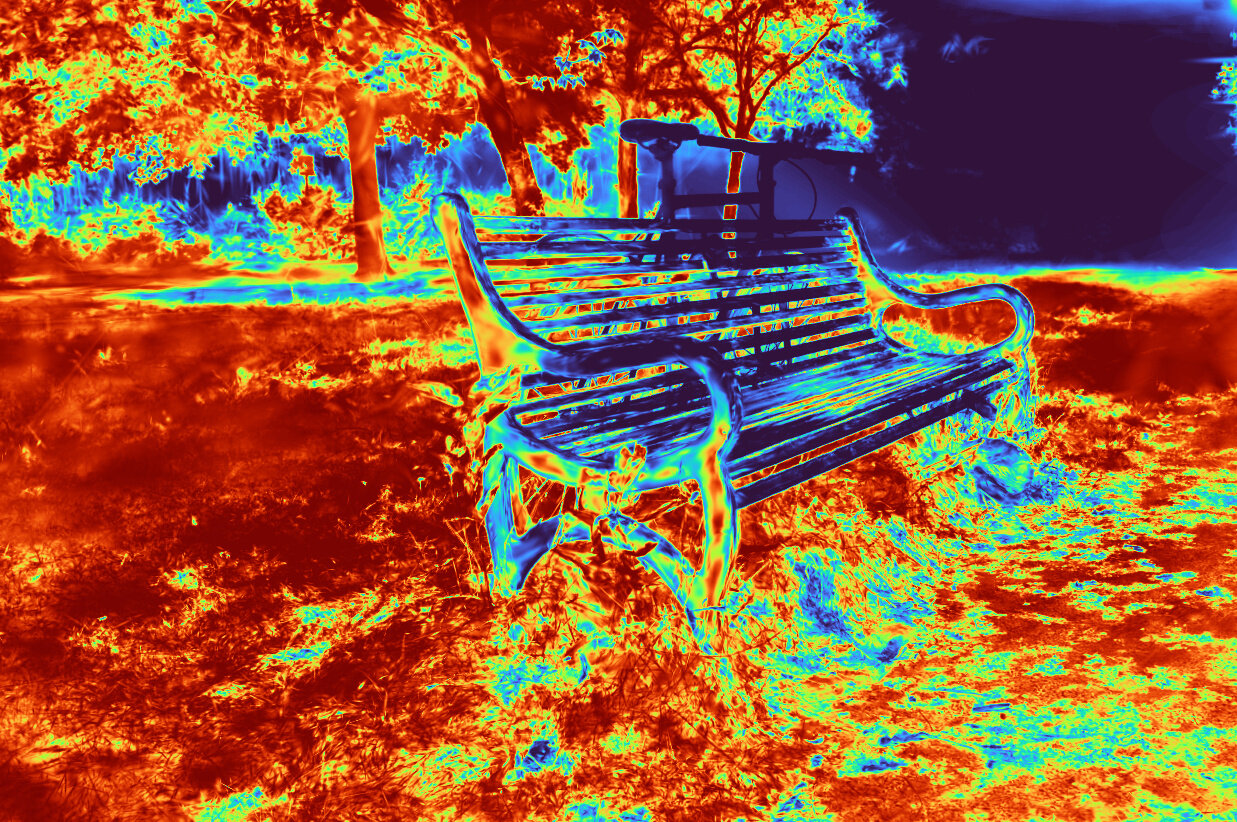} &
    \includegraphics[width=0.30\linewidth]{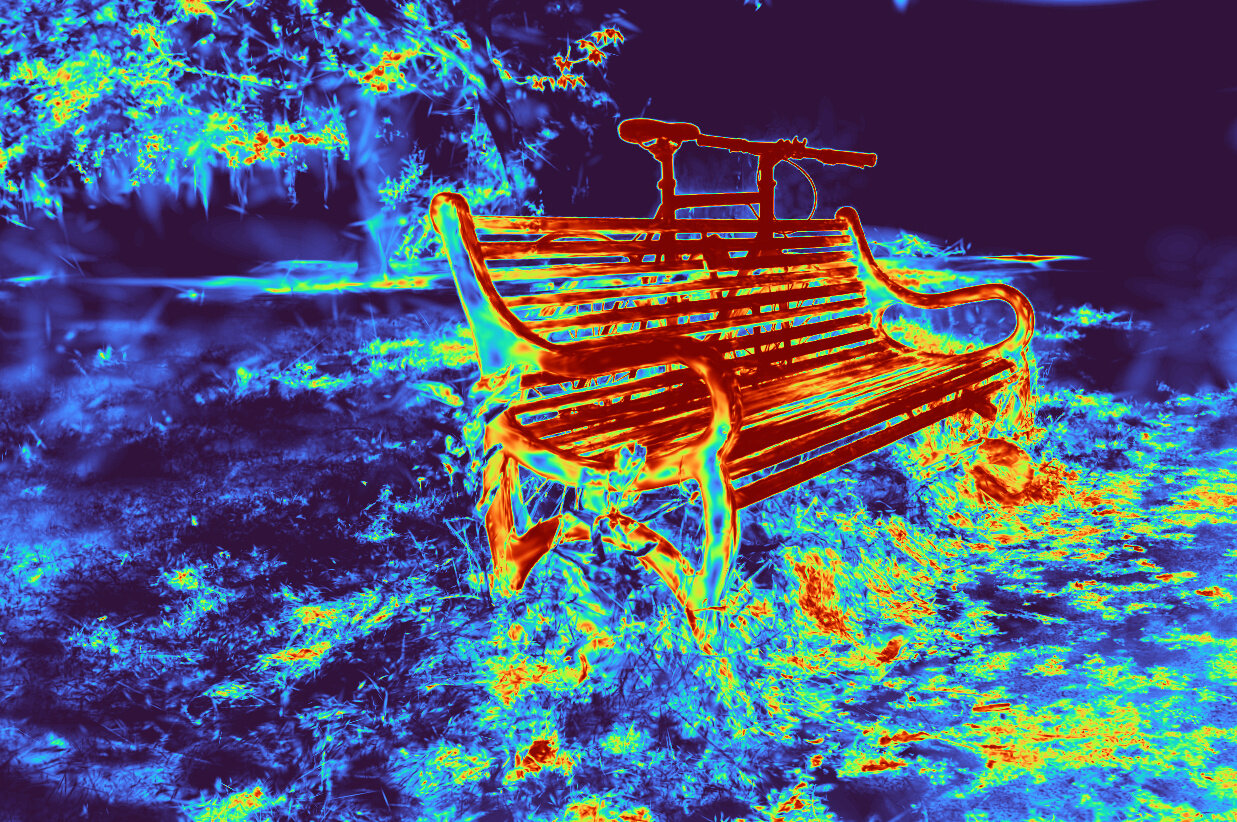} &
    \includegraphics[width=0.30\linewidth]{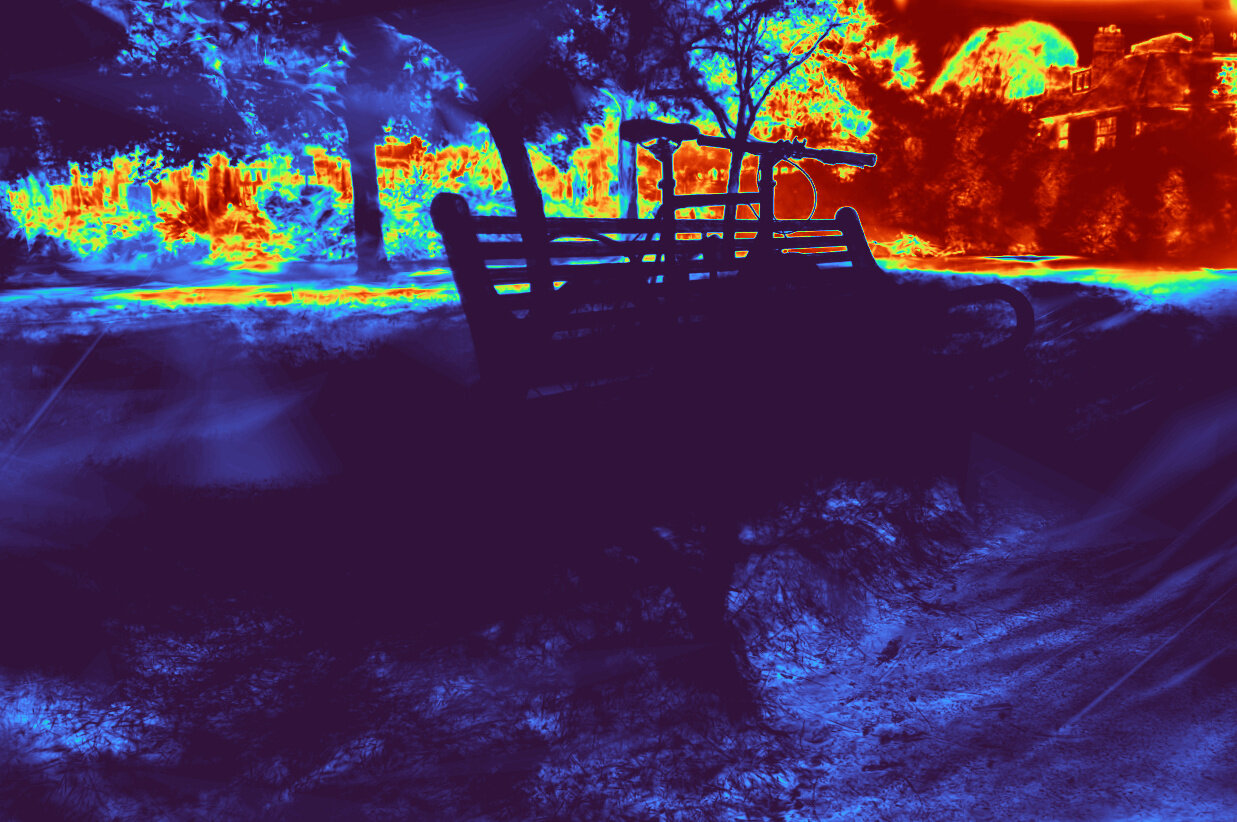} \\[2pt]
    \rotatebox{90}{\makebox[40pt][c]{\small Ours}} &
    \includegraphics[width=0.30\linewidth]{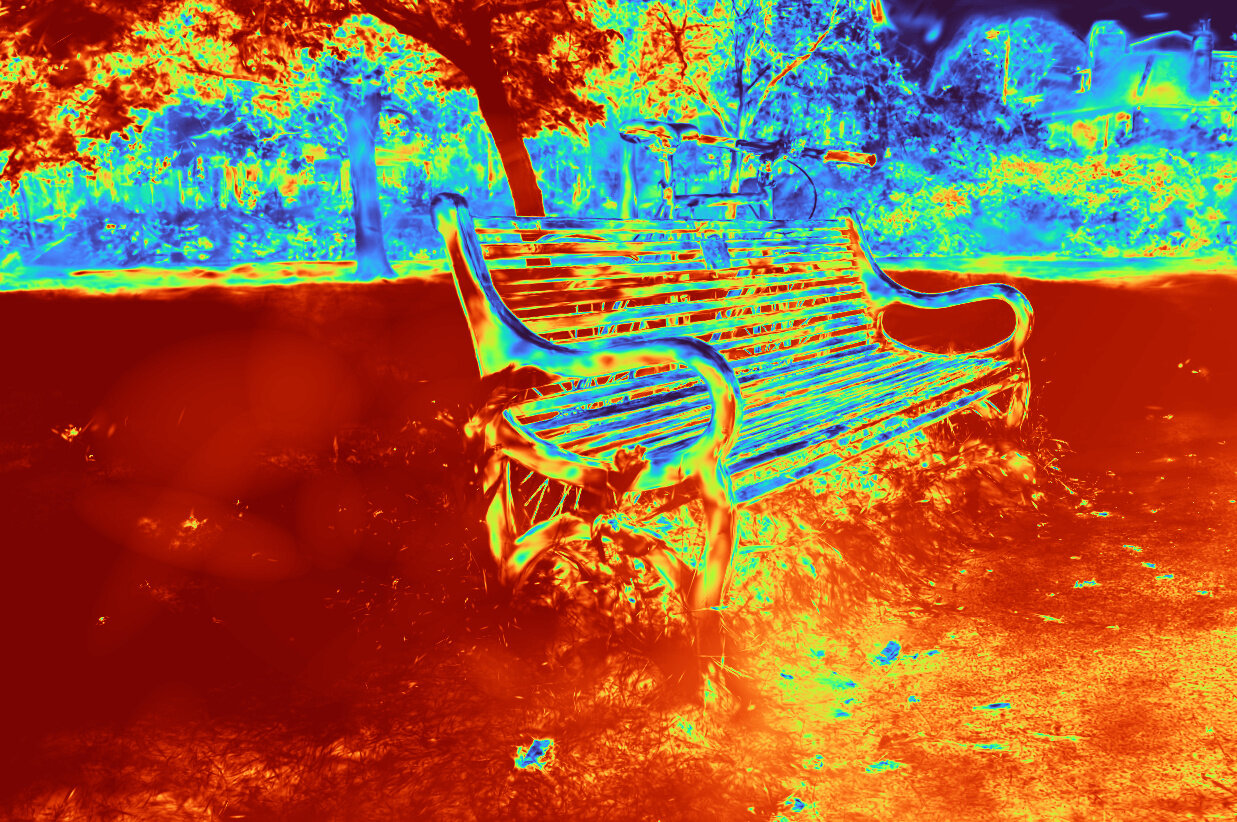} &
    \includegraphics[width=0.30\linewidth]{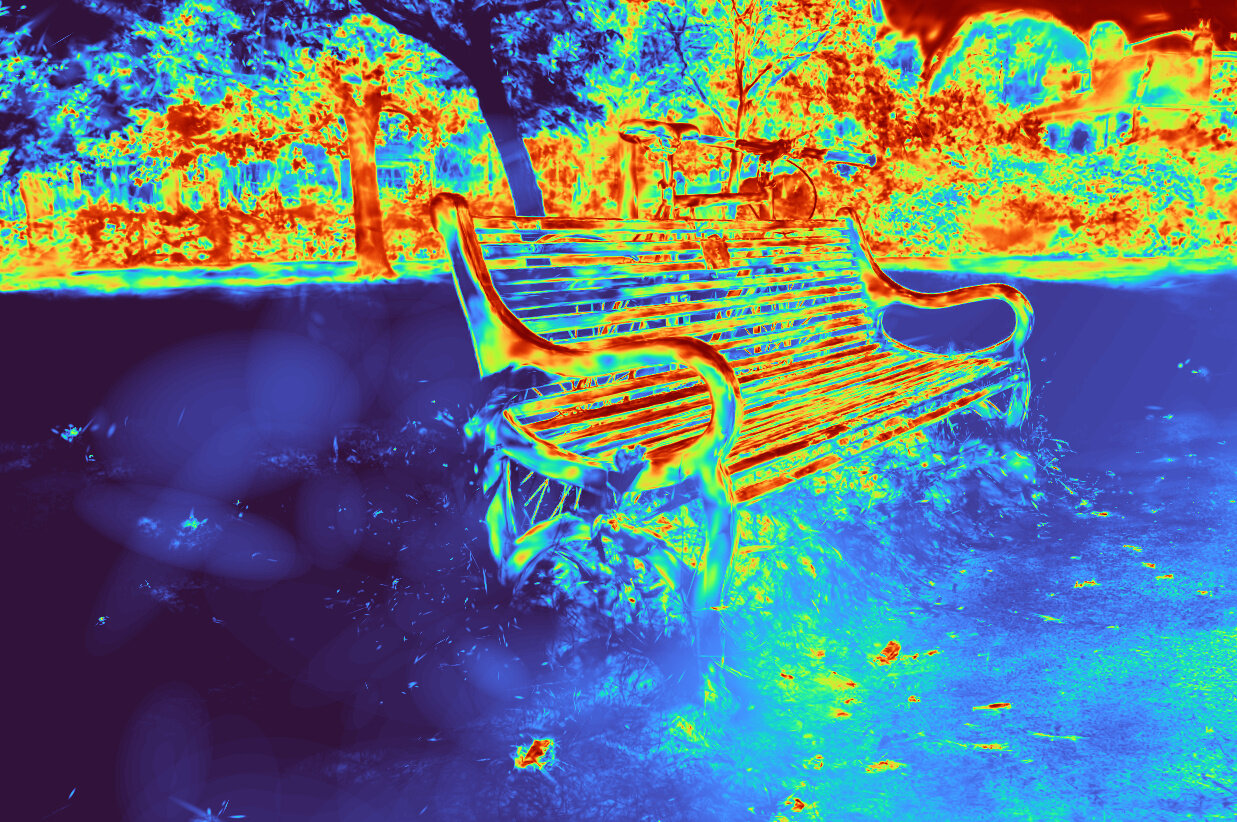} &
    \includegraphics[width=0.30\linewidth]{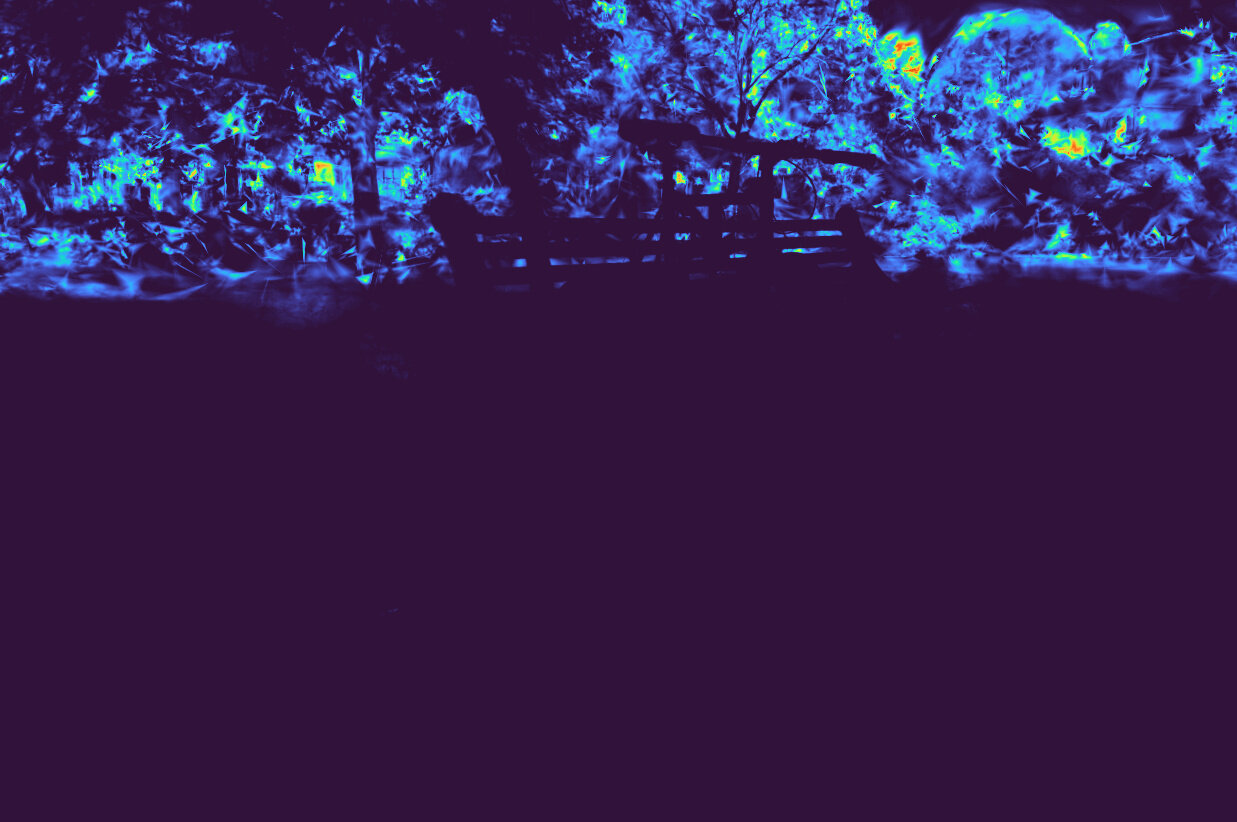} \\
  \end{tabular}
  \caption{Alpha maps comparing primitive distributions across different re-assignment strategies.}
  \label{fig:init_ablation_alpha}
\end{figure}

\autoref{fig:init_ablation_alpha} shows the underlying
distributions. Priors deploys specialty primitives densely at
every site where the per-pixel thresholds fire, placing
Triangles across the far background and Betas across specular
surfaces. Adaptive conversion instead arrives at a sparser
allocation, with Triangles activating only in a few far-region
patches and Betas concentrating on a narrower subset of specular
surfaces.

The difference between Priors and adaptive conversion comes from
how $\mathbf{W}$ is calibrated. Triangles degrade quality at high
density, render more slowly than Gaussians, and cost more storage
than Betas, so their row gets lower base scores: converting toward
Triangles takes stronger evidence than a fixed threshold requires.
Because scores also accumulate from the primitives actual rendered
contributions on the optimized model, the result is a more
selective placement of specialty primitives than an image-space
prior can produce.

\begin{table}[H]
  \caption{Ablation on primitive re-assignment methods on all MipNerf360.}
  \label{tab:init_comparison}
  \centering
  \begin{tabular}{ll ccc}
    \toprule
    Budget & Init. method & PSNR$\uparrow$ & SSIM$\uparrow$ & LPIPS$\downarrow$ \\
    \midrule
    \multirow{3}{*}{Regular}
      & Random    & 28.710 & 0.8448 & 0.1721 \\
      & Priors & 28.668 & 0.8458 & 0.1705 \\
      & Ours            & \textbf{28.913} & \textbf{0.850} & \textbf{0.167} \\
    \midrule
    \multirow{3}{*}{1M}
      & Random     & 28.595 & 0.8366 & 0.1914 \\
      & Priors & 28.597 & 0.8391 & 0.1871 \\
      & Ours            & \textbf{28.770} & \textbf{0.842} & \textbf{0.185} \\
    \bottomrule
  \end{tabular}
\end{table}

\subsection{Failure cases}
\label{sec:failure_cases}

\begin{figure}[h]
  \centering
  \setlength{\tabcolsep}{1pt}
  \renewcommand{\arraystretch}{0}
  \begin{tabular}{cc}
    \includegraphics[width=0.48\linewidth]{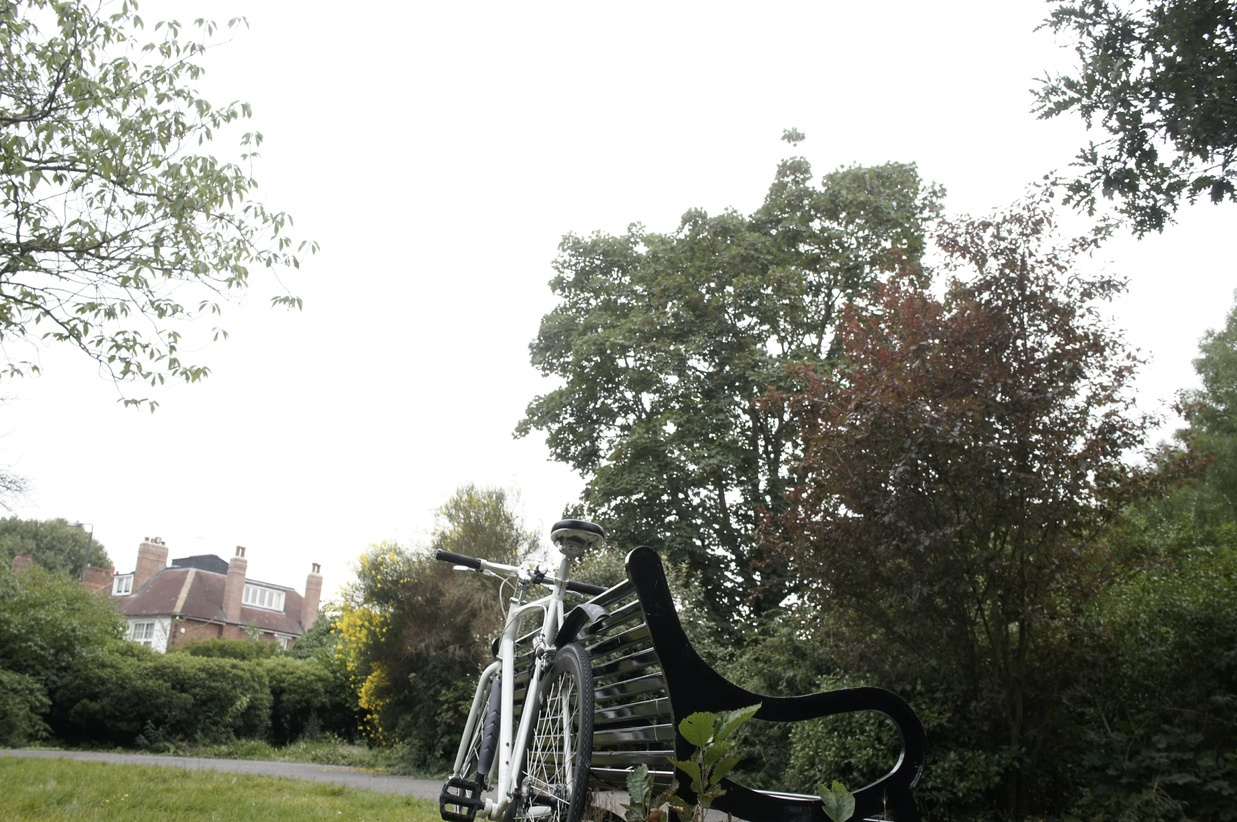} &
    \includegraphics[width=0.48\linewidth]{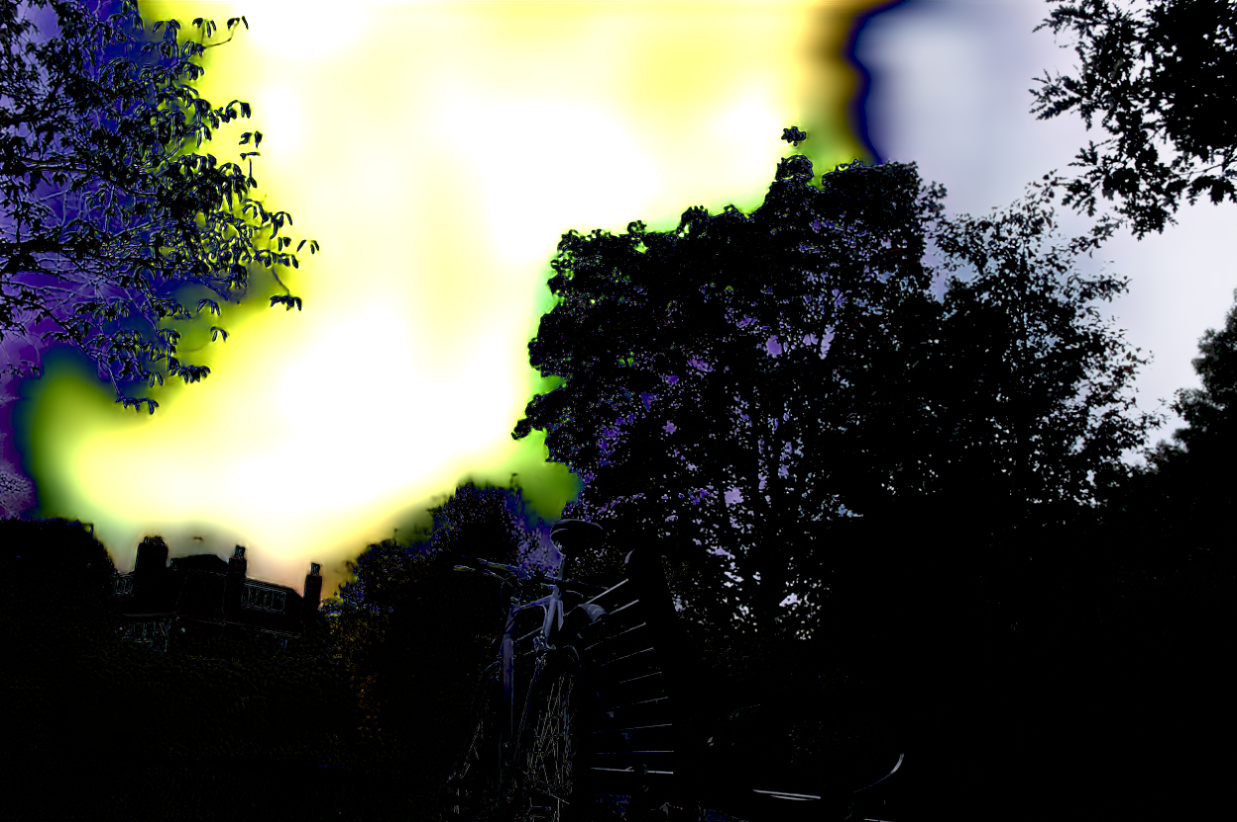} \\[2pt]
    {\small (a) Input view} & {\small (b) Predicted specular map} \\
  \end{tabular}
  \caption{Failure case of the specular signal under strong
  colored ambient lighting. The intrinsic decomposition network
  spuriously predicts specular response in the sky (b). Left
  unchecked, this would route Betas into the sky, where they are
  not needed.}
  \label{fig:spec_failure}
\end{figure}

The specular signal can be unreliable: under strong colored ambient
lighting the intrinsic decomposition network sometimes predicts
specular response in the sky (\autoref{fig:spec_failure}), which on
its own would route Betas there. Because $\mathbf{W}$ is explicit,
we mitigate this without touching the signal itself.
The Beta row of $W$ carries a negative weight on $f_\text{far}$ ($-1.0$ in Eq.~\ref{eq:W}),
so distant regions such as sky are
penalized against Betas even when they read as specular, which
suppresses the mis-routing.

\end{document}